\ifdefined\XeTeXversion\else\pdfoutput=1\fi
\PassOptionsToPackage{table}{xcolor}
\documentclass[]{touchwam_report}

\usepackage{amsmath,amssymb,bm,mathrsfs}
\usepackage{multirow,multicol,array,adjustbox,makecell,tabularx}
\newcolumntype{C}{>{\centering\arraybackslash}X}
\newcolumntype{O}{>{\columncolor{oursblue}\centering\arraybackslash}X}
\usepackage{pifont}
\usepackage{wrapfig} %
\usepackage{float} %
\usepackage{needspace} %
\usepackage{xspace}
\newcommand{\widefig}[2][0 0 0 0]{\includegraphics[trim=#1,clip,width=\linewidth]{#2}}

\definecolor{oursblue}{RGB}{232,240,254}
\definecolor{humanpale}{HTML}{F3ECFA}\definecolor{robotpale}{HTML}{E7EFFB}

\newcommand{\best}[1]{{\fontseries{b}\selectfont\rmfamily #1}}

\newcommand{\ours}{TouchWAM\xspace}

\newcommand{\vx}{\bm{x}}
\newcommand{\vp}{\bm{p}}
\newcommand{\vv}{\bm{v}}
\newcommand{\veps}{\bm{\epsilon}}
\newcommand{\hoursTotal}{8,048}
\newcommand{\hoursTouch}{529}
\newcommand{\hoursTouchEst}{4,500}
\newcommand{\hoursTouchAll}{5,029}
\newcommand{\shareTouchAll}{62}
\newcommand{\numSources}{29}
\newcommand{\islandMax}{296}
\newcommand{\hoursGrip}{2,670}
\newcommand{\hoursDex}{349}
\newcommand{\hoursDexTouch}{406}
\newcommand{\hoursEgo}{4,500}
\newcommand{\hoursGlove}{123}
\newcommand{\hoursRobot}{3,425}
\newcommand{\hoursDexAll}{748}
\newcommand{\hoursHumanTouch}{4,623}
\newcommand{\hoursDexTouchHand}{399}
\newcommand{\hoursGripTouch}{6.7}


\title{TouchWAM: Unification Unlocks Scale for\\ Tactile Dexterous World Action Models}
\renewcommand{\authorfont}{\fontsize{9}{11}\selectfont}
\newcommand{\authorref}[2][1,2]{%
  \textsuperscript{\normalfont #1#2}%
}

\author[]{Jianyi~Zhou\authorref{,*,\(\dagger\)}}
\author[]{Yunhao~Li\authorref{,*,\(\dagger\)}}
\author[]{Jiangbo~Pei\authorref[1]{,*,\(\dagger\),\(\ddagger\)}}
\author[]{Feiyang~Hong\authorref{,\(\dagger\)}}
\author[]{Maosheng~Sun\authorref{,\(\dagger\)}}
\author[]{Kai~Tang\authorref{,\(\dagger\)}}
\author[]{Junyu~Qu\authorref{,\(\dagger\)}}
\author[]{Daoxuan~Zhang\authorref{,\(\dagger\)}}
\author[]{Yujie~Wei\authorref[1]{,\(\dagger\)}}
\author[]{Yongjue~Cen\authorref{}}
\author[]{Xushi~Wang\authorref{}}
\author[]{Weisheng~Dai\authorref{}}
\author[]{Ziteng~Gao\authorref{}}
\author[]{Kaiyu~Hu\authorref{}}
\author[]{Weili~Guan\authorref[1]{}}
\author[]{Shuo~Yang\authorref{,\S}}

\renewcommand\affiliation[2][]{%
  \addtolist[#1]{#2}{\affiliationlist}{\affiliationformat}{\qquad}%
}
\affiliation[1]{Harbin Institute of Technology, Shenzhen}
\affiliation[2]{PHANES AI}

\makeatletter
\g@addto@macro\affiliationlist{%
  \\[3pt]%
  \mbox{\normalfont\sffamily\footnotesize\color{black!70}%
    \textsuperscript{*}\,Equal contribution%
    \quad \textsuperscript{\(\dagger\)}\,Core contributors%
    \quad \textsuperscript{\(\ddagger\)}\,Project lead%
    \quad \textsuperscript{\S}\,Corresponding author%
  }%
}
\makeatother
\abstract{
Large language and multimodal foundation models have achieved broad generalization by scaling on abundant internet data in unified formats, motivating similar efforts in robotic manipulation. Scaling tactile dexterous manipulation, however, faces a compounded bottleneck: dexterous and tactile data from real robots are costly to collect and remain scarce, while existing datasets are fragmented across robot embodiments, multi-fingered hand morphologies and incompatible tactile sensors. We introduce \textbf{TouchWAM}, a predictive-and-reactive tactile dexterous world action model built on unified cross-embodiment protocols and scalable visual tactile estimation from egocentric human video. To pool the fragmented datasets, the protocols standardize tactile signals, hand joints and arm motion into three unified formats: 1) a unified tactile latent that projects tactile images, deformation maps and force signals onto shared tactile regions; 2) unified hand slots that align diverse multi-fingered hands in direct correspondence with those regions; and 3) a unified arm frame for delta end-effector motion. To overcome the scarcity of real-robot tactile data, we develop a visual tactile estimator that predicts dense palmar contact and relative tactile intensity from abundant sensorless human video and embeds them into the unified tactile latent, so that tactile experience scales with video volume. Architecturally, TouchWAM augments a video-action diffusion backbone with a tactile flow stream to jointly predict future video, actions and tactile latents. To react within an action chunk, a lightweight tactile reflex compares measured and predicted touch; when they differ, it corrects the remaining actions and triggers early replanning. Pre-trained on \hoursTotal{} hours of unified data (\hoursRobot{} hours from robots and \hoursHumanTouch{} hours from humans), TouchWAM achieves state-of-the-art performance across four simulation benchmarks among vision-language-action and world action models, outperforming the strongest baseline on HandsOn Core-50 (43.0\% vs.\ 29.1\%), Bench2Dex (69.3\% vs.\ 65.4\%), UniVTAC (93.0\% vs.\ 90.3\%) and DexJoCo (80.4\% vs.\ 65.3\%). On HandsOn Core-50 and Bench2Dex, it also surpasses robot-use agents based on frontier foundation models (e.g., GPT-6 Astra). On ten real-world tasks, TouchWAM reaches 60.1\% average success (vs.\ 45.8\% for the strongest baseline). Controlled ablations further confirm steady data scaling under unified formats, cross-hand and cross-sensor transfer, and consistent gains from tactile sensing and the tactile reflex. To facilitate future research, we release the training data, model checkpoints, infrastructure, and our unified format specifications and encoder.
}
\checkdata[Project Page]{\url{https://touchwam.phanes-ai.com/}}
\checkdata[Code]{\url{https://github.com/PhanesAI/TouchWAM}}
\checkdata[Models]{\url{https://huggingface.co/collections/PHANES-AI/touchwam-models}}
\checkdata[Data]{\url{https://huggingface.co/collections/PHANES-AI/touchwam-datasets}}

\begin{document}
\maketitle
\clearpage
{\setcounter{tocdepth}{2}\tableofcontents}
\clearpage

\begin{figure}[t]
\centering
\widefig[7.4 0 6.7 0]{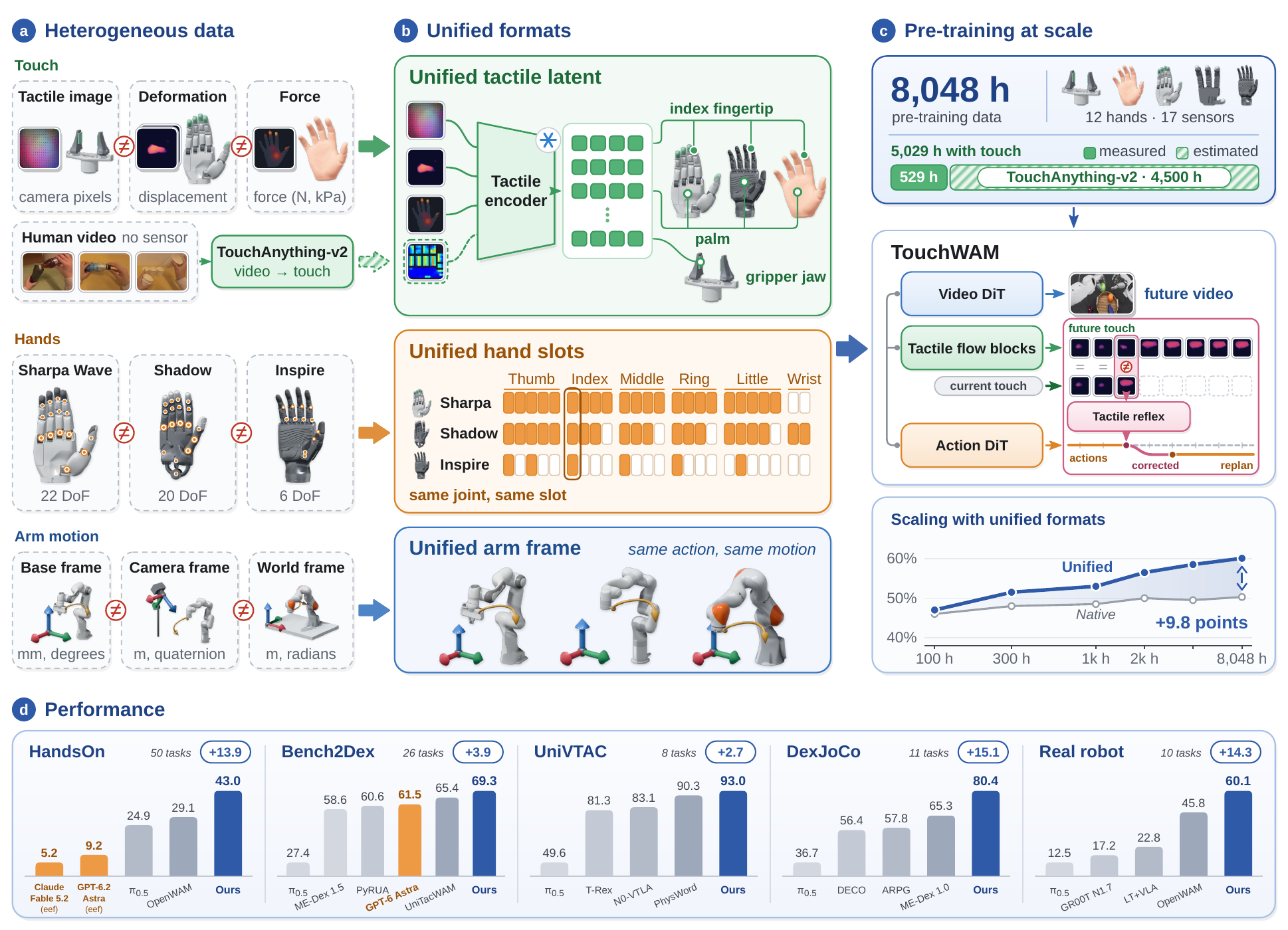}
\caption{\textbf{Unification unlocks scale.} (a) Tactile and dexterous data come in incompatible formats: each sensor has its own signal, each hand its own joints and each robot its own arm frame, and human video has no tactile sensor. (b) Three unified formats map these data into one tactile latent, anatomical hand slots and one arm frame, in which the same action (orange trail) moves every arm in the same direction; touch estimated from human video enters the same latent (dashed arrow). (c) The pooled corpus pre-trains one model that predicts future video, actions and touch; a tactile reflex corrects its actions. The plot shows real-robot success against hours of pre-training data, with and without the unified formats. (d) Average success rate (\%) of \ours and representative baselines on each suite, including the strongest baseline (tags give the gain over it); orange bars denote robot-use agents based on frontier foundation models.}
\label{fig:teaser}
\end{figure}

\section{Introduction}
\label{sec:intro}

Foundation models in language and multimodal intelligence have achieved broad generalization by scaling over massive internet corpora in unified formats~\cite{gpt4,gemini,llama3,qwen25,qwenvl}.
Following this paradigm, robotic manipulation has progressed rapidly toward large-scale generalist policies.
Vision-Language-Action (VLA) models~\cite{rt2,openvla,pi05,gr00tn1,walloss,lingbotvla,qwenrobotmanip,condensevla} have shown that transferring web-scale visual-semantic priors to multi-embodiment robot corpora enables open-world instruction following across diverse scenes.
More recently, World Action Models (WAMs) have emerged as a leading approach to scaling embodied control by coupling the prediction of future visual dynamics with action generation~\cite{uwm,motus,lingbotva,dreamzero,dewmo}.
Scalable WAMs such as OpenWAM~\cite{openwam}, VPP2~\cite{vpp2}, MotuBrain~\cite{motubrain}, InternW0-$\Delta$~\cite{internw0delta} and SANA-Robot~\cite{sanarobot} have substantially advanced physical foresight and cross-task generalization on manipulation benchmarks.
Yet as robotic manipulation moves beyond coarse pick-and-place toward fine-grained, contact-rich physical interaction, a central open question remains: \emph{how can we scale foundation models for tactile dexterous manipulation?}

Although VLA and WAM scaling efforts pool thousands to tens of thousands of hours of robot and human data~\cite{pi05,walloss,qwenrobotmanip,openwam,internw0delta,vpp2}, their pre-training corpora and cross-embodiment recipes remain predominantly centered on parallel-jaw grippers and vision-only observations.
In the gripper setting, a low-dimensional end-effector pose paired with a scalar opening suffices to align disparate arms, and external cameras capture most task-relevant geometry.
However, real-world environments and everyday tools are designed for human hands: tasks such as tool use, compliant manipulation of fragile or deformable objects, and in-hand reorientation demand multi-fingered dexterity well beyond the kinematic capability of a two-jaw gripper.
Moreover, once a multi-fingered hand engages an object in contact-rich interaction---detecting incipient slip, aligning tight insertions or regulating grip force---external vision breaks down under severe self-occlusion and cannot directly observe local contact forces, making tactile feedback indispensable.
Recent studies have begun to address individual aspects of this challenge, yet none establishes a unified scaling paradigm across embodiments, hands and sensors.
Vision-based efforts to scale dexterous manipulation~\cite{egoscale,dexora} expand high-DoF hand control without tactile sensing, whereas most visuo-tactile policies and tactile WAMs remain tailored to parallel-jaw grippers~\cite{omnivta,vtwam}, vision-based tactile sensors~\cite{n0twam} or a single dexterous hand morphology~\cite{trex,touchworld}.
Even cross-sensor frameworks cover only part of the problem.
FTP-1~\cite{ftp1} pre-trains a cross-sensor tactile policy rather than a predictive world action model, and keeps a sensor-specific front-end for each sensor.
ME-Dex~1.0~\cite{medex} brings three-axis force fields from different grippers and hands into a world action model, but obtains its tactile data primarily by replaying trajectories in simulation rather than by unifying real-robot multi-sensor corpora with large-scale human video.
Consequently, tactile dexterous manipulation still lacks a general, scalable pre-training paradigm comparable to that of vision-based gripper manipulation.

Scaling tactile dexterous manipulation is held back by a compounded bottleneck of \emph{data scarcity} and \emph{cross-hardware fragmentation}.
On the supply side, synchronized dexterous and tactile demonstrations are costly and hardware-intensive to acquire, so public corpora shrink sharply once dexterous hands and touch are required.
Sensorless egocentric human videos reach tens of thousands of hours~\cite{egodex,egoverse,egoscale} and gripper-dominated real-robot datasets total roughly ten thousand hours~\cite{oxe,droid,rh20t,agibotworld,robomind,robocoin}, whereas human datasets recorded with tactile gloves~\cite{opentouch,touchscale} and real-robot dexterous-hand corpora~\cite{humanoideveryday,dexora,sharpadex} each remain on the order of hundreds of hours, and real-robot dexterous datasets with measured touch are scarcer still.
On the representation side, the limited data that do exist are splintered across incompatible hardware-specific formats.
Tactile sensors report different signals: vision-based sensors return RGB images of an elastomer pad~\cite{gelsight,digit} or deformation maps computed from such images, while piezoresistive or capacitive arrays and gloves return pressure or force.
These signals differ in physical quantity, spatial resolution, unit and body placement, so a model trained on one cannot read another.
Robot hands similarly range from three-fingered mechanisms to anthropomorphic hands with 22 independently actuated joints and come with vendor-specific joint orders, units, sign conventions and mechanical couplings, while arm trajectories are recorded in disparate base or camera reference frames.
Beyond this structural heterogeneity, our audit of public multi-source corpora reveals pervasive kinematic and semantic inconsistencies (\cref{sec:data-audit}).
Across the 18 hand models we assign to slots, the vendor's sign disagrees with a common convention for 41\% of the finger side-swing joints and 19\% of the thumb-base joints; recorded arm poses for six robots disagree with the declared frame or with the motion implied by the recorded joints; and datasets differ in units, joint order and state-versus-command conventions.
As cross-embodiment work on gripper manipulation has underscored~\cite{qwenrobotmanip}, naively pooling unaligned sources produces cross-source interference rather than synergy.
In tactile dexterous manipulation, the two bottlenecks multiply, trapping each robot-hand-sensor combination inside an isolated data island.

To overcome both hardware fragmentation and data scarcity, we introduce \textbf{\ours}, a tactile dexterous world action model trained on robot and human data in three unified formats (\cref{fig:teaser}).
The formats standardize tactile signals, hand joints and arm motion so that heterogeneous sources can be pooled.
First, a \textbf{unified tactile latent} is produced by one tactile encoder that projects force signals, deformation maps and tactile images onto 67 tactile regions with normalized surface coordinates, so that contact force and contact location are written consistently across sensor types.
Second, \textbf{unified hand slots} place the independently actuated joints of any multi-fingered hand in 24 anatomical slots with common sign conventions, in direct correspondence with the tactile regions; a binary mask per hand marks the slots a hand fills, and coupled or absent joints take no slot.
Third, a \textbf{unified arm frame} keeps each robot's own base origin, rotates the axes to a common right-handed forward-left-up (FLU) convention, and writes arm motion as end-effector deltas, so that the same action moves every arm in the same direction.

Around these unified formats, we build a multi-source data pipeline that turns fragmented robot logs and egocentric human videos into an \hoursTotal{}-hour pre-training corpus.
To overcome the scarcity of real-robot tactile data, we develop TouchAnything-v2 (extending~\cite{touchanything}), a visual tactile estimator that predicts hand touch on \hoursEgo{} hours of sensorless egocentric human video from RGB frames and estimated 3D hand geometry.
Its estimates enter the same unified tactile latent. Tactile data therefore scale with egocentric video volume, and \shareTouchAll{}\% of the corpus supervises touch.
On the robot side, each source receives a written specification that is checked against the raw data, and every episode goes through an automated quality check; together they bring \hoursRobot{} hours of robot trajectories across embodiments, parallel grippers, dexterous hands and tactile sensors into the unified formats.
Finally, the pipeline annotates the corpus with subtask-level language: each episode is segmented into subtasks and each subtask is described.

With cross-embodiment heterogeneity absorbed by the unified formats, \ours requires no sensor-specific or hand-specific model branches.
It augments a coupled video-action diffusion Transformer backbone~\cite{openwam} with a tactile flow stream that reads from and writes to the backbone.
Trained with flow matching on the corpus, the model jointly predicts future video, actions and tactile latents.
Yet contact can change while the robot is still executing an action chunk.
At every control step, a tactile reflex therefore compares the measured touch with the predicted touch, both in the unified tactile latent.
When the two differ by more than a threshold, the reflex corrects the remaining actions and requests a new plan.
We train and evaluate the reflex in simulation.

\ours is pre-trained on the \hoursTotal{}-hour unified corpus (\hoursRobot{} hours of robot trajectories, \hoursEgo{} hours of egocentric human video with estimated touch and \hoursGlove{} hours of human recordings with tactile gloves).
We evaluate it on four simulation benchmarks that differ in hands and in tactile sensing---Bench2Dex~\cite{bench2dex} with fingertip touch on twelve hands, UniVTAC~\cite{univtac} with gel sensors on a gripper, and HandsOn~\cite{handson} and DexJoCo~\cite{dexjoco} without touch---and on ten real-robot tasks.
Among VLA models and WAMs (including models pre-trained on larger corpora), \ours achieves state-of-the-art performance across all four simulation benchmarks, outperforming the strongest baseline on HandsOn Core-50 (43.0\% vs.\ 29.1\%), Bench2Dex (69.3\% vs.\ 65.4\%), UniVTAC (93.0\% vs.\ 90.3\%) and DexJoCo (80.4\% vs.\ 65.3\%).
On HandsOn Core-50 and Bench2Dex, it also surpasses robot-use agents based on frontier foundation models (e.g., GPT-6 Astra).
On the ten real-robot tasks, \ours reaches 60.1\% average success against 45.8\% for OpenWAM, the strongest of five baselines.
Controlled experiments examine the mechanisms behind these results.
With the unified formats, performance keeps improving as the corpus grows, and an ablation that pools the same data without them shows their gain.
Removing the tactile modality lowers Bench2Dex success from 69.3\% to 63.9\%, and masking fingertip input at test time lowers success on four contact-sensitive real-robot tasks from 48.8\% to 37.5\%.
Perturbation trials show recovery with the tactile reflex, and transfer tests show adaptation to hands and tactile sensors outside the pre-training data.

In summary, our main contributions are fourfold:
\begin{enumerate}[leftmargin=1.5em,itemsep=2pt,topsep=3pt]
\item \textbf{Three unified formats.} We standardize tactile signals, hand joints and arm motion with a unified tactile latent that covers force signals, deformation maps and tactile images on 67 tactile regions, unified hand slots that apply to any multi-fingered hand in direct correspondence with those regions, and a unified arm frame for end-effector deltas, turning isolated data islands into a shared pool that enables cross-embodiment data scaling and transfer to new hands and sensors.
\item \textbf{Visual tactile estimation and a multi-source data pipeline.} We develop TouchAnything-v2 to estimate hand touch on \hoursEgo{} hours of egocentric human video and embed it in the unified tactile latent, bring \hoursRobot{} hours of robot trajectories into the unified formats through per-source specifications and auditing, and annotate the \hoursTotal{}-hour corpus with subtask-level language.
\item \textbf{\ours model and tactile reflex.} We augment a video-action diffusion Transformer with an optional tactile flow stream to jointly predict future video, actions and tactile latents without hardware-specific branches, so one model trains across mixed-modality corpora and deploys with or without sensors. Paired with a separately trained tactile reflex driven by the gap between measured and predicted touch, \ours combines chunk-level foresight with control-rate correction and early replanning.
\item \textbf{State-of-the-art results and controlled analysis.} \ours achieves state-of-the-art performance among VLA models and WAMs across four simulation benchmarks and ten real-robot tasks, and also surpasses robot-use agents based on frontier foundation models on HandsOn Core-50 and Bench2Dex. Controlled experiments further verify disturbance recovery with the tactile reflex, transfer to unseen hands and tactile sensors, and steady improvement as the unified corpus grows.
\end{enumerate}

\section{Unified Formats for Touch, Hands and Arm Motion}
\label{sec:unify}
Each training sample is a clip cut from one episode of a data source, and it carries some of five streams: camera video $V$, a language instruction $\ell$, robot state $q$, actions $A$ and tactile signals $T$.
Robot data provide $V$, $q$ and $A$, and sometimes $T$; human recordings with a tactile glove provide $V$ and $T$; and egocentric human video provides $V$ alone, to which we add touch estimated from the video (\cref{sec:data-touchanything}).
Every episode receives $\ell$ from one annotation pipeline (\cref{sec:data-language}).
In their raw form, however, $q$, $A$ and $T$ have different meanings across sources.
An action vector follows the vendor's joint order, units and signs, as well as the frame the dataset chose, and a tactile reading may be an image of a gel pad, a deformation map or an array of pressures.
A network that shares weights across sources would then receive the same number for different physical events; one source would thus contradict another.
Without a unified format, each combination of robot, hand and sensor can be pooled only with itself, and the scarce tactile and dexterous data remain split into small islands (\cref{fig:teaser}a).

We remove this mismatch with three unified formats (\cref{fig:teaser}b): a unified tactile latent, unified hand slots with one slot per anatomical joint axis, and a unified arm frame.
All three keep every joint a source actuates independently and every contact it localizes; in all three a given index or region refers to the same part of the body, and directional quantities follow a common sign convention across sources.
Touch and hand motion are addressed on one anatomy: a \emph{tactile region} names the surface of a segment of the hand, wrist, forearm or gripper, and a \emph{hand slot} names a joint axis between two segments (\cref{fig:slots}a).
Because joint angles and arm poses are already physical quantities, the hand format (\cref{sec:slots}) and the arm format (\cref{sec:frame}) are fixed conversions, which together yield one masked 80-dimensional state and action vector.
Tactile readings, in contrast, cannot be made comparable by a fixed rule; the tactile format (\cref{sec:touch}) therefore pairs a registry of regions with a learned encoder.
For each format we state how a source is written into it and how the mapping is checked; \cref{sec:data} reports what the checks found in the corpus.

\subsection{Unified tactile latent}
\label{sec:touch}

\begin{figure}[!tbp]
\centering
\widefig[13.9 0 12.6 0]{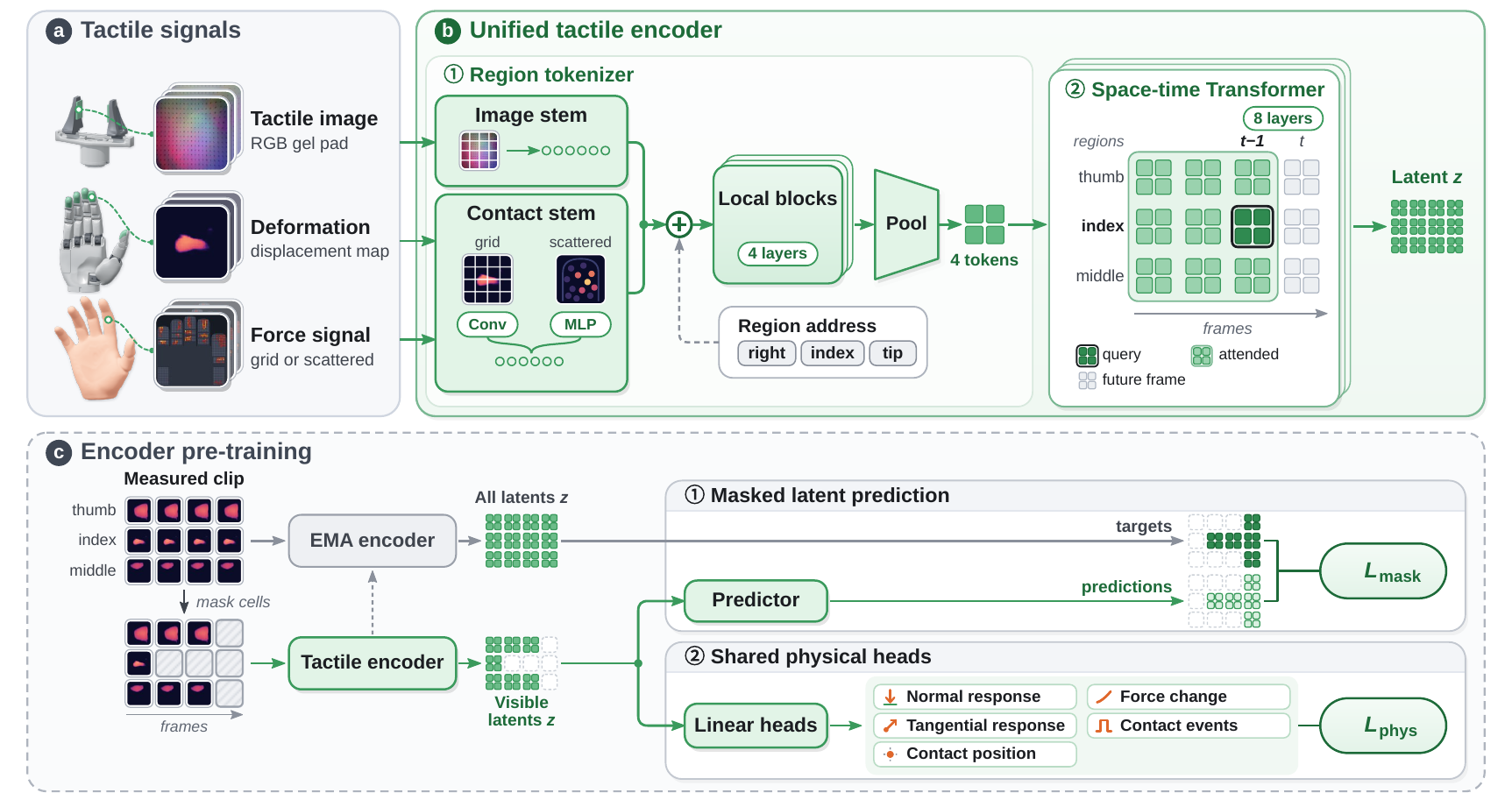}
\caption{\textbf{Unified tactile encoder.} (a) Each tactile region provides frames of one of three signal types. (b) \textcircled{\scriptsize 1} A region tokenizer, shared by all regions, encodes each region in each frame: tactile images pass through an image stem, deformation maps and force signals through a contact stem; the region address is added, and local blocks with pooling return four tokens. \textcircled{\scriptsize 2} A space-time Transformer lets each region attend to all regions in its own and earlier frames and returns the latent $z$. (c) Pre-training uses measured touch only: a predictor recovers the latents of masked cells (hatched) from the visible ones, with the latents of an EMA copy of the encoder as targets ($\mathcal{L}_{\text{mask}}$), and linear heads shared by all sensors read physical quantities ($\mathcal{L}_{\text{phys}}$).}
\label{fig:encoder}
\end{figure}

\paragraph{Regions and signal types.}
Tactile sensors differ in where they sit, in the quantity they report and in how their readings are laid out.
Vision-based sensors return a camera image of a gel pad~\cite{gelsight} or a deformation map computed from such an image.
Taxel arrays and gloves return normal or three-axis force, either on a grid or at taxels scattered over a curved surface.
Resolution ranges from a $240\times240$ map to a $4\times4$ pad.
Existing policies therefore keep a separate front-end for each sensor~\cite{ftp1}, so a new sensor needs a front-end of its own.
We instead read every contact sensor with one encoder and give it the placement and the type of each reading as inputs, rather than leaving them to be inferred.
The placement is one of 67 \emph{tactile regions} (\cref{app:regions}).
On each side, regions cover the fingertips, finger segments, palm, back of the hand, wrist and forearm, plus one region for hand contact that cannot be localized further; each gripper has three regions, and three generic surfaces complete the registry.
A region is addressed by side, member and segment, for example (right, index finger, tip). A fingertip of a glove and a fingertip of a robot hand thus share one address.
A position inside a region is given in normalized surface coordinates rather than in pixel or taxel indices.
The type is one of three signal types, defined by the reported quantity: tactile images, deformation maps and force signals.

\paragraph{Encoder.}
The encoder (\cref{fig:encoder}b; 23.9\,M parameters, \cref{tab:encoder-config}) turns readings of all three types into the same kind of token in two stages.
In the first stage, a \emph{region tokenizer} encodes each region of each frame independently.
The reading first enters a stem chosen by its type: an image stem for tactile images, and one contact stem for deformation maps and force signals, which both describe contact over a surface.
The contact stem reads a grid with convolutions and scattered taxels with an MLP applied to each taxel~\cite{lingbottouch}.
Every token also carries the embedding of its region address and a rotary encoding of its surface position.
Four local Transformer blocks then process the tokens of one region in one frame, and attention pooling reduces them to four tokens.
This pooling makes the output independent of sensor resolution: a $240\times240$ deformation map and a $4\times4$ pad both become four tokens per region and frame.
In the second stage, a \emph{space-time Transformer} of eight blocks attends across all regions and frames of a clip.
Its attention is causal in time, is biased by the distance between regions on the hand, and encodes time in seconds with a rotary encoding, which gives sources recorded at different rates one clock.
For a clip of $F$ frames the output is $z \in \mathbb{R}^{F \times R \times 4 \times 256}$, where $R$ is the number of regions the source covers; regions without a sensor produce no tokens, rather than tokens filled with zeros.

\paragraph{Pre-training.}
We pre-train the encoder with two losses (\cref{fig:encoder}c) on measured tactile streams alone, recorded by 17 tactile sensors on robots, hand-held grippers and tactile gloves (\cref{tab:sensors}).
Let $x$ be a clip of raw tactile readings, with $x_{r,t}$ the reading of region $r$ in frame $t$ (a tactile image, a deformation map or a force signal), and let $z_{r,t}$ be the tokens the encoder gives for it; we call the pair $(r,t)$ a cell.

The first loss is \emph{masked latent prediction}~\cite{ijepa,mae}.
For every clip of eight frames a set $M$ of cells is masked in one of three ways, chosen with equal probability: whole regions for the entire clip, each with a probability drawn between 0.3 and 0.6; the last one to four frames; or single cells, each with probability 0.5.
The encoder $f$ sees the clip without the masked cells, $x_{\setminus M}$; a predictor $g$ predicts the tokens of the masked cells; and the target $\bar z = \bar f(x)$ comes from an exponential-moving-average (EMA) copy $\bar f$ of the encoder that sees the full clip:
\begin{equation}
\mathcal{L}_{\text{mask}} = \frac{1}{|M|}\sum_{(r,t)\in M} \ell\big(g(f(x_{\setminus M}))_{r,t},\; \bar z_{r,t}\big),
\label{eq:enc-mask}
\end{equation}
where $\ell$ is the smooth-$\ell_1$ loss and the targets are centered per region and sensor within the batch and scaled per dimension.
The momentum of $\bar f$ rises from 0.996 to 0.9995 on a cosine schedule.
This loss learns a representation of contact without labels.

The second loss trains \emph{physical heads} $h_k$, linear readouts shared by all sensors, one for each physical quantity $k$:
\begin{equation}
\mathcal{L}_{\text{phys}} = \sum_{k} \lambda_k\, \frac{1}{|V_k|}\sum_{(r,t)\in V_k} \ell_k\big(h_k(z_{r,t}),\; y^{k}_{r,t}\big),
\label{eq:enc-phys}
\end{equation}
where the sum runs over the heads, $y^k$ is the measured value of quantity $k$, $V_k$ holds the visible cells of the sources that provide it, and $\ell_k$ and $\lambda_k$ are the loss and the weight of head $k$.
The heads read a $4\times4$ map of the contact over the surface of the region ($\lambda{=}50$), the logarithm of the contact force in newtons ($\lambda{=}1$), the contact centroid ($\lambda{=}10$), the change of the force over 33, 100 and 300\,ms ($\lambda{=}5$), whether a contact began or ended in the last 100\,ms ($\lambda{=}0.1$), and the mean tangential response ($\lambda{=}1$).
For $\ell_k$, contact events use a cross-entropy loss and the other heads a smooth-$\ell_1$ or squared loss; in the contact map and the force change, cells in contact count five times.
The total loss is $\mathcal{L}_{\text{mask}} + \mathcal{L}_{\text{phys}}$ (\cref{tab:encoder-config}).
Because one linear head must read the same force from a glove and from a deformation map, it pulls the tokens of both into one arrangement; together with the shared contact stem, this is what aligns the sensors.
Gridded maps are also fed as a few dozen virtual taxels while the targets still come from the full map~\cite{lingbottouch}, which ties sparse layouts to dense ones without paired recordings.

\paragraph{Checks and use in \ours.}
Unlike a fixed conversion rule, a learned encoder cannot be verified by inspecting the data, so we test the alignment directly: a readout of force or contact position fitted on one sensor is applied to another sensor without adaptation (\cref{sec:exp-encoder}).
In \ours, the frozen encoder maps the tactile history to input tokens, and at every predicted instant it encodes the history up to that instant to form the generation target (\cref{sec:bridge}).
The world action model thus never sees a raw tactile array, and one tactile stream serves every sensor.
Touch estimated from human video enters in the same way, as one more sensor on the hand regions; it trains the world action model only and is not used to pre-train the encoder (\cref{sec:data-touchanything}).

\subsection{Unified hand slots}
\label{sec:slots}

\begin{figure}[!tbp]
\centering
\widefig[12.6 0 15.2 0]{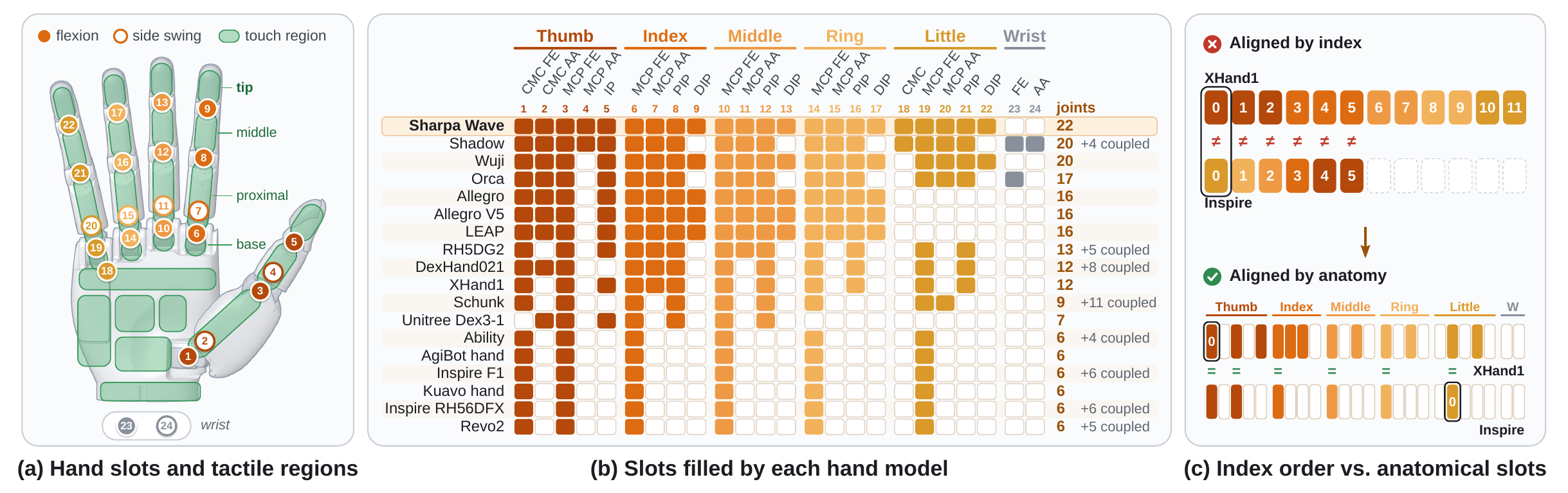}
\caption{\textbf{Unified hand slots.} (a) The 24 slots, one per anatomical joint axis, on a 22-joint hand; the two wrist slots, which this hand lacks, are drawn below it. The tactile regions of \cref{sec:touch} cover the surfaces between the joints. (b) The slots filled by each hand model, ordered from 22 to 6 actuated joints; coupled joints take no slot. Any other hand is assigned by the same rule. (c) In vendor order, the same index refers to different joints: index 0 is a thumb joint on XHand1 and a little-finger joint on the Inspire hand. In slots, the joints that the two hands share fall in the same dimensions.}
\label{fig:slots}
\end{figure}

\paragraph{Slots and sign conventions.}
Robot hands differ in their number of joints and in the order, units and signs with which vendors list them, so the same index of a raw action vector can be the thumb on one hand and the little finger on another (\cref{fig:slots}c).
We therefore describe every hand by 24 \emph{slots}, one per anatomical joint axis (\cref{fig:slots}a).
Each slot is a flexion (FE) or a side-swing (AA) axis at one anatomical joint (CMC, MCP, PIP, DIP or IP).
The thumb has five slots: flexion and side swing at its base (CMC) and at its middle joint (MCP), and its tip joint (IP).
The index, middle and ring fingers have four each: flexion and side swing at the knuckle (MCP), and flexion at the two finger joints (PIP and DIP).
The little finger has the same four plus a palm-arch joint at its base.
Two wrist axes that are built into the hand itself, beyond the arm's flange, complete the 24.
Each slot has a fixed positive direction: flexion closes the hand and side swing moves toward the little finger, so a positive value means the same motion on every hand.
Angles are in radians, whereas hands commanded by opening amounts keep their native scale and are aligned in direction only; per-embodiment normalization absorbs the remaining differences in scale (\cref{sec:data-sampling}).

\paragraph{Assignment and mask.}
A joint of a hand model goes to the slot at its anatomical position, never to the next free index.
Two cases require a convention, which we fix once for all hands.
(i) A coupled joint that mechanically follows another joint receives no slot and is not trained, because the hand's controller reproduces it.
(ii) A thumb with one base joint followed by two bending joints with parallel axes, common on 12-DoF hands, fills base flexion, middle-joint flexion and tip, and leaves both side-swing slots empty.
A single binary mask per hand then marks the slots filled by an independently actuated joint; every other slot, whether the hand lacks that joint or the joint is coupled, carries no supervision (\cref{sec:frame}).
Under this rule, 18 hand models with 6 to 22 actuated joints fill one table (\cref{fig:slots}b).
The Shadow hand, for example, has 24 joints, four of which are coupled, and fills 20 slots.
The pre-training corpus contains twelve hand models (\cref{sec:data-corpus}); slots are assigned for 18, which lets a hand outside the corpus enter through its row of the table alone. The twelve hands of Bench2Dex, five of them absent from the corpus, are fine-tuned and evaluated through these assignments (\cref{sec:exp-newhand,sec:exp-bench}).

\paragraph{Verification.}
The slot assignment of a hand model is derived from its kinematic description, which gives the independent joints and their axes.
A dataset may still reorder, rescale or mirror the vendor's joint list, so we check the assignment against the recorded data of every dataset with four tests:
(1) the values of each slot must stay within the joint's limits;
(2) in frames where the thumb and index finger pinch, forward kinematics must bring the two fingertips together under the assumed mapping, and not under a swapped or sign-flipped one;
(3) neighboring fingertips must not interpenetrate; and
(4) frames selected by extreme joint values must show the matching posture in the camera images.
A dataset's actions are used only after its assignment passes these tests; \cref{sec:data-audit} reports how often the conventions of vendors and datasets disagreed with the slots.

\subsection{Unified arm frame}
\label{sec:frame}

\paragraph{Frame, state and action.}
Arm poses are physical quantities and need no learned encoder, but datasets store them in different frames and with different rotation conventions.
We describe each arm by the pose $(\vp_t, R_t)$ of its flange in the robot's own base frame, with the axes rotated to one right-handed convention, $x$ forward, $y$ left and $z$ up (FLU).
The origin of the base frame is left where each robot defines it, and a single-arm robot fills the dimensions of one arm.
The state holds the absolute flange pose.
An absolute pose is specific to one embodiment, since a position is meaningful only relative to that robot's base and workspace, and the state is normalized per embodiment; the origins of different robots therefore need not be aligned.
The action, in contrast, must describe the same motion on every robot and is therefore written relative to the current pose.
For the action $k$ steps after the current step $t$, with $k = 1, \dots, H$ over an action chunk of $H$ steps (\cref{sec:model}),
\begin{equation}
\Delta\vp_k = \vp_{t+k} - \vp_t, \qquad \Delta R_k = R_{t+k} R_t^{\top},
\end{equation}
and every rotation, in the state and in the action, is written in the 6D representation~\cite{zhou6d}.
Because both poses lie in the same base frame, the difference cancels the base origin and any fixed rotation of the tool mount, the two quantities that datasets record least consistently.
The FLU axes then make the same action move every arm in the same direction.
A source therefore has to agree with the others only on the direction of its base axes, the decoding of its rotations, the reference point on the arm and the time step, and these are what we verify.
A parallel gripper adds its opening, from 0 when closed to 1 when fully open.
The state is the measured opening, and the action at step $k$ is the recorded command, or the opening measured at $t+k$ where the source records no command.

\paragraph{Verification.}
The pose a dataset stores is often not in the frame that its field name claims. Every robot therefore passes one of three checks, chosen by what it records (\cref{app:arm}).
When both joints and a pose are recorded, we compute the flange pose from the joints by forward kinematics and compare its motion from frame to frame with the motion of the stored pose; once the two agree, we use whichever is already in the base frame.
When only the joints are usable, we use forward kinematics and check the workspace (the left arm at positive $y$ and both arms in front of the base) and the direction of motion in the video.
When only a pose is recorded, no joints are available for comparison, and we use a rigidity constraint inside the data.
These sources store two poses per arm, one at the wrist and one at the tool.
The two are rigidly connected, so the offset of the tool expressed in the wrist frame must be constant.
We compute this offset under every candidate decoding of the rotation, and only the correct one keeps it constant.
The quaternions of InternData-A1~\cite{interndata} leave a residual of 0.00\,mm when read in $(w,x,y,z)$ order and of 28 to 158\,mm in $(x,y,z,w)$ order; the rotations of RH20T~\cite{rh20t} leave 0.00\,mm when read as rotation vectors and 6 to 38\,mm as Euler angles.
The workspace and the direction of the tool are then checked for plausibility.
For grippers, the direction of the opening conversion is checked in camera frames at the smallest and largest raw values.
The time step is checked on every source with actions: the offset between command and state is the lag at which the action at $t$ best agrees with the state at $t+k$.
Arm dimensions stay masked wherever a check cannot be made, namely when the kinematic model, the torso pose or the transform between two arm bases is unknown (\cref{app:arm}).

\paragraph{One vector for arm, gripper and hand.}
The state $q$ and the action $A$ share one 80-dimensional layout.
Each side has 34 dimensions: 3 for arm position, 6 for rotation, 1 for gripper opening and the 24 hand slots; the remaining 12 are reserved for head, torso and base.
Only the arm pose enters the action as a relative motion, whereas gripper openings and hand slots are absolute targets in the action and measured values in the state.
A per-dimension mask marks what an embodiment actuates and what passed verification.
Masked dimensions carry no supervision: they are excluded from the action loss, which is averaged over the valid dimensions of each sample, and are set to zero in the state input.

\section{Building the Pre-training Corpus}
\label{sec:data}

The pre-training corpus spans \hoursTotal{} hours across \numSources{} human and robot sources, all mapped into the unified formats of \cref{sec:unify}.

\subsection{Corpus composition}
\label{sec:data-corpus}

\begin{figure}[!tbp]
\centering
\widefig[10.6 0 10 0]{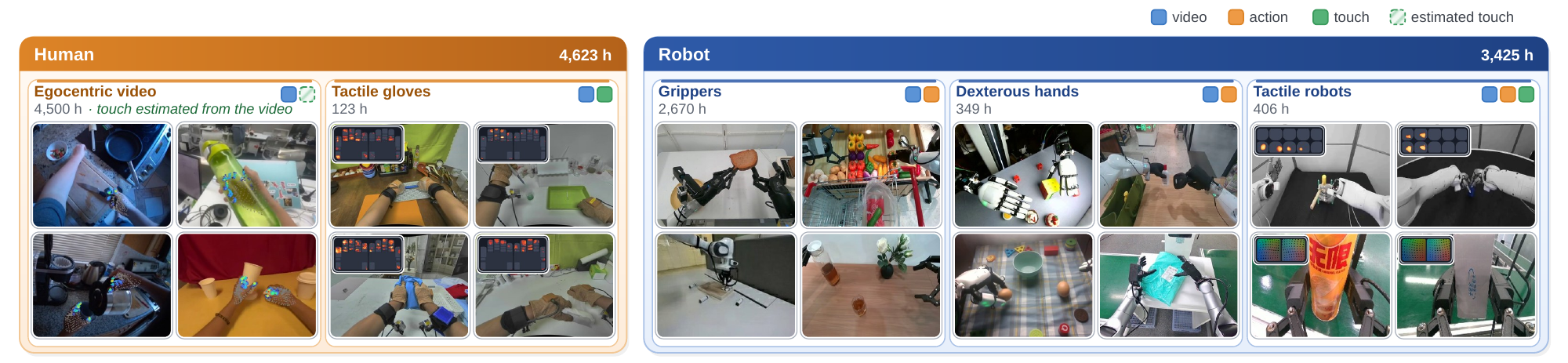}
\caption{\textbf{Pre-training corpus}, \hoursTotal{} hours in five tiers: human data (egocentric video and recordings with tactile gloves) and robot data (grippers, dexterous hands and tactile robots), each with frames from different tasks. On egocentric video, the contact drawn on the hands is estimated by TouchAnything-v2. Insets show the touch measured at the same instant: glove pressure on both hands, the deformation maps of the five fingertips of each hand, and the RGB gel images of the two gripper jaws. Colored squares mark the modalities each tier supervises. Signal types and hand models are shown in \cref{fig:encoder,fig:slots}.}
\label{fig:data}
\end{figure}

We group the \numSources{} sources into five tiers by the modalities they provide (\cref{fig:data}; full list in \cref{tab:data}).
Three robot tiers provide \hoursRobot{} hours with actions, and two human tiers provide \hoursHumanTouch{} hours with touch.

\paragraph{Grippers.}
Single-arm and bimanual robots with parallel grippers form the largest action tier at \hoursGrip{} hours.
They supervise arm motion, gripper opening and visual manipulation dynamics, without surface touch.

\paragraph{Dexterous hands.}
Robots with multi-fingered hands that supply no touch to the corpus contribute \hoursDex{} hours across thirteen datasets.
Two of them, RoCo~\cite{roco} and the Sharpa part of FTP-1~\cite{ftp1}, do record fingertip deformation maps; these maps pre-train the tactile encoder (\cref{tab:sensors}) but are not used as touch supervision here, so both sources count as action-only data.
Together with the tactile hands below, they bring the corpus to twelve hand models with 6 to 22 actuated joints: Sharpa Wave, Wuji, Shadow, LEAP~\cite{leaphand}, Allegro, XHand1, Unitree Dex3-1~\cite{unitree_g1_dex3_blockstacking}, Inspire RH56, Inspire F1, Ability and the hands of the Kuavo and AgiBot robots.
Some hands are represented by little data: the Shadow hand, for instance, appears only in RealDex~\cite{realdex}.
The largest sources hold 30 to about 100 hours, whereas seven of the thirteen hold less than 20 hours each, too little to train a model on their own.

\paragraph{Tactile robots.}
Robots that record both actions and surface touch provide \hoursDexTouch{} hours.
Of these, \hoursDexTouchHand{} hours come from dexterous hands and \hoursGripTouch{} hours from a gripper with gel pads.
Combined with the \hoursDex{} hours of touch-free hands, dexterous-hand actions total \hoursDexAll{} hours.
Most tactile hand data come from SharpaDex~\cite{sharpadex}, whose fingertip sensors provide deformation maps, and WujiTacData, whose hand carries arrays of pressure taxels.
Four smaller sources add two Ability hands with fingertip pressure sensors (HATO~\cite{hato}), Allegro and Inspire F1 hands with fingertip force sensors (HRDexDB~\cite{hrdexdb}), and an Allegro hand covered with three-axis magnetic taxels (T-Dex~\cite{tdex}, TAVI~\cite{tavi}).
The single gripper source is the QINGLOONG part of FTP-1~\cite{ftp1}, whose jaws carry gel pads recorded as RGB tactile images---the only robot tactile images in the corpus.

\paragraph{Egocentric video.}
Egocentric human video forms the largest tier: \hoursEgo{} hours sampled from three public datasets, EgoDex~\cite{egodex}, EgoVerse~\cite{egoverse} and Egocentric-10K~\cite{egocentric10k}.
Because it has neither robot actions nor tactile sensing, we label all of it with TouchAnything-v2 (\cref{sec:data-touchanything}), so that it supervises both video and touch prediction.

\paragraph{Tactile gloves.}
Human recordings with pressure-taxel gloves contribute \hoursGlove{} hours from TouchScale~\cite{touchscale} and Xspark~\cite{xspark_humantouch}, the only measured touch on human hands in the corpus.

\paragraph{Pooling across islands.}
Without unified formats, a model can pool only data sharing one hand layout and one tactile format; the largest such pool here is SharpaDex at \islandMax{} hours, followed by WujiTacData and each of the two gloves at under 100 hours (\cref{tab:data}).
Under the unified formats of \cref{sec:unify}, dexterous-hand actions pool to \hoursDexAll{} hours and all robot actions to \hoursRobot{} hours.
Measured touch likewise pools to \hoursTouch{} hours, and to \hoursTouchAll{} hours with estimated touch.
A source of only a few hours with an unusual hand still contributes to this pool, because it trains slots and regions that other sources also train.

\subsection{Source admission and episode quality checks}
\label{sec:data-audit}

Unified formats help only if every source is mapped into them accurately. Each dataset therefore passes two gates: a verified source specification and an automated quality check on every episode.

\paragraph{Source audit results.}
Applying the hand and arm checks of \cref{sec:slots,sec:frame} exposes widespread discrepancies across public robot data.
The 18 hand models of the slot table (\cref{fig:slots}b) have 398 actuated joints, counting left and right hands separately where both exist.
On these joints the vendor's sign disagrees with the slot convention for 41\% of the finger side-swing joints and 19\% of the thumb-base joints.
The datasets add errors of their own, in units, in joint order and in the order of the two hands; pooled without correction, each of them would give the model contradictory targets.
Arm poses show similar mismatches (\cref{app:arm}).
Six robots store a pose that is not in the frame its name claims or that does not follow the joints: RW-RL G2A (arm-base frame, $Y$ down), RW-RL R1 Lite (torso pitched $26^\circ$), RealSource-World~\cite{realsourceworld} (separately tilted arm bases), WujiTacData (head-camera frame), AgiBot G1 in RoboCOIN~\cite{robocoin} (computed assuming an upright torso while leaning ${\sim}25^\circ$), and RoCo~\cite{roco} (tool pose moving $2.5\times$ the arm).
Other sources use undocumented rotation conventions, including $(w,x,y,z)$ quaternions and extrinsic Euler angles.

\paragraph{Per-source specification.}
Each source therefore enters through a written specification checked against raw data rather than documentation.
It fixes the action semantics (recorded command, next state or copy of the state), the units, the time offset between command and state, the slot and region assignments (\cref{fig:slots}b, \cref{app:regions}) and the frame conversion (\cref{app:arm}), each found with the checks of \cref{sec:unify}.
Sources with unverifiable action semantics supervise only video, or video and touch, and unverifiable action dimensions are masked rather than zero-filled.
Alongside the slot table, we will release the dataset-specific specifications with their supporting evidence.

\paragraph{Episode quality check.}
Every episode is then checked automatically in two passes, so that thresholds adapt to the noise of each robot.
The first pass samples each source per embodiment and data layout and estimates, for every joint group, the noise level in stable windows and the thresholds of the checks below.
The second pass scores every episode against the statistics of its own embodiment and marks it \emph{pass}, \emph{fail} when a hard check fires, or \emph{incomplete} when a required check cannot be evaluated.
Only episodes that pass enter training and language annotation.
Hard checks span four categories:
\begin{itemize}[leftmargin=1.5em,itemsep=1pt,topsep=2pt]
\item \emph{Integrity.} All videos must decode cleanly, frame counts must agree across cameras and numeric streams, and timestamps must increase monotonically.
\item \emph{Video.} Episodes fail on single-frame brightness flashes that immediately recover, camera freezes over $2\,\mathrm{s}$ during robot motion, over- or under-exposure on model views, persistent head-camera blur, or shake on egocentric and hand-held cameras.
\item \emph{Trajectory.} Episodes fail on state or action spikes (residual from a smoothed trajectory and its first and second differences all exceeding embodiment thresholds for at least $0.1\,\mathrm{s}$ in state or $0.2\,\mathrm{s}$ in action), raw end-effector pose jumps, invalid quaternions or out-of-range states.
\item \emph{Action--state agreement.} After choosing the best lag within $0.5\,\mathrm{s}$, action and state must move in the same direction. Arm joints and end-effector positions fail when their correlation is below $0.7$ and they move in opposite directions for more than $8\%$ of the time the state clearly moves. Fingers and grippers fail when a joint reverses for more than $8\%$ of its motion time, with at least $0.5\,\mathrm{s}$ of continuous reversal.
\end{itemize}
Motion below the noise level, joints that move for less than $0.5\,\mathrm{s}$ in total, and static intervals at the start and end of an episode are logged as exempt rather than failed.

\begin{figure}[!tbp]
\centering
\includegraphics[width=\linewidth]{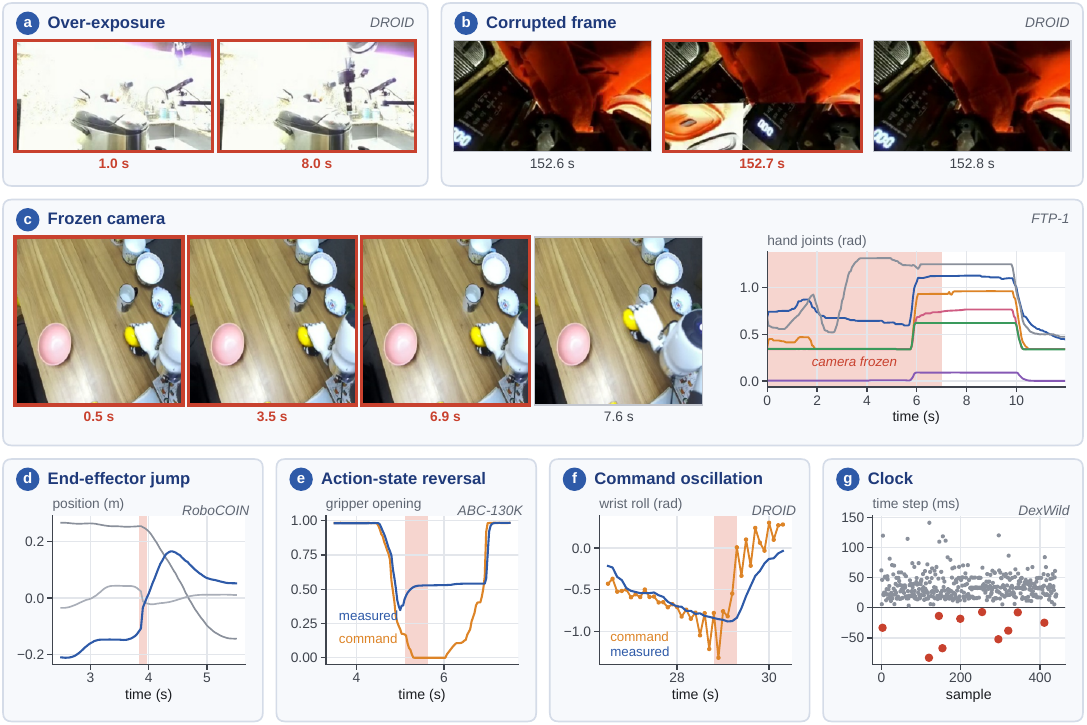}
\caption{\textbf{Episodes removed by the quality check}, read from the raw data at the intervals that the check reports (shaded; failing frames outlined in red). (a) An external camera of DROID that is overexposed for the whole episode. (b) One torn frame of a DROID wrist camera between two intact ones, caught by the brightness-flash check. (c) An egocentric camera of FTP-1 that repeats one image for 7.0\,s while the hand joints, plotted on the right, keep moving. (d) A measured end-effector position in RoboCOIN that jumps by 0.12\,m within 0.13\,s. (e) A gripper command in ABC-130K~\cite{ABC} that closes while the measured opening widens. (f) A commanded wrist roll in DROID that alternates from frame to frame while the measured roll stays smooth. (g) Time steps of one DexWild recording, ten of which are negative (red).}
\label{fig:qc}
\end{figure}

\paragraph{What the check removes.}
Failure rates range from under $0.1\%$ to $11.6\%$ per source, and the failures are concrete corruptions (\cref{fig:qc}).
Some corrupt the video while the numeric streams remain plausible: a washed-out camera across a DROID~\cite{droid} episode, a torn DROID wrist frame, or an FTP-1~\cite{ftp1} egocentric camera frozen for $7.0\,\mathrm{s}$ while the hand moves.
Others corrupt the signals while the video stays clean.
In a RoboCOIN~\cite{robocoin} episode the measured end-effector position jumps by $0.12\,\mathrm{m}$ within $0.13\,\mathrm{s}$; in an ABC-130K~\cite{ABC} episode the gripper command closes while the measured opening widens, for $32\%$ of the gripper's motion; and in a DROID episode the commanded wrist orientation alternates between two values from one frame to the next.
Still others break the time base, including $4{,}802$ RW-RL records with mismatched video and numeric lengths and $378$ DexWild~\cite{dexwild} records with backward timestamps (\cref{fig:qc}g).
Without filtering, \ours would learn these corruptions as dynamics: a frozen frame as a scene that does not respond, a reversed command as inverted motion, and a jump as a feasible velocity.

\subsection{TouchAnything-v2: Scaling touch with sensorless egocentric video}
\label{sec:data-touchanything}

\begin{figure}[!tbp]
\centering
\widefig[13.9 0 13.9 0]{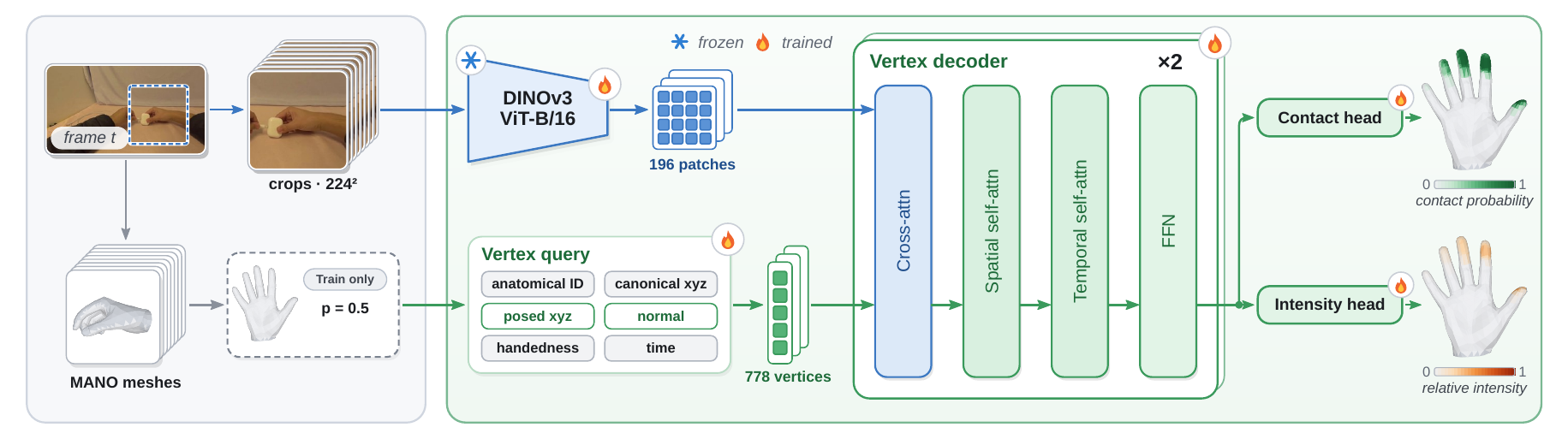}
\caption{\textbf{TouchAnything-v2.} Left: the input is a window of eight egocentric frames, cropped around the hand, with a MANO hand mesh estimated for each frame. During training, the posed mesh is replaced by a fixed template with probability 0.5, so that contact cannot be read from the pose alone. Right: a DINOv3 encoder turns each crop into patch tokens, and every mesh vertex forms a query from its identity, position, normal, handedness and time. Two decoder blocks let each vertex attend to the patches of its frame, to the other vertices and to itself across frames. Two heads predict a contact probability and a relative intensity for the palmar vertices, shown here for frame $t$ (accuracy in \cref{tab:touchanything}).}
\label{fig:touchanything}
\end{figure}

Egocentric human video is the largest and fastest-growing tier, yet it has no tactile sensing.
We therefore label all \hoursTouchEst{} hours of it with TouchAnything-v2 (extending~\cite{touchanything}), which predicts palmar contact probabilities and per-source normalized relative tactile intensities from monocular RGB video and estimated 3D hand geometry (\cref{fig:touchanything}).

\paragraph{Model.}
TouchAnything-v2 operates on short multi-frame clips, for which 3D hand meshes are estimated offline in every frame.
It crops each hand from the source frames with the union of the 2D bounding boxes of its projected mesh, resizes the crop to a fixed resolution, and extracts patch features frame by frame with a pre-trained DINOv3~\cite{dinov3} ViT-B/16, of which only the last two of twelve blocks are fine-tuned.
A decoder then reasons over all vertices of the MANO hand mesh~\cite{mano} jointly.
The query of each vertex combines its fixed anatomical identity, its canonical coordinates on a normalized template, its posed coordinates in the current frame, its surface normal, and encodings of handedness and time.
Each decoder block applies three attention operations in turn.
Cross-attention lets each vertex query the patch features of its own frame for appearance, contact and occlusion cues; spatial self-attention over the vertices is biased by their graph distance on the fixed MANO hand mesh; and temporal self-attention links each vertex to itself across the clip in both directions.
Two heads then predict, for every vertex, a contact probability and a dimensionless relative intensity.

\paragraph{Training.}
A monocular predictor can learn a shortcut from finger bending to contact.
To discourage it, training replaces the posed meshes of a whole clip by a static canonical hand template with probability $0.5$ and recomputes the surface normals from the template, so that pose cannot leak through them.
Vertex correspondence is preserved, so the decoder must infer contact and intensity from visual interaction cues rather than from pose.
The model is trained jointly on contact derived from geometry and on real tactile-sensor recordings, and only the 404 palmar vertices are supervised.

\paragraph{Accuracy.}
We compare TouchAnything-v2 with the concurrent estimator HOPE~\cite{hope} under one protocol, with matched inputs and scoring on valid palmar vertices (\cref{tab:touchanything}).
TouchAnything-v2 outperforms HOPE in Full F1 on all seven held-out splits---ARCTIC~\cite{arctic}, DexYCB~\cite{dexycb}, OpenTouch~\cite{opentouch}, PVDB~\cite{pressurevision}, HOT3D~\cite{hot3d}, TouchScale~\cite{touchscale} and HRDexDB---by $4.08$ to $20.49$ percentage points, and on the unseen H2O~\cite{h2o} and OakInk2~\cite{oakink2} by $10.78$ and $10.53$ points.
Averaged over the nine datasets, Full F1 rises from 40.42\% to 54.26\% and AP from 37.50\% to 54.11\%.
It also produces far fewer false contacts on hand frames without contact: NegFP drops from 62.97\% to 25.65\% on average and is lower on seven of the eight datasets where it is defined.
\Cref{app:temporal-tactile} shows its estimates over time on egocentric clips.

\paragraph{Building tactile egocentric video data.}
The two outputs play different roles: the contact probability selects the vertices, and the relative intensity is what enters the tactile encoder (\cref{sec:touch}).
A palmar vertex whose contact probability is above $0.5$, the threshold used in \cref{tab:touchanything}, keeps its predicted intensity; all other vertices are discarded.
Each kept vertex is assigned to the fingertip, finger-segment or palm-area region it lies on (\cref{app:regions}), and its relative intensity enters the contact stem as a point at the vertex's surface coordinate in that region.
Estimated touch is registered as a sensor of its own, is excluded from encoder pre-training (\cref{sec:touch}), and is counted apart from measured touch.
With it, touch on human hands grows from \hoursGlove{} to \hoursHumanTouch{} hours, leaving no human source as video only.
Total touch-supervised data expand from \hoursTouch{} hours to \hoursTouchAll{} hours (\shareTouchAll{}\% of the corpus).
Because the intensity is per-source normalized and dimensionless rather than in newtons and lacks shear, we expect it to supervise when and where the hand touches more reliably than how hard.

\subsection{Subtask segmentation and captioning}
\label{sec:data-language}

\begin{figure}[!t]
\centering
\includegraphics[width=\linewidth]{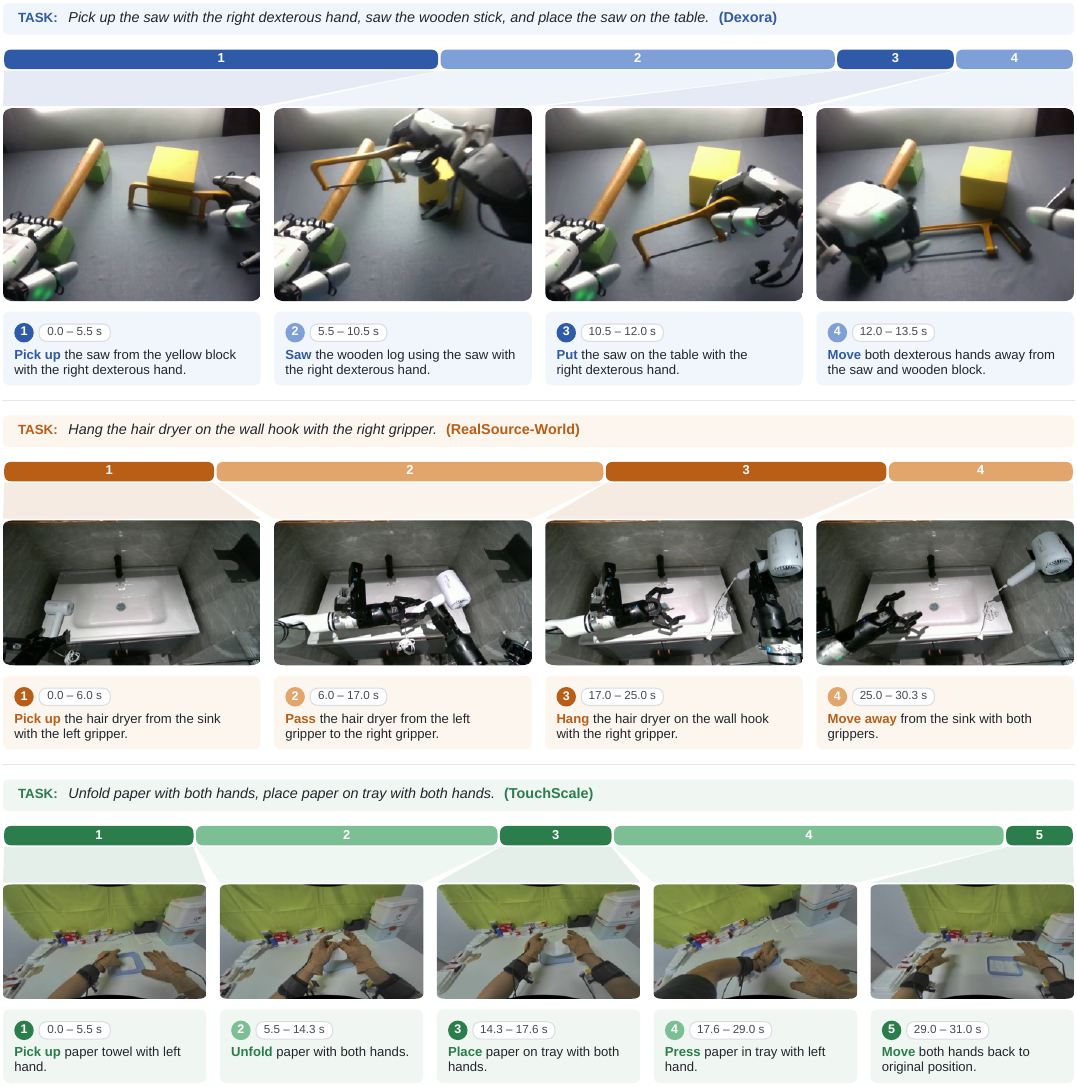}
\caption{\textbf{Subtask annotation of three episodes}: sawing with a dexterous hand (Dexora), a handover between two grippers (RealSource-World) and paper unfolding by human hands in tactile gloves (TouchScale). Each episode shows its task description, its subtasks on the time axis and, for each subtask, a middle frame, the interval and the caption. The text is the stored output of the pipeline, with only the first letter and the final period normalized; we checked each caption against frames from the start, middle and end of its subtask.}
\label{fig:annotation}
\end{figure}

Because raw datasets provide inconsistent, coarse or missing instructions, we annotate every episode that passes quality control with a single two-stage pipeline built on Flora~\cite{flora}: a temporal segmenter cuts the video into subtasks, and a captioner describes each subtask and the full episode (\cref{fig:annotation}).

\begin{table}[!tbp]
\centering
\small
\setlength{\tabcolsep}{4.5pt}
\caption{\textbf{Contact estimation on human video}: right-hand palmar contact (\%) of HOPE and TouchAnything-v2 (TA-v2) on matched test frames. The upper block holds held-out test splits of training sources, the middle block datasets not seen in training. Macro means weight datasets equally; the NegFP mean covers eight datasets, since the OpenTouch test set has no negative hand frames. TA-v2 is shaded.}
\label{tab:touchanything}
\begin{tabular}{@{}l *{4}{r >{\columncolor{oursblue}}r}@{}}
\toprule
 & \multicolumn{2}{c}{Full F1 $\uparrow$} & \multicolumn{2}{c}{Palm F1 $\uparrow$} & \multicolumn{2}{c}{AP $\uparrow$} & \multicolumn{2}{c@{}}{NegFP $\downarrow$} \\
\cmidrule(lr){2-3}\cmidrule(lr){4-5}\cmidrule(lr){6-7}\cmidrule(l){8-9}
Dataset & HOPE & TA-v2 & HOPE & TA-v2 & HOPE & TA-v2 & HOPE & TA-v2 \\
\midrule
ARCTIC     & 60.93 & \best{65.01} & 36.89 & \best{38.45} & 61.69 & \best{67.68} & 31.13 & \best{19.14} \\
DexYCB     & 49.19 & \best{58.63} & 23.59 & \best{27.22} & 45.12 & \best{55.36} & 82.49 & \best{9.95} \\
OpenTouch  & 50.32 & \best{69.99} & 38.22 & \best{63.20} & 61.03 & \best{78.57} & -- & -- \\
PVDB       & 34.87 & \best{54.46} & 16.71 & \best{42.76} & 23.33 & \best{60.75} & \best{24.02} & 27.98 \\
HOT3D      & 45.02 & \best{64.56} & 17.75 & \best{49.83} & 38.50 & \best{64.58} & 78.24 & \best{18.79} \\
TouchScale & 24.03 & \best{34.48} & 7.41 & \best{13.22} & 16.52 & \best{31.98} & 61.72 & \best{36.45} \\
HRDexDB    & 44.87 & \best{65.36} & 8.08 & \best{18.73} & 43.39 & \best{65.82} & 66.48 & \best{4.25} \\
\midrule
H2O        & 18.92 & \best{29.70} & 5.41 & \best{22.12} & 15.77 & \best{23.87} & 84.77 & \best{55.46} \\
OakInk2    & 35.65 & \best{46.18} & \best{8.88} & 8.82 & 32.11 & \best{38.41} & 74.89 & \best{33.23} \\
\midrule
Mean, unseen (2) & 27.28 & \best{37.94} & 7.14 & \best{15.47} & 23.94 & \best{31.14} & 79.83 & \best{44.34} \\
Mean, all (9)    & 40.42 & \best{54.26} & 18.11 & \best{31.60} & 37.50 & \best{54.11} & 62.97 & \best{25.65} \\
\bottomrule
\end{tabular}
\par\smallskip
\begin{minipage}{0.98\linewidth}\footnotesize
Full F1 covers the palmar surface (404 vertices) and Palm F1 the palm (126 vertices). F1 and NegFP use threshold 0.5; AP uses 1,000 score bins. NegFP is the fraction of negative hand frames with any false contact.
\end{minipage}
\end{table}

\paragraph{Segmentation.}
Flora-TempSeg, a video-language model with 9\,B parameters, reads each episode in overlapping $16\,\mathrm{s}$ windows sampled at $4\,\mathrm{Hz}$.
Within each window, it returns subtask start and end times over the central $12\,\mathrm{s}$ at $0.05\,\mathrm{s}$ resolution; the $2\,\mathrm{s}$ margins on either side supply context without emitting segments, and continuation flags join subtasks across windows.
The prompts differ between robots and human hands and state what counts as a subtask.
Taking an object and delivering it are separate when both are visible, a handover and a failure followed by its retry form separate segments, and rest is an interval of its own rather than a gap.
Contacts, adjustments and pauses that serve the same goal, in contrast, stay in one subtask.

\paragraph{Captions.}
Flora-Captioner writes one sentence per subtask plus an episode task description under three consistency rules.
First, the end effector is named from the source specification (``dexterous hand'', ``gripper'' or ``hand'' for a human hand) rather than guessed from the dataset name, with ``left'' or ``right'' included only when visible.
Second, verbs come from a prompt vocabulary of 147 manipulation actions (from \emph{grasp}, \emph{insert} and \emph{screw in} to \emph{thread through}, \emph{peel off} and \emph{fan out}); descriptions fitting none are kept as written and flagged for review rather than forced into the nearest verb.
Third, an automated audit flags captions with a missing actor, a noun contradicting the source, or a robot and person bound to one actor.

\paragraph{Output.}
Each episode stores its subtask intervals and captions, task description, audit result, and provenance (source video hash, frame interval, sampled timestamps, and model and prompt versions).
During training, the language condition is the task description or the caption of the current subtask, each with probability $0.5$.
Because captions are model-generated without manual verification, we use them only for conditioning and do not evaluate on them.

\subsection{Data mixture and normalization}
\label{sec:data-sampling}

Batches are homogeneous in the modalities they supervise (video and actions; video, actions and touch; or video and touch), and sources are sampled in proportion to physical hours.
Normalization statistics are computed exclusively on training episodes that pass the quality check (\cref{sec:data-audit}).
Robot states and actions use per-embodiment robust quantile statistics, whereas tactile latents are standardized per sensor, region and latent dimension, with estimated touch treated as a sensor of its own.
Arm deltas are normalized per embodiment with a symmetric range, so zero motion stays zero and every direction keeps its sign; only the magnitude is rescaled.
Videos are re-encoded to a common resolution; we verified that transcoding changes the latents of the video autoencoder less than a 5\% change in brightness does.

\section{TouchWAM: A Tactile World Action Model}
\label{sec:model}

\begin{figure}[!tbp]
\centering
\widefig[11.9 0 11.3 0]{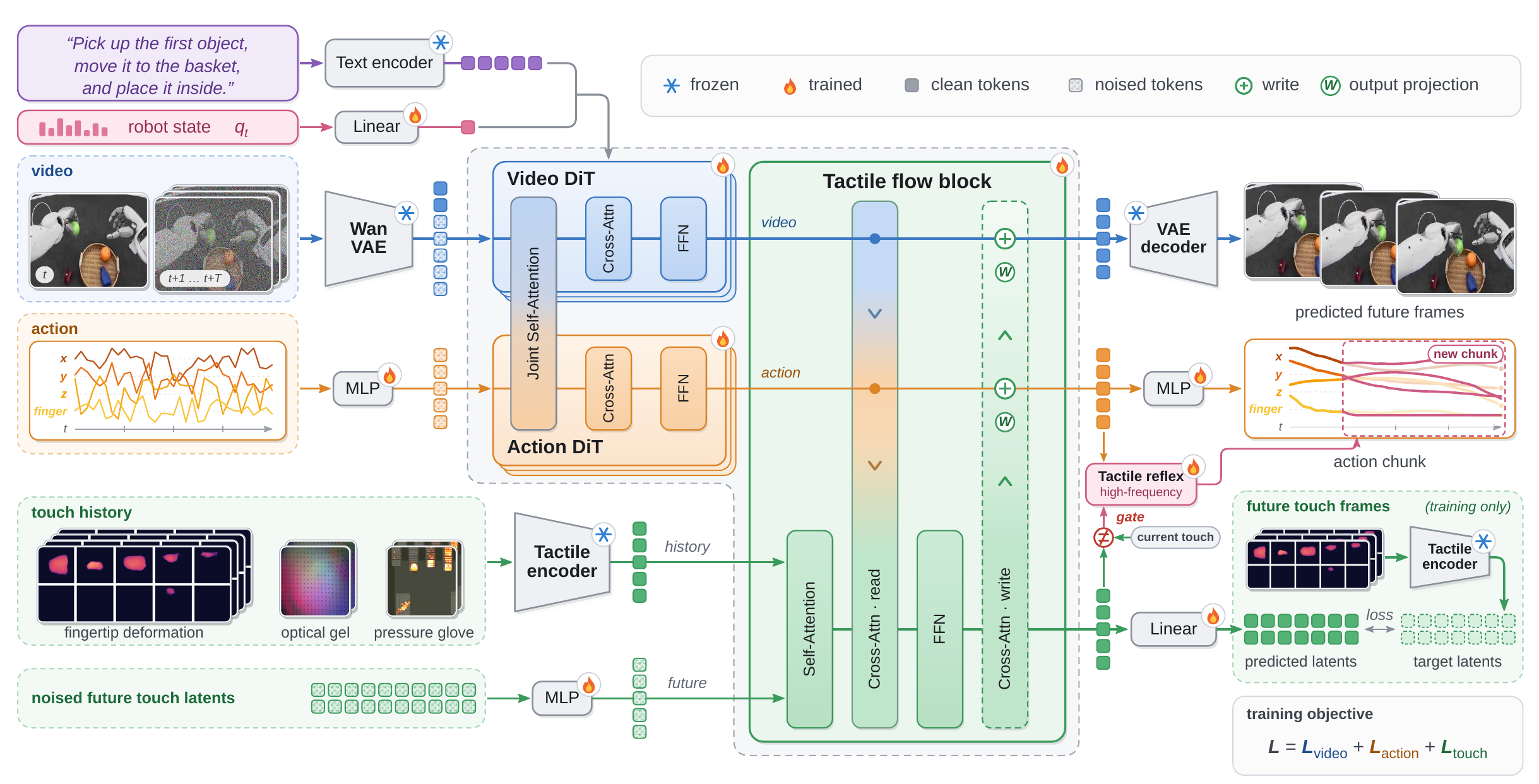}
\caption{\textbf{\ours architecture.} A video DiT and an action DiT are coupled by joint self-attention in every layer and conditioned on language and robot state. A tactile stream of unified latents runs in parallel with them; after every fifth layer, a tactile flow block reads the video and action tokens and writes back to them through cross-attention with an output projection. The backbone has 30 layers and thus six tactile flow blocks; the action chunk has 32 steps and the tactile history four frames. All three streams are trained with flow matching. Touch targets are needed only in training; at test time the model runs with or without tactile input. At inference, a separately trained tactile reflex compares the measured touch with the predicted tactile latents at every control step and, when its gate opens, corrects the remaining actions of the chunk (\cref{sec:reflex}).}
\label{fig:arch}
\end{figure}

\ours (\cref{fig:arch}) is a world action model. Given the current observation, it generates the next second of video, a chunk of actions and the future tactile latents.
It consists of three streams, all pre-trained together. The video and action streams are coupled by joint attention in every layer and form the backbone; a small tactile stream runs in parallel and exchanges information with both every five layers.
Because the tactile stream is optional, data and deployments without a sensor share the same weights.
The tactile stream also predicts touch rather than only reading it, and the predicted touch serves as a reference during execution (\cref{sec:reflex}).

\subsection{Video--action backbone}

\paragraph{Streams.}
The video stream is a pre-trained latent video diffusion Transformer, Wan2.2 TI2V-5B~\cite{wan}, with 30 layers of width 3072 and 5.0\,B parameters.
A frozen video autoencoder maps the observed frame and the future frames to latents; the observed frame is given clean and the future frames are noised.
The action stream is a Transformer of the same depth, with width 1024 and 1.0\,B parameters.
It denoises a chunk of $H{=}32$ actions in the 80-dimensional action space of \cref{sec:frame}, with per-dimension masks for the slots and arms an embodiment lacks.

\paragraph{Coupling.}
In every layer the video and action tokens attend to each other in one joint self-attention operation, as in mixture-of-Transformer designs~\cite{pi0,motus}; each stream keeps its own normalization, cross-attention and feed-forward weights.
Both streams cross-attend to a context of two parts: the language instruction encoded by a frozen text encoder, and one token that is a linear projection of the robot state.

\subsection{Tactile flow stream}
\label{sec:bridge}

Touch has its own small stream, so that the backbone is unchanged when touch is absent.

\paragraph{Tokens.}
The stream has width 256.
Its tokens are unified latents (\cref{sec:touch}) of two kinds.
The tactile history is four frames at 30\,Hz, given clean.
The tactile future is eight noised frames at the instants of the predicted video frames, one every four actions.
The target of each future frame is formed by running the frozen encoder causally over the tactile stream up to that instant and taking the tokens of the newest frame, so inputs and targets come from one encoder and lie in one latent space.
Each token is projected to the stream width and tagged with its region, frame and token index.

\paragraph{Read and write.}
Six tactile flow blocks, one after every fifth backbone layer, update the stream and exchange information with the backbone.
With $h = [\,h^{\text{hist}};\,h^{\text{fut}}\,]$ the tactile tokens, $x_v = [\,x_v^{\text{obs}};\,x_v^{\text{fut}}\,]$ the video tokens of the observed and the future frames and $x_a$ the action tokens of the current layer, and with $\mathrm{CrossAttn}(a, b)$ denoting cross-attention in which the tokens $a$ attend to the tokens $b$, one block performs
\begin{align}
h^{\text{fut}} &\leftarrow h^{\text{fut}} + \mathrm{CrossAttn}\big(h^{\text{fut}},\; h\big), \label{eq:self}\\
h^{\text{fut}} &\leftarrow h^{\text{fut}} + \mathrm{CrossAttn}\big(h^{\text{fut}}, [P_v x_v; P_a x_a]\big), \label{eq:read}\\
h^{\text{fut}} &\leftarrow h^{\text{fut}} + \mathrm{FFN}(h^{\text{fut}}), \\
x_v^{\text{fut}} &\leftarrow x_v^{\text{fut}} + \gamma_v W_v\,\mathrm{CrossAttn}\big(x_v^{\text{fut}},\; h\big), \notag\\
x_a &\leftarrow x_a + \gamma_a W_a\,\mathrm{CrossAttn}(x_a,\; h^{\text{hist}}). \label{eq:write}
\end{align}
\Needspace{0.45\textheight}
\begin{wrapfigure}[24]{r}{0.5\linewidth}
\centering
\vspace{-2.3\baselineskip}
\includegraphics[width=\linewidth]{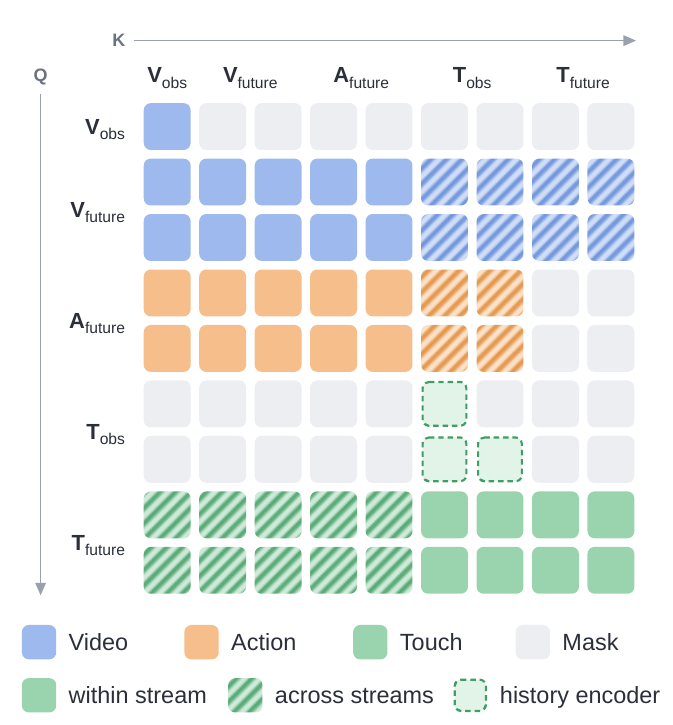}
\caption{\textbf{Attention in \ours.} A filled cell: its row token (query) attends to its column token (key). Solid: in every layer (video, action) or in the tactile flow blocks (touch). Striped: in the tactile flow blocks. Dashed: once, at the input.}
\label{fig:attention}
\end{wrapfigure}
First the future tokens attend to all tactile tokens, history and future (\cref{eq:self}).
In the read step (\cref{eq:read}) they query the video and action tokens through projections $P_v$, $P_a$: what the hand will feel depends on where the scene and the fingers are going.
In the write step (\cref{eq:write}) the video and action tokens query the tactile tokens, and the result is added back through the output projections $W_v$, $W_a$, each scaled by a gate $\gamma_v = \tanh(g_v)$ or $\gamma_a = \tanh(g_a)$ with learnable scalars $g_v$, $g_a$ in every block: the future frames query the tactile history and the future touch, and the action queries the history, which is measured and free of noise. The tokens of the observed frame, which is given clean, receive no write.
Only the future tokens $h^{\text{fut}}$ are updated; the history tokens stay as the encoder gave them.
\Cref{fig:attention} shows which tokens attend to which.

\par\vspace{3.25ex plus 1ex minus .2ex}\noindent{\itshape Why a separate stream.}\hspace{1em}%
Keeping touch in its own stream rather than inside the joint attention has two advantages.
First, the sequence length of the backbone, which dominates the cost, does not grow with the number of tactile regions.
Second, samples without touch skip the blocks, so robot data without sensors and data with touch share every backbone weight.

\subsection{Training}
\label{sec:train}

\paragraph{Flow matching with modality masks.}
All three streams are trained with flow matching~\cite{flowmatching}.
For each modality $m \in \{v, a, t\}$ with clean target $\vx^m_0$ (video latents, actions, tactile latents), we sample a noise level $\tau_m \in [0,1]$ and noise $\veps^m$, independently for each modality, form $\vx^m_{\tau_m} = (1-\tau_m)\,\vx^m_0 + \tau_m\,\veps^m$, and regress the velocity $\veps^m - \vx^m_0$:
\begin{equation}
\mathcal{L}_m = \mathbb{E}_{\boldsymbol{\tau},\veps}\Big[\frac{1}{|M^m|}\big\| M^m \odot \big(\vv^m_\theta(\vx^v_{\tau_v}, \vx^a_{\tau_a}, \vx^t_{\tau_t}, \boldsymbol{\tau}, c) - (\veps^m - \vx^m_0)\big)\big\|^2\Big],
\qquad
\mathcal{L} = \mathcal{L}_v + \mathcal{L}_a + \mathcal{L}_t ,
\end{equation}
where $\vv^m_\theta$ is the velocity that the model with parameters $\theta$ predicts for modality $m$, $\boldsymbol{\tau} = (\tau_v, \tau_a, \tau_t)$, and $c$ is the context. The binary mask $M^m$, applied element-wise ($\odot$), removes what the sample does not provide: action dimensions an embodiment does not actuate and tactile regions a sensor does not cover.
The error is averaged over the $|M^m|$ valid entries of each sample rather than over the full vector, so a gripper with a few valid action dimensions weighs as much per sample as a dexterous hand with many.
A term is dropped when the sample lacks the modality.
Human video, with touch measured by a glove or estimated from the video (\cref{sec:data-touchanything}), therefore trains $\mathcal{L}_v + \mathcal{L}_t$, robot data $\mathcal{L}_v + \mathcal{L}_a$, and robot data with touch all three (\cref{sec:data}).
The tactile history is dropped with probability 0.1 so that the model also runs without touch.

\paragraph{Pre-training.}
The backbone is initialized from a video-action model pre-trained on robot data without touch (OpenWAM~\cite{openwam}), the tactile encoder is pre-trained separately (\cref{sec:touch}) and kept frozen, and the tactile flow blocks are trained from scratch.
We choose this video-action initialization over the video-only Wan2.2 weights because it gives higher success under the same pre-training and fine-tuning (\cref{sec:exp-scale}, \cref{tab:init}).
Each stream has its own parameter group, so that the momentum and weight decay of AdamW do not change a stream that a training step does not use.
The training system is described in \cref{sec:infra-train}, and the full configuration is listed in \cref{tab:impl}.

\paragraph{Post-training.}
For a target embodiment we fine-tune all streams on its demonstrations.
A new hand needs only its slot assignment, and a new sensor only its region assignment and normalization statistics.
For asynchronous execution, post-training can also condition on an action prefix~\cite{rtctrain}: for each sample a delay $d$ is drawn uniformly from 0 to 16, the first $d$ actions of the chunk are given clean, and $\mathcal{L}_a$ covers only the rest.

\subsection{Inference}
\label{sec:infer}

At test time \ours denoises video, actions and touch jointly in 10 steps without classifier-free guidance.
It executes 16 actions of each chunk unless the tactile reflex (\cref{sec:reflex}) intervenes.
During control, the denoised actions are executed directly and the predicted tactile latents are passed to the tactile reflex when it is active; decoding predicted video frames is skipped at runtime and reserved for inspection.
Natural-language prompts are encoded online by the frozen text encoder and cached across chunks of an episode, and the tactile history is optional; the same weights thus serve robots with and without sensors.
In synchronous mode the robot waits for the next chunk; in asynchronous mode the next request runs while the current chunk executes, and with real-time chunking~\cite{rtc} the actions executed in the meantime are passed as a fixed prefix of the new chunk.
\Cref{sec:infra-infer} describes the serving system and its latency.

\subsection{Tactile reflex}
\label{sec:reflex}

\begin{figure}[!tbp]
\centering
\widefig[6.7 0 0 0]{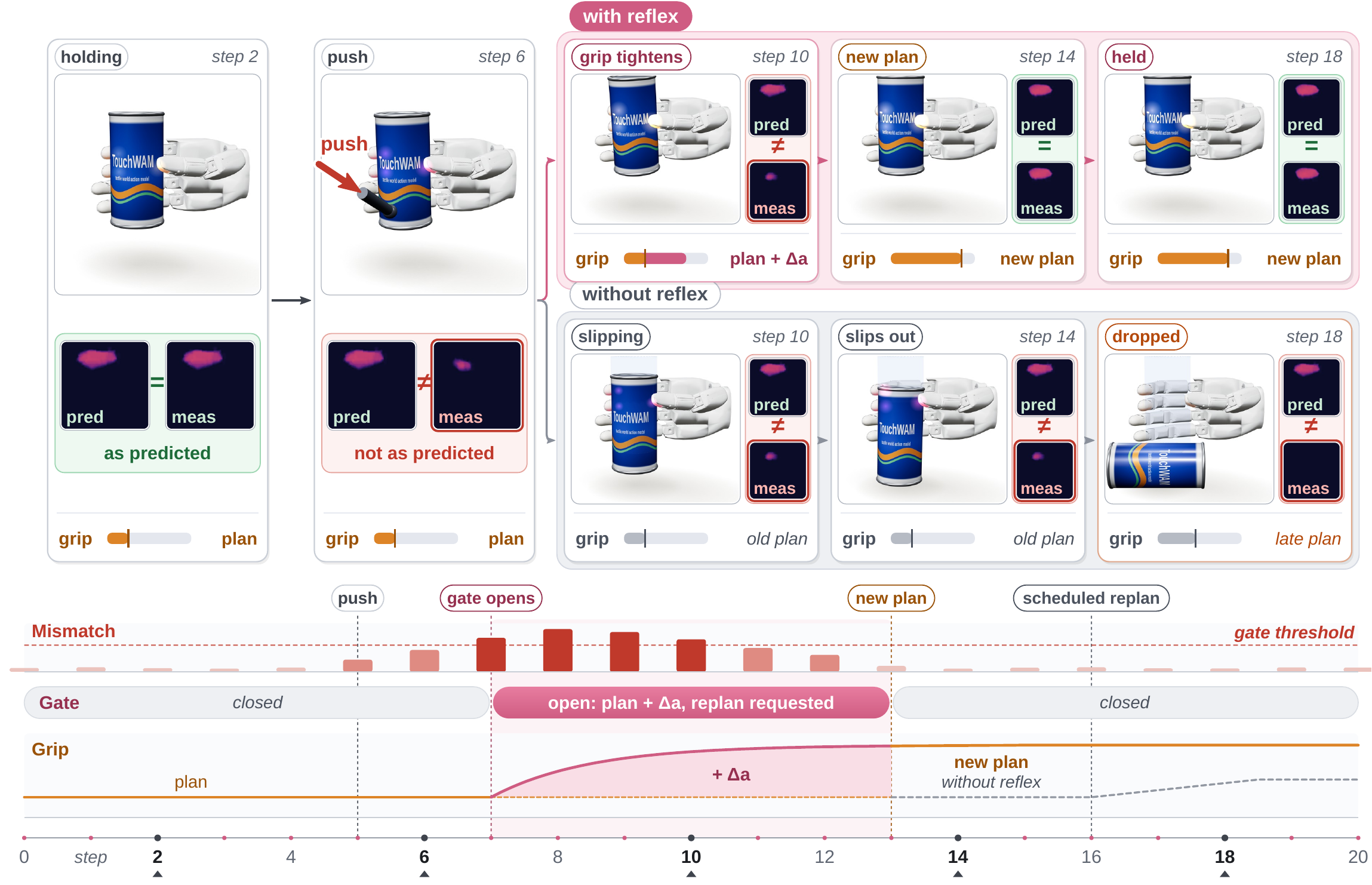}
\caption{\textbf{Tactile reflex.} A can held in a pinch grip is pushed at control step 5; the top row shows what follows with the reflex, the bottom row without it. Each card shows the hand, the predicted (pred) and measured (meas) touch on the index fingertip, and the grip command with a tick at the planned value. The three tracks below share the time axis: the mismatch between predicted and measured touch, the gate, and the grip command. When the mismatch exceeds the threshold, the gate opens, the reflex adds a correction $\Delta a$ and a new plan is requested; when the new plan arrives, the gate closes and the can remains held. Without the reflex, the old plan runs until the scheduled replanning, and the can is dropped.}
\label{fig:reflex}
\end{figure}

A world action model acts on what it planned until the next replanning. Contact that comes earlier or later than expected is therefore noticed late.
This delay matters in contact phases, where a push, a slip or a change of load requires a response within a fraction of a second.
\ours therefore adds a tactile reflex for these contact phases (\cref{fig:reflex}).
The reflex is not part of pre-training: it is a separate module, trained in simulation, that runs at the control rate and corrects the actions between two replanning steps. We use holding an object as the running example.

\paragraph{Inputs and outputs.}
The reflex is a three-layer Transformer with two kinds of tokens.
Each tactile region gives one token, built from the latent of its newest tactile history under the frozen encoder, the reference latent the region is expected to show, their difference, and the change since the previous control step.
Each hand slot gives one token, built from the position, velocity and tracking error of the slot and its planned values for the next 16 actions.
In every layer the slot tokens attend to each other and then to the region tokens.
Each slot token outputs a correction of its next 16 actions, which is added to the plan.
Regions and slots are identified by learned embeddings, so the architecture is not tied to one hand or one sensor.

\paragraph{Gate.}
A gate decides when the reflex acts.
At every control step it measures, for each region, the distance between the current latent and the reference, scaled by the spread of this distance in executions without disturbance, and takes the largest value over the regions.
When this value exceeds a threshold the gate opens and the corrected actions are executed; the gate closes at a planned release or when a new plan arrives.
The spread and the threshold are calibrated on undisturbed executions.

\paragraph{Training in simulation.}
We train the reflex in MuJoCo with a simulated Sharpa hand whose five fingertips carry tactile sensors.
Their deformation maps are rendered from the simulated contacts and encoded by the same frozen encoder as in \ours.
Each episode starts from a stable grasp of a household object and applies one of seven disturbances: an impulse push, a sustained pull, a sudden added mass, a drop in friction, a push on a fragile object with a limit on the grip force, a disturbance right after contact, or a shaking wrist.
Episodes in which the reflex should not react are mixed in: undisturbed holding, a planned release, a gentle placement on a table, and a gate forced open, where the reflex has to leave the plan unchanged.
Every disturbed execution is paired with an undisturbed twin started from the same state, and the touch of the twin at each step serves as the reference.
To make this reference resemble a prediction, it is perturbed during training with noise and a small time lag.
The targets come from a controller that sees privileged simulator state, namely the motion of the object, the contact forces and the friction, and the reflex imitates its corrections over the next 16 steps.
The loss combines a regression on these corrections, a penalty on corrections in episodes without a need to react, and a smoothness term over the 16 steps.
After imitation on executions of the teacher, rounds of DAgger~\cite{dagger} let the gated reflex act in part of the episodes while the teacher labels the states it reaches.
Some of the objects are held out from training for evaluation.

\paragraph{Use with \ours.}
In \ours the reference is the touch the model predicts, and the plan is its action chunk.
The predicted latents and the encoded measurements lie in the same space, because the targets of the tactile stream are formed by the same encoder from the history up to each predicted instant (\cref{sec:bridge}).
The inputs of the reflex therefore do not change.
The predicted frames come one every four actions; between them the reference is interpolated, which lets the gate check at every control step.
While measured and predicted touch agree, the chunk runs unchanged.
When they differ, the gate opens, the reflex corrects the remaining actions of the chunk, and \ours is asked to replan at once; its new chunk and prediction take over when they arrive, and the gate closes.
A release or a placement planned by \ours also appears in its predicted touch. Such contact changes therefore do not open the gate, whereas they would with a reference fixed at the start of the grasp.
For \ours the threshold is calibrated again on its own executions without disturbance, so that it includes the error of the prediction.
Fast tactile loops exist~\cite{omnivta,trex,motus2}; the new element here is a gate on touch predicted by a world action model, in a latent shared by all sensors.

\section{Training and Inference Infrastructure}
\label{sec:infra}

\subsection{Training system}
\label{sec:infra-train}

Training uses DeepSpeed ZeRO stage~2~\cite{zero} in BF16, with gradient reduction overlapping the backward pass.
Starting from a baseline that recomputes all 30 layers in the backward pass and encodes text prompts online, we apply three groups of optimizations.

\paragraph{Data pipeline and text caching.}
The loader reads a frozen snapshot of the corpus (\cref{sec:data}) through a per-source index built once per job, so start-up does not scan the file system.
Text prompts are encoded once by the frozen text encoder and stored with the snapshot, which removes the text encoder from training; only the valid tokens of each prompt are stored, not a sequence padded to a fixed length.
Loader workers decode video to 8-bit frames on the CPUs of each GPU's NUMA node, batches are copied to the GPU from pinned memory without blocking, host synchronizations are removed from the tactile path, and Python garbage collection runs at fixed intervals instead of at random points.

\paragraph{Compute path.}
The frozen video VAE runs with cuDNN autotuning, channels-last 3D convolutions and fused normalization.
The joint attention of the video and action streams is decomposed along its mask into unmasked attention calls, cross-attention over inputs of different length uses variable-length FlashAttention-2~\cite{flashattention2}, and the elementwise parts of the video and action blocks are compiled into fused kernels.
Time modulation is computed per frame instead of per token, and prompt embeddings are padded only to the longest prompt in the batch.
Activations are recomputed in the backward pass~\cite{gradcheckpoint} for only the first 16 of the 30 layers instead of all 30, within the same memory budget.

\paragraph{Communication scheduling.}
The all-gather of the updated parameters is deferred past the optimizer step and awaited only before the first trainable module, so it overlaps the frozen video VAE and the input preparation of the next step.
Communication bucket sizes and launch pacing are tuned to the cluster interconnect so that collective communication does not saturate the network.

\begin{table}[!tbp]
\centering
\small
\setlength{\tabcolsep}{3.5pt}
\begin{minipage}[b]{0.46\linewidth}
\centering
\caption{\textbf{Training speed-up} on 128 A800 GPUs, as the mean time per training step. Each row adds one optimization group of \cref{sec:infra-train} to the one above; the last row uses all three.}
\label{tab:train-infra}
\begin{tabularx}{\linewidth}{>{\raggedright\arraybackslash}X r r}
\toprule
Configuration & Step (s) & Speed-up \\
\midrule
Baseline & 11.2 & 1.00$\times$ \\
+ data \& text cache & 8.6 & 1.30$\times$ \\
+ compute path & 5.9 & 1.90$\times$ \\
\rowcolor{oursblue} + comm.\ scheduling & \best{5.21} & \best{2.15$\times$} \\
\bottomrule
\end{tabularx}
\end{minipage}\hfill
\begin{minipage}[b]{0.50\linewidth}
\centering
\caption{\textbf{Inference latency} of the \ours video--action backbone on one RTX~5090: median and 95th percentile over 36 requests, from decoded images to actions on the CPU. Each row adds one optimization group.}
\label{tab:infer-infra}
\begin{tabularx}{\linewidth}{>{\raggedright\arraybackslash}X r r}
\toprule
Configuration & P50 (ms) & P95 (ms) \\
\midrule
BF16, eager & 162.6 & 163.2 \\
+ condition reuse, CUDA graph & 134.3 & 135.1 \\
+ FP8 feed-forward & 103.6 & 111.9 \\
\rowcolor{oursblue} + split attention, real RoPE & \best{100.4} & \best{103.4} \\
\bottomrule
\end{tabularx}
\end{minipage}
\end{table}

\paragraph{Speed-up.}
\Cref{tab:train-infra} adds the three groups one at a time on 128 A800 GPUs.
The data pipeline and text caching cut the mean step time from 11.2 to 8.6\,s ($1.30\times$), the compute path brings it to 5.9\,s ($1.90\times$), and communication scheduling to 5.21\,s, a total speed-up of $2.15\times$.

\subsection{Inference system}
\label{sec:infra-infer}

\paragraph{Real-robot execution.}
\ours predicts action chunks from head and wrist camera images, proprioception, fingertip observations, and the language instruction.
The server returns actions directly without decoding video frames and also returns predicted tactile latents when the reflex is active (\cref{sec:reflex}).
In the real-robot experiments, the policy runs in BF16 with asynchronous real-time chunking~\cite{rtc,rtctrain} at a target control rate of 30\,Hz.
Each prediction contains 32 actions, of which the robot normally executes 16 before switching to the next chunk.
The server starts the next prediction while ten actions are still queued and conditions it on those actions. This lets the robot keep moving while the policy processes a new observation.

\paragraph{Inference efficiency.}
Within each request, \ours computes the text and state conditioning once and reuses it across denoising steps. It replays the denoising computation as a CUDA graph to reduce kernel-launch overhead.
On an RTX~5090, these two changes reduce the median latency of the video--action backbone from 162.6 to 134.3\,ms while yielding identical actions.
In a separate server-side benchmark, static FP8 in the video feed-forward layers~\cite{fp8}, split attention and real-valued rotary embeddings further reduce median latency to 100.4\,ms, a $1.62\times$ speed-up over eager BF16 execution (\cref{tab:infer-infra}).

\section{Experiments}
\label{sec:exp}

The experiments are organized around six questions.
\textbf{Q1}: Do the unified formats make more data help (\cref{sec:exp-scale})?
\textbf{Q2}: Do the unified formats carry over to a hand the model has not seen (\cref{sec:exp-newhand})?
\textbf{Q3}: How does \ours compare with vision-language-action models, tactile world action models and robot-use agents (\cref{sec:exp-bench})?
\textbf{Q4}: What does touch contribute, in simulation and on the real robot (\cref{sec:exp-touch})?
\textbf{Q5}: Does the tactile reflex keep the grasp under external disturbances (\cref{sec:exp-reflex})?
\textbf{Q6}: Does the tactile encoder align different sensors (\cref{sec:exp-encoder})?

\subsection{Setup}
\label{sec:exp-setup}

\paragraph{Simulation benchmarks.}
We evaluate on four simulation benchmarks that differ in hands, sensors and tasks.
\emph{Bench2Dex}~\cite{bench2dex} has 26 dexterous tasks on 12 arm and hand combinations with fingertip touch; each task is evaluated with 50 episodes in each of four observation channels, and we report the mean success rate.
\emph{UniVTAC}~\cite{univtac} has eight visuo-tactile tasks on a gripper with gel sensors.
\emph{HandsOn}~\cite{handson} has 50 bimanual dexterous tasks in its Core-50 suite, labeled as primitive, functional or contact-rich, each evaluated with 100 episodes. Its Transfer-16 suite adds 16 tasks that have no demonstrations: seven with new objects or object relations, six that chain skills of Core-50, and three with deformable objects. The model trained on Core-50 is run on them without further training, with 50 episodes per task.
\emph{DexJoCo}~\cite{dexjoco} has six single-hand and five bimanual dexterous tasks, evaluated under its \textit{rand-obj} configuration.
HandsOn and DexJoCo provide no tactile signals, so \ours is fine-tuned and evaluated on them without tactile input.

\begin{figure}[p]
\centering
\includegraphics[width=0.88\linewidth]{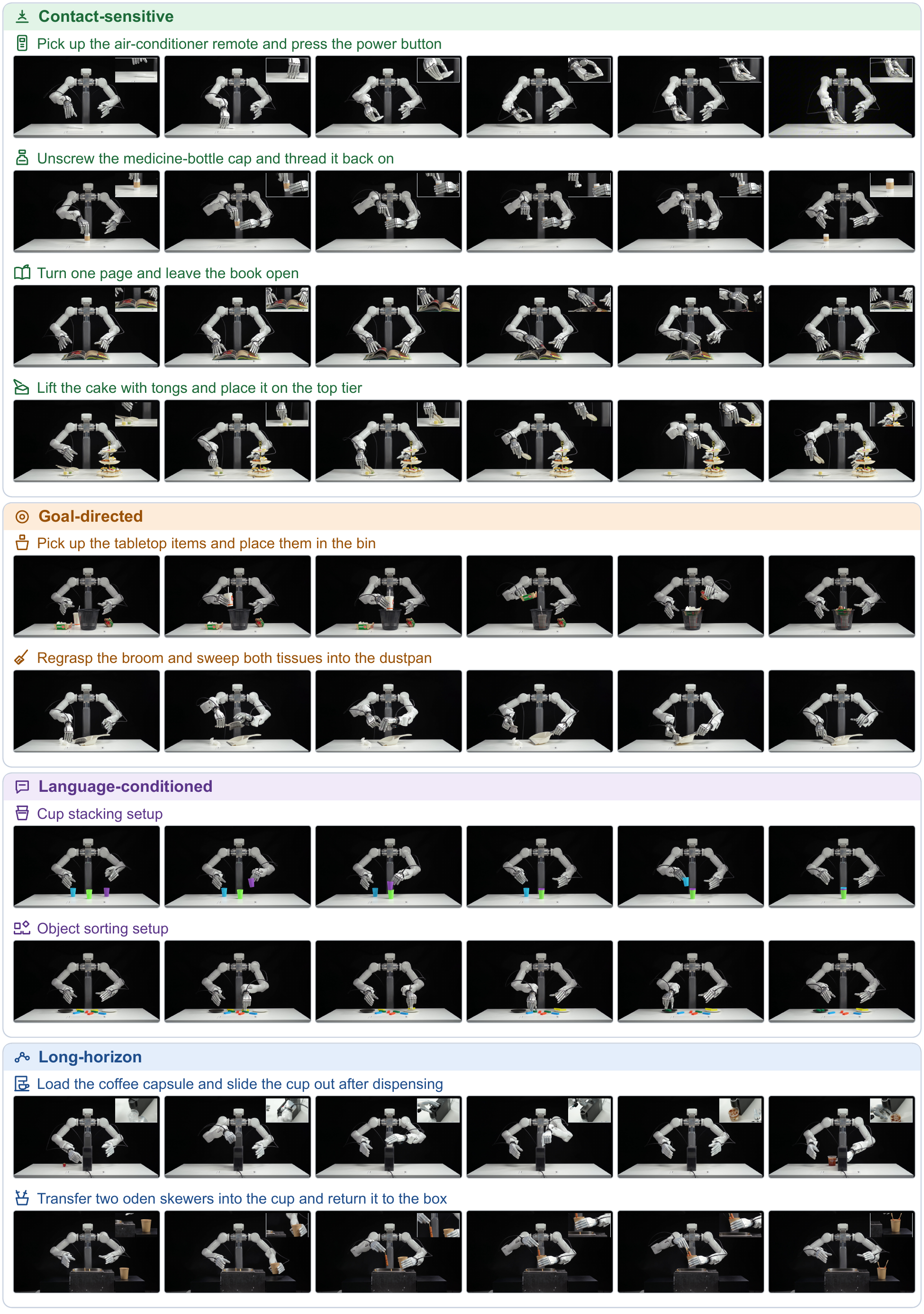}
\caption{\textbf{The ten real-robot tasks} in four groups. Frames run from left to right. In the contact-sensitive and long-horizon rows, the insets enlarge the interaction region of each frame, except for coffee preparation, where they show the view of a second camera. In the final coffee frame, the filled cup has been pushed out from under the outlet. Scoring criteria are given in \cref{app:real-scoring}.}
\label{fig:real}
\end{figure}

\paragraph{Real-world task suite.}
The platform has two arms, two 22-DoF hands with fingertip tactile sensors, and head and wrist cameras. The ten tasks in \cref{fig:real} are grouped by their primary evaluation question.
Four \emph{contact-sensitive} tasks involve pressing the power button on an air-conditioner remote, unscrewing a medicine-bottle cap and screwing it back on, separating a single page, and transferring cake with tongs to the top tier of a dessert stand. In each case the outcome depends on what the hand or tool does after contact.
The two \emph{goal-directed} tasks are to deposit all designated tabletop objects in a bin, and to reorient a broom through a handoff and sweep two pieces of tissue into a hand-held dustpan.
In the two \emph{language-conditioned} tasks, the same objects admit different goals. The instruction sets which of three cups goes inside which other cup, or which color of blocks to move to the left or right.
Coffee-machine operation and oden skewer serving test \emph{long-horizon} execution. At the capsule coffee machine, the robot positions the cup and loads the capsule with its right hand, then operates the machine and slides the filled cup out with its left. For oden, it transfers two skewers from the center compartment of the pot to a held cup and returns the cup to the box on its left.

\paragraph{Real-robot evaluation protocol.}
We compare \ours with five baselines: OpenWAM~\cite{openwam}, Spark-0~\cite{sparkzero}, LingBot-Touch~\cite{lingbottouch} paired with LingBot-VLA~\cite{lingbotvla}, $\pi_{0.5}$~\cite{pi05} and GR00T~N1.7~\cite{grootn17}. Spark-0 and LingBot-Touch with LingBot-VLA receive live fingertip measurements on the robot.
All six methods use BF16, identical demonstrations and training/validation splits within each task, and matched initial configurations and instructions. Each method runs 60 trials on cup stacking, 60 on sorting and 50 on every other task (520 per method, 3,120 across all six). We report the fraction of successful trials within each task and average the ten rates with equal weight. Trial limits and scoring rules appear in \cref{app:real-scoring}.

\paragraph{Simulation baselines.}
On each benchmark we compare with the baselines that its own leaderboard or paper reports, so the set differs between benchmarks.
Bench2Dex: VLA models ($\pi_{0.5}$~\cite{pi05}, GR00T~N1.7~\cite{grootn17}), world action models with and without touch (Phoenix-MWA~\cite{phoenixmwa}, WorldScape Policy~2.5~\cite{worldscape}, GigaWorld-Policy~0.6~\cite{gigaworld}, ME-Dex~1.5~\cite{medex} and UniTacWAM~\cite{unitacwam}), and two agents that use no demonstrations (PyRUA-Dex~\cite{pyrua} and GPT-6 Astra), all from the public leaderboard. The leaderboard lists WorldScape Policy~2.5, GigaWorld-Policy~0.6 and ME-Dex~1.5, which are later versions than the cited papers describe; we keep the leaderboard names and cite the paper of each model family.
UniVTAC: eleven policies with and without touch, among them FTP-1~\cite{ftp1}, T-Rex~\cite{trex} and OpenWAM~\cite{openwam}.
HandsOn: the eight multi-task models and the single-task Diffusion Policy of the benchmark paper~\cite{handson}, together with three zero-shot robot-use agents from the public leaderboard (GPT-6.2 Astra, Claude Fable 5.2 and GPT-6, using the \texttt{move\_eef} Palm-and-Finger Interface~\cite{handson}).
DexJoCo: DP-T~\cite{diffusionpolicy}, UVT~\cite{uvt}, $\pi_{0.5}$~\cite{pi05}, AFCE~\cite{afce}, DECO~\cite{deco}, ARPG~\cite{ARPG} and ME-Dex~1.0~\cite{medex}.
Baseline numbers are quoted from these sources, except OpenWAM on UniVTAC; \ours is fine-tuned on each benchmark's demonstrations.
Several baselines are pre-trained on more data than \ours: GR00T~N1.7 on 20,854 hours of egocentric human video in addition to its robot data, T-Rex on 22,889 hours of egocentric human video, LingBot-VLA on about 20,000 hours of real-robot data, and HY-Embodied on more than 10,000 hours of hand-held demonstrations.

\subsection{Q1: Unified formats make more data help}
\label{sec:exp-scale}

\begin{figure}[!t]
\centering
\includegraphics[width=\linewidth]{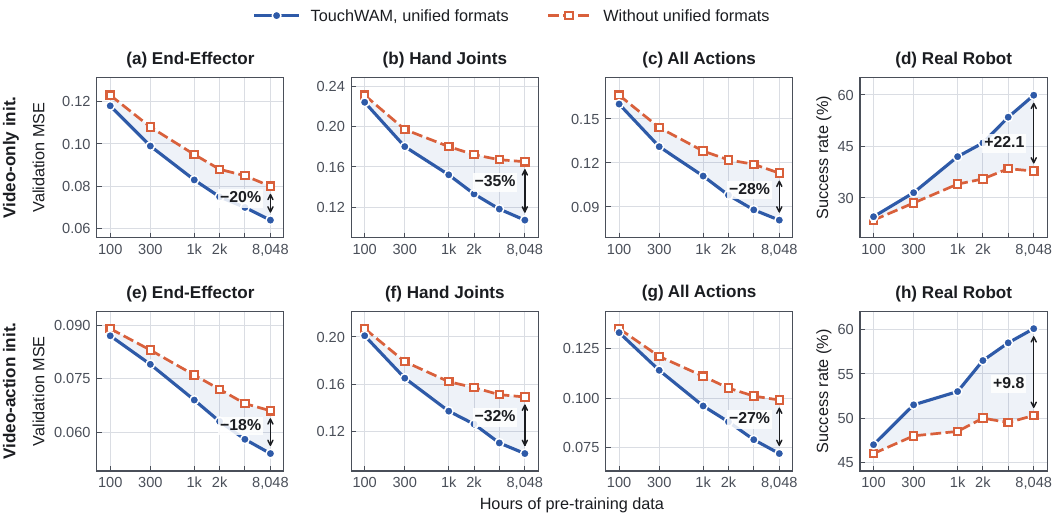}
\caption{\textbf{Scaling with and without the unified formats.} For each initialization of the backbone, video-only (top row) and video-action (bottom row), two models are pre-trained on growing amounts of the corpus, one with the unified formats and one without. Each row shows the validation MSE of the end-effector actions, of the hand-joint actions and of all action dimensions, and the mean success rate on the ten real-robot tasks after fine-tuning. The shaded band is the gap between the two models; tags give the gap at \hoursTotal{} hours.}
\label{fig:scaling}
\end{figure}

\paragraph{Protocol.}
We pre-train two models with the same architecture, optimizer and number of updates per hour of data on six growing amounts of the corpus, from 100 hours to \hoursTotal{} hours.
\emph{TouchWAM} writes every source in the unified formats of \cref{sec:unify}.
The \emph{baseline} keeps each source in its native format: arm motion in the frame each dataset stores, hand joints padded into the action vector in vendor order, and touch in per-sensor arrays.
The comparison is run for two initializations of the backbone.
The \emph{video-only} initialization is a video generation model pre-trained on video alone (Wan2.2~\cite{wan}).
The \emph{video-action} initialization is a video-action model built on Wan2.2 and pre-trained on robot data without touch (OpenWAM~\cite{openwam}), from which the released model starts (\cref{sec:train}).
For each amount of data we report the validation MSE of the end-effector actions, of the hand-joint actions and over all action dimensions, on held-out episodes of every source, and the mean success rate on the ten real-robot tasks after fine-tuning.

\paragraph{Results.}
With the unified formats, every measure improves steadily as data grow, for both initializations (\cref{fig:scaling}).
Without them, the action error falls more slowly and stalls on the hand joints, where joint vectors of different hands contradict one another, and real-robot success levels off.
The gap is small with little data and widens with more.
With the video-only initialization, at \hoursTotal{} hours the unified formats lower the end-effector error by 20\%, the hand-joint error by 35\% and the overall error by 28\%, and raise real-robot success by 22.1 points.
With the video-action initialization both models begin higher, and the unified formats still lower the three errors by 18\%, 32\% and 27\% and raise real-robot success by 9.8 points (60.1\% against 50.3\%).
For both initializations, the format matters little when data are scarce and determines whether additional data help once data are plentiful.

\begin{table}[!t]
\centering
\small
\setlength{\aboverulesep}{0pt}\setlength{\belowrulesep}{0pt}\renewcommand{\arraystretch}{1.3}
\caption{\textbf{Initialization of the backbone.} Mean success rate (\%) on the four simulation benchmarks (number of tasks in parentheses) after the same pre-training and fine-tuning. Best in bold; the initialization used by \ours is shaded.}
\label{tab:init}
\begin{tabularx}{\linewidth}{@{}l *{5}{C}@{}}
\toprule
Backbone initialization & HandsOn\,{\scriptsize\color{black!50}(50)} & Bench2Dex\,{\scriptsize\color{black!50}(26)} & UniVTAC\,{\scriptsize\color{black!50}(8)} & DexJoCo\,{\scriptsize\color{black!50}(11)} & Mean \\
\midrule
Video-only & 41.4 & 67.5 & 91.6 & 78.7 & 69.8 \\
\rowcolor{oursblue} Video-action & \best{43.0} & \best{69.3} & \best{93.0} & \best{80.4} & \best{71.4} \\
\midrule
\textcolor{black!65}{Gain} & \textcolor{black!65}{+1.6} & \textcolor{black!65}{+1.8} & \textcolor{black!65}{+1.4} & \textcolor{black!65}{+1.7} & \textcolor{black!65}{+1.6} \\
\bottomrule
\end{tabularx}

\end{table}

\paragraph{Choice of initialization.}
Both initializations lead to the same conclusion about the unified formats; the choice between them is a separate question.
The video-action initialization is ahead at every amount of data (\cref{fig:scaling}), and after fine-tuning it is also ahead on all four simulation benchmarks (\cref{tab:init}).
We therefore use it as the main setting of \ours; all other results in this paper start from it.

\subsection{Q2: New hands with few demonstrations}
\label{sec:exp-newhand}

\begin{figure}[!t]
\centering
\includegraphics[width=\linewidth]{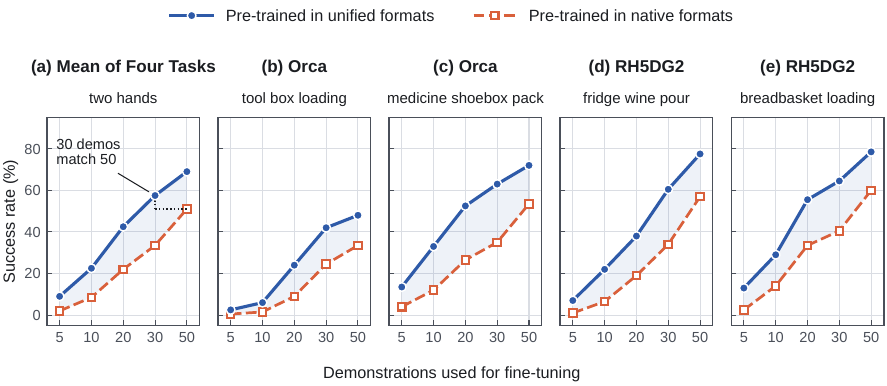}
\caption{\textbf{New hands with few demonstrations.} The two models pre-trained on the full corpus in \cref{sec:exp-scale} (video-action initialization) are fine-tuned on growing numbers of demonstrations of four Bench2Dex tasks, on two hands that do not occur in the pre-training corpus. (a) Mean success rate over the four tasks; the dotted line marks what the model pre-trained in native formats reaches with all 50 demonstrations. (b--e) The individual tasks. Each success rate is the mean over four observation channels with 50 episodes each.}
\label{fig:newhand}
\end{figure}

\paragraph{Protocol.}
A format shared by all hands should also shorten the adaptation to a hand that the model has never seen, because the joints of the new hand fall into slots that other hands have already trained.
We test this with two models of \cref{sec:exp-scale}: those pre-trained on the full corpus from the video-action initialization, one in the unified formats and one in native formats.
The test uses two Bench2Dex hands that are absent from the pre-training corpus, each mounted on an arm the corpus contains: the Orca hand on Franka arms (tool box loading, medicine shoebox packing) and the RH5DG2 hand on UR5 arms (pouring wine between two hands, breadbasket loading).
Each model is fine-tuned on 5, 10, 20, 30 and all 50 demonstrations of a task, where every smaller set is contained in the larger ones, with the same subsets and the same number of updates for both models.
The model pre-trained in the unified formats receives the new hand through its slot and region assignment, and the other model receives it in the vendor's joint order.

\paragraph{Results.}
The model pre-trained in the unified formats is ahead at every number of demonstrations (\cref{fig:newhand}).
With 10 demonstrations it succeeds in 22.5\% of the episodes on average against 8.5\%, and with 20 in 42.5\% against 22.0\%.
With 30 demonstrations it reaches 57.5\%, above what the other model reaches with all 50 (51.0\%).
With all demonstrations the gap is 18.0 points (69.0\% against 51.0\%), and it is of similar size on both hands.
A new hand thus needs only its slot and region assignment and a few dozen demonstrations to reuse what the other hands have taught the model.

\subsection{Q3: Comparison with prior models}
\label{sec:exp-bench}

\begin{table}[!t]
\centering
\footnotesize
\setlength{\tabcolsep}{1.5pt}
\caption{\textbf{Bench2Dex}, success rate (\%) per task: mean of four observation channels with 50 episodes each. Baselines are taken from the public leaderboard. \ours is fine-tuned on the benchmark demonstrations. Gray denotes agent methods. GPT-6 Astra follows a different protocol: Full channel only, 3 episodes per task, a 10$\times$ execution budget and in-context learning; its four-channel mean is not reported. Best among VLA models and WAMs in bold; \ours is shaded.}
\label{tab:bench2dex}
\begin{tabularx}{\linewidth}{@{}l *{9}{C} O@{}}
\toprule
&  & {\scriptsize GR00T} & {\scriptsize Phoenix-} & {\scriptsize World-} & {\scriptsize Giga-} & {\scriptsize ME-Dex} & {\scriptsize UniTac-} & {\scriptsize PyRUA-} & {\scriptsize GPT-6} & {\scriptsize Touch} \\[-2pt]
Task & {\scriptsize $\pi_{0.5}$} & {\scriptsize N1.7} & {\scriptsize MWA} & {\scriptsize Scape} & {\scriptsize World} & {\scriptsize 1.5} & {\scriptsize WAM} & {\scriptsize Dex} & {\scriptsize Astra} & {\scriptsize WAM} \\
\midrule
Wine Glass Plate Balance & 35.0 & 29.5 & 40.0 & 46.5 & 59.5 & 45.0 & 51.0 & \textcolor{black!45}{77.0} & \textcolor{black!45}{0.0} & \best{60.0} \\
Fruit Bowl Loading & 38.5 & 48.0 & 60.0 & 71.5 & 79.0 & 87.0 & 86.0 & \textcolor{black!45}{75.0} & \textcolor{black!45}{33.3} & \best{96.0} \\
Citrus Plate Loading & 56.5 & 61.5 & 92.5 & \best{95.5} & 87.5 & 91.5 & 94.5 & \textcolor{black!45}{93.0} & \textcolor{black!45}{33.3} & \best{95.5} \\
Frypan Stand \& Pour & 15.0 & 59.0 & 60.0 & 83.5 & 90.0 & \best{94.0} & 92.0 & \textcolor{black!45}{2.5} & \textcolor{black!45}{0.0} & 90.0 \\
Cleaner Box Loading & 55.0 & 52.5 & 72.5 & 74.0 & 77.0 & 72.5 & 68.5 & \textcolor{black!45}{92.0} & \textcolor{black!45}{100.0} & \best{89.0} \\
Screwdriver Box \& Hammer & 33.0 & 44.0 & 64.0 & 78.5 & 65.5 & 66.0 & 76.5 & \textcolor{black!45}{37.0} & \textcolor{black!45}{100.0} & \best{88.0} \\
Condiment Box Loading & 15.0 & 25.0 & 49.5 & 52.5 & 71.5 & 78.5 & 84.0 & \textcolor{black!45}{48.5} & \textcolor{black!45}{66.7} & \best{92.5} \\
Tool Box Loading & \best{72.0} & 48.5 & 68.5 & 70.5 & 22.5 & 71.0 & 39.0 & \textcolor{black!45}{47.0} & \textcolor{black!45}{100.0} & 48.0 \\
Stationery Category Sorting & 0.0 & 8.5 & 24.5 & 26.5 & 46.0 & 30.5 & \best{48.5} & \textcolor{black!45}{49.0} & \textcolor{black!45}{66.7} & 38.5 \\
Canned Food Tray Arrangement & 12.0 & 12.0 & 13.5 & 36.0 & 40.0 & \best{55.5} & 48.0 & \textcolor{black!45}{59.5} & \textcolor{black!45}{33.3} & 50.0 \\
Ball Box Loading & 14.5 & 29.0 & 9.5 & 43.0 & \best{66.0} & 48.5 & \best{66.0} & \textcolor{black!45}{70.5} & \textcolor{black!45}{100.0} & 53.0 \\
Baking Tray Prep & 28.5 & 20.0 & 30.0 & 38.5 & 21.0 & \best{39.5} & 16.5 & \textcolor{black!45}{68.0} & \textcolor{black!45}{100.0} & 33.0 \\
Fridge Wine Interhand Pour & 8.5 & 16.5 & 64.5 & 43.0 & 66.5 & 49.5 & 77.0 & \textcolor{black!45}{0.0} & \textcolor{black!45}{66.7} & \best{77.5} \\
Trash Disposal & 42.0 & 38.0 & 44.5 & 45.0 & 58.5 & 52.5 & 63.0 & \textcolor{black!45}{64.0} & \textcolor{black!45}{100.0} & \best{67.0} \\
Fridge Fruit Shelf Sorting & 6.0 & 2.0 & 30.0 & 17.5 & 23.0 & 44.5 & 49.0 & \textcolor{black!45}{20.5} & \textcolor{black!45}{66.7} & \best{59.5} \\
Microwave Bowl Loading & 70.0 & 51.5 & 90.5 & 96.5 & 95.5 & 90.5 & \best{98.0} & \textcolor{black!45}{81.0} & \textcolor{black!45}{100.0} & 97.5 \\
Toilet Lid Cleaner Pour & 45.5 & 47.5 & 74.5 & 64.5 & 24.0 & 79.0 & 70.5 & \textcolor{black!45}{97.5} & \textcolor{black!45}{66.7} & \best{94.0} \\
Breadbasket Fast-Food Loading & 12.5 & 20.5 & 65.5 & 52.5 & 66.0 & 66.5 & 77.0 & \textcolor{black!45}{72.0} & \textcolor{black!45}{66.7} & \best{78.5} \\
Medicine Shoebox Pack & 21.5 & 20.5 & 49.5 & 54.5 & 47.5 & 62.5 & 69.5 & \textcolor{black!45}{90.5} & \textcolor{black!45}{100.0} & \best{72.0} \\
Shoebox Accessory Pack & 51.0 & 40.5 & 64.5 & 63.5 & 87.0 & 77.0 & \best{89.0} & \textcolor{black!45}{75.0} & \textcolor{black!45}{0.0} & 83.0 \\
Sports Ball Cup Sort & 21.5 & 11.5 & 23.0 & 23.5 & 30.0 & 37.5 & \best{72.0} & \textcolor{black!45}{81.5} & \textcolor{black!45}{100.0} & 66.0 \\
Faucet Cup Water Fill & 15.5 & 20.0 & 35.5 & 53.5 & 55.0 & 73.0 & 69.5 & \textcolor{black!45}{66.5} & \textcolor{black!45}{100.0} & \best{76.0} \\
Jigsaw Puzzle Assembly & 0.0 & 2.0 & 0.0 & 4.5 & 2.5 & 0.5 & 3.0 & \textcolor{black!45}{0.0} & \textcolor{black!45}{0.0} & \best{9.0} \\
Soup Serving & 0.0 & 1.5 & 3.0 & 14.5 & 6.0 & 12.5 & \best{33.5} & \textcolor{black!45}{24.5} & \textcolor{black!45}{0.0} & 28.0 \\
Bimanual Piano Melody & 7.5 & 23.0 & 4.0 & 38.0 & 8.0 & 32.0 & \best{89.0} & \textcolor{black!45}{99.5} & \textcolor{black!45}{100.0} & 85.0 \\
Gaming Desk Setup & 35.0 & 38.5 & 52.0 & 60.0 & 40.5 & 66.5 & 71.0 & \textcolor{black!45}{83.5} & \textcolor{black!45}{0.0} & \best{76.5} \\
\midrule
Mean, 26 tasks & 27.4 & 29.7 & 45.6 & 51.8 & 51.4 & 58.6 & 65.4 & \textcolor{black!45}{60.6} & \textcolor{black!45}{61.5} & \best{69.3} \\
\bottomrule
\end{tabularx}

\end{table}

\begin{table}[!t]
\centering
\small
\setlength{\tabcolsep}{3pt}
\caption{\textbf{UniVTAC}, success rate (\%) on eight visuo-tactile gripper tasks. Baselines except OpenWAM are quoted from published reports. Best in bold; \ours is shaded.}
\label{tab:univtac}
\begin{tabularx}{\linewidth}{@{}l *{9}{C}@{}}
\toprule
Method & \makecell{Insert\\HDMI} & \makecell{Insert\\hole} & \makecell{Insert\\tube} & \makecell{Grasp\\classify} & \makecell{Lift\\can} & \makecell{Lift\\bottle} & \makecell{Pull-out\\key} & \makecell{Bottle\\in shelf} & Mean \\
\midrule
ACT$^{\mathrm{Tac}}$~\cite{act} & 28 & 24 & 56 & 99 & 29 & 71 & 46 & 31 & 48.0 \\
VITaL~\cite{vital} & 6 & 25 & 34 & \best{100} & 8 & 72 & 47 & 32 & 40.5 \\
$\pi_{0.5}$~\cite{pi05} & 8 & 25 & 74 & 49 & 72 & \best{100} & 35 & 34 & 49.6 \\
StarVLA-$\alpha$~\cite{starvla} & 24 & 52 & 69 & 68 & 65 & 32 & 51 & 88 & 56.1 \\
InternVLA-A1~\cite{internvla} & 12 & 93 & 95 & 86 & 90 & 58 & 66 & 37 & 67.1 \\
FTP-1~\cite{ftp1} & 4 & 64 & 79 & 99 & 65 & 97 & 48 & 47 & 62.9 \\
N0-VTLA~\cite{n_0} & 25 & 95 & 99 & \best{100} & 88 & 99 & 99 & 60 & 83.1 \\
T-Rex~\cite{trex} & 8 & \best{100} & 95 & 95 & 75 & 99 & 99 & 79 & 81.3 \\
TacDyn-WAM~\cite{tacdyn} & 12 & 91 & 97 & 99 & 87 & 97 & 97 & 72 & 81.5 \\
PhysWord~\cite{physicalwords} & 34 & \best{100} & \best{100} & \best{100} & \best{95} & \best{100} & \best{100} & 93 & 90.3 \\
OpenWAM~\cite{openwam} & 30 & 81 & 90 & 99 & 75 & 99 & 92 & \best{94} & 82.5 \\
\midrule
\rowcolor{oursblue} \ours & \best{80} & \best{100} & 99 & \best{100} & 74 & 98 & 99 & \best{94} & \best{93.0} \\
\bottomrule
\end{tabularx}

\end{table}

\begin{table}[!tbp]
\centering
\small
\caption{\textbf{HandsOn} Core-50, task-macro success rate (\%) over 50 tasks with 100 episodes each. Tasks $\geq$50\%: number of tasks with at least 50\% success. P/F/CR: mean success on the primitive (17), functional (18) and contact-rich (15) tasks of the benchmark taxonomy. Policy baselines are quoted from the benchmark paper~\cite{handson}; all multi-task models are trained on the Core-50 demonstrations, and DP trains one model per task. Gray denotes zero-shot agent methods from the public leaderboard using the \texttt{move\_eef} Palm-and-Finger Interface~\cite{handson} (10 episodes per task). Per-task results grouped by hand skill are in \cref{tab:handson-tasks}. Best among VLA models and WAMs in bold; \ours is shaded.}
\label{tab:handson}
\begin{tabularx}{\linewidth}{@{}l l *{5}{C}@{}}
\toprule
Method & Type & Success & Tasks $\geq$50\% & Primitive (17) & Functional (18) & Contact-rich (15) \\
\midrule
OpenWAM~\cite{openwam} & WAM & 29.1 & 11 & 40.8 & 23.8 & 22.1 \\
FastWAM~\cite{fastwam} & WAM & 26.4 & 9 & 42.7 & 20.2 & 15.3 \\
$\pi_{0.5}$~\cite{pi05} & VLA & 24.9 & 10 & 40.4 & 14.6 & 19.7 \\
DM0.5~\cite{dm05} & VLA & 21.4 & 9 & 37.7 & 10.0 & 16.7 \\
LingBot-VLA~\cite{lingbotvla} & VLA & 19.7 & 8 & 26.9 & 14.3 & 17.9 \\
HY-Embodied~\cite{Hy-embodied-0.5-vla} & VLA & 18.9 & 8 & 27.1 & 13.3 & 16.4 \\
Motus~\cite{motus} & WAM & 18.1 & 5 & 30.1 & 11.5 & 12.3 \\
Spatial Forcing~\cite{Spatialforcing} & VLA & 12.4 & 3 & 17.9 & 8.5 & 10.9 \\
DP~\cite{diffusionpolicy} & IL, per task & 9.7 & 3 & 13.2 & 5.4 & 10.7 \\
\midrule
\textcolor{black!45}{GPT-6.2 Astra} & \textcolor{black!45}{Agent} & \textcolor{black!45}{9.2} & \textcolor{black!45}{3} & \textcolor{black!45}{15.9} & \textcolor{black!45}{5.6} & \textcolor{black!45}{6.0} \\
\textcolor{black!45}{Claude Fable 5.2} & \textcolor{black!45}{Agent} & \textcolor{black!45}{5.2} & \textcolor{black!45}{1} & \textcolor{black!45}{11.2} & \textcolor{black!45}{1.1} & \textcolor{black!45}{3.3} \\
\textcolor{black!45}{GPT-6} & \textcolor{black!45}{Agent} & \textcolor{black!45}{5.2} & \textcolor{black!45}{1} & \textcolor{black!45}{7.6} & \textcolor{black!45}{1.1} & \textcolor{black!45}{7.3} \\
\midrule
\rowcolor{oursblue} \ours & WAM & \best{43.0} & \best{22} & \best{58.8} & \best{40.3} & \best{28.4} \\
\bottomrule
\end{tabularx}

\end{table}

\begin{table}[!tbp]
\centering
\small
\setlength{\tabcolsep}{3pt}
\caption{\textbf{HandsOn Transfer-16}, task-macro success rate (\%) on 16 tasks without demonstrations, run by the models trained on Core-50 with 50 episodes per task. The tasks are grouped as in the benchmark, with the number of tasks in parentheses. Policy baselines are quoted from the benchmark paper~\cite{handson}. Gray denotes zero-shot agent methods from the public leaderboard using the \texttt{move\_eef} Palm-and-Finger Interface~\cite{handson} (10 episodes per task). Best among VLA models and WAMs in bold; \ours is shaded.}
\label{tab:handson-transfer}
\begin{tabularx}{\linewidth}{@{}l *{4}{C}@{}}
\toprule
Method & Asset / relation (7) & Skill composition (6) & Deformable (3) & All 16 \\
\midrule
OpenWAM~\cite{openwam} & 0.9 & 0.0 & 0.0 & 0.4 \\
FastWAM~\cite{fastwam} & 0.0 & 0.0 & 0.0 & 0.0 \\
$\pi_{0.5}$~\cite{pi05} & 0.0 & 0.3 & 0.0 & 0.1 \\
DM0.5~\cite{dm05} & 1.4 & \best{0.7} & 0.0 & 0.9 \\
LingBot-VLA~\cite{lingbotvla} & 0.0 & 0.0 & 0.0 & 0.0 \\
HY-Embodied~\cite{Hy-embodied-0.5-vla} & 0.0 & 0.0 & 0.0 & 0.0 \\
Motus~\cite{motus} & 0.3 & 0.0 & 0.0 & 0.1 \\
Spatial Forcing~\cite{Spatialforcing} & 0.3 & 0.0 & 0.0 & 0.1 \\
\midrule
\textcolor{black!45}{GPT-6.2 Astra} & \textcolor{black!45}{5.7} & \textcolor{black!45}{1.7} & \textcolor{black!45}{0.0} & \textcolor{black!45}{3.1} \\
\textcolor{black!45}{Claude Fable 5.2} & \textcolor{black!45}{4.3} & \textcolor{black!45}{0.0} & \textcolor{black!45}{0.0} & \textcolor{black!45}{1.9} \\
\textcolor{black!45}{GPT-6} & \textcolor{black!45}{4.3} & \textcolor{black!45}{0.0} & \textcolor{black!45}{0.0} & \textcolor{black!45}{1.9} \\
\midrule
\rowcolor{oursblue} \ours & \best{2.6} & 0.0 & 0.0 & \best{1.1} \\
\bottomrule
\end{tabularx}

\end{table}

\begin{table}[!tbp]
\centering
\small
\setlength{\tabcolsep}{3pt}
\caption{\textbf{DexJoCo}, success rate (\%) under the \textit{rand-obj} configuration. Baselines: DP-T~\cite{diffusionpolicy}, UVT~\cite{uvt}, $\pi_{0.5}$~\cite{pi05}, AFCE~\cite{afce}, DECO~\cite{deco}, ARPG~\cite{ARPG} and ME-Dex~1.0~\cite{medex}. \ours receives no tactile input on DexJoCo. Best in bold; \ours is shaded.}
\label{tab:dexjoco}
\begin{tabularx}{\linewidth}{@{}l *{7}{C} O@{}}
\toprule
Task & DP-T & UVT & $\pi_{0.5}$ & AFCE & DECO & ARPG & \makecell{ME-Dex\\1.0} & \makecell{Touch\\WAM} \\
\midrule
\multicolumn{9}{@{}l}{\textit{Single-hand}} \\
Hammer nail & 58.7 & 22.0 & 40.0 & \best{86.7} & 68.0 & 52.7 & 86.0 & 72.0 \\
Click mouse & 38.7 & 80.0 & 76.0 & 54.7 & 90.0 & \best{96.0} & 76.0 & 94.0 \\
Pick bucket & 55.3 & 60.0 & 82.0 & 80.7 & 80.0 & 78.0 & \best{92.0} & \best{92.0} \\
Pinch tongs & 6.0 & 1.3 & 16.0 & 5.3 & 46.0 & 50.0 & 92.0 & \best{94.0} \\
Fold glasses & 11.3 & 64.7 & 24.0 & 62.0 & 50.0 & 41.3 & 56.0 & \best{84.0} \\
Water plant & 60.0 & 92.7 & 66.0 & 84.7 & 88.0 & \best{94.7} & 72.0 & 92.0 \\
\midrule
\multicolumn{9}{@{}l}{\textit{Bimanual}} \\
Unlock iPad & 0.0 & 0.0 & 8.0 & 7.3 & 40.0 & 25.3 & 48.0 & \best{62.0} \\
Hanoi & 8.0 & 0.7 & 14.0 & 29.3 & 18.0 & 30.7 & 32.0 & \best{80.0} \\
Assembly & 1.3 & 0.0 & 4.0 & 9.3 & 0.0 & 7.3 & \best{28.0} & 24.0 \\
Microwave & 42.7 & 41.3 & 70.0 & 81.3 & 64.0 & 84.7 & 88.0 & \best{96.0} \\
Photograph & 28.0 & 30.7 & 4.0 & 59.3 & 76.0 & 75.3 & 48.0 & \best{94.0} \\
\midrule
Mean, single-hand & 38.3 & 53.4 & 50.7 & 62.3 & 70.3 & 68.8 & 79.0 & \best{88.0} \\
Mean, bimanual & 16.0 & 14.5 & 20.0 & 37.3 & 39.6 & 44.7 & 48.8 & \best{71.2} \\
Mean, all 11 tasks & 28.2 & 35.8 & 36.7 & 51.0 & 56.4 & 57.8 & 65.3 & \best{80.4} \\
\bottomrule
\end{tabularx}

\end{table}

\paragraph{Simulation.}
On DexJoCo (\cref{tab:dexjoco}) \ours reaches 80.4\% on average against 65.3\% for ME-Dex~1.0, the strongest baseline, leading or tying for first on seven of eleven tasks; it achieves 88.0\% against 79.0\% on single-hand tasks and 71.2\% against 48.8\% on bimanual tasks, where the margin is largest.
On HandsOn Core-50 (\cref{tab:handson}) it reaches 43.0\% against 29.1\% for OpenWAM, the best of the eight multi-task baselines, and succeeds in at least half of the episodes on 22 tasks against 11. It is ahead in all three interaction types, by 6 to 17 points; by hand skill (\cref{tab:handson-tasks}), the largest gains are on pouring (56.7\% against 26.7\%), articulated parts (67.8\% against 52.0\%) and grasp--transport--release (59.5\% against 43.6\%). It also surpasses the three robot-use agents on the public leaderboard: GPT-6.2 Astra (9.2\%), Claude Fable 5.2 (5.2\%) and GPT-6 (5.2\%).
On the 16 held-out tasks of Transfer-16 (\cref{tab:handson-transfer}), which no model has trained on, \ours reaches 1.1\% against at most 0.9\% for the policy baselines (while the zero-shot agents reach 1.9\% to 3.1\%); its successes are on tasks with new objects or relations (2.6\%), and the deformable tasks remain unsolved by every model.
On UniVTAC (\cref{tab:univtac}) it reaches 93.0\%, above the strongest baseline (90.3\%), and leads by a wide margin on HDMI insertion (80\% against at most 34\%).
On Bench2Dex (\cref{tab:bench2dex}) it reaches 69.3\% on average over the 26 tasks, against 65.4\% for UniTacWAM, the strongest baseline, and 58.6\% for ME-Dex~1.5; among the evaluated VLA models and WAMs, it is the best method on 15 tasks and among the best two on 20. It also surpasses the two agent methods shown in gray: PyRUA-Dex (60.6\%, a coding agent that writes controller programs) and GPT-6 Astra (61.5\%).

\begin{table}[t]
\centering
\small
\setlength{\tabcolsep}{2pt}
\caption{\textbf{Complete-task success on the real robot} (\%). Each method was evaluated in 60 trials each for cup stacking and object sorting and 50 trials per remaining task. The mean weights all ten tasks equally. LT denotes LingBot-Touch.}
\label{tab:real}
\begin{tabularx}{\linewidth}{@{}l *{11}{C}@{}}
\toprule
 & \multicolumn{4}{c}{\makebox[0pt]{\footnotesize Contact-sensitive}} & \multicolumn{2}{c}{\makebox[0pt]{\footnotesize Goal-directed}} & \multicolumn{2}{c}{\makebox[0pt]{\footnotesize Language-conditioned}} & \multicolumn{2}{c}{\makebox[0pt]{\footnotesize Long-horizon}} &  \\
\cmidrule(lr){2-5}\cmidrule(lr){6-7}\cmidrule(lr){8-9}\cmidrule(lr){10-11}
 & AC & Bottle & Page & Cake & Bin & Table & Cup & Object & Coffee & Oden & \\[-2pt]
Method & remote & cap & turn & transfer & pick & sweep & stack & sort & machine & serving & Mean \\
\midrule
$\pi_{0.5}$ & \leavevmode0.0 & \leavevmode0.0 & \leavevmode6.0 & \leavevmode2.0 & \leavevmode46.0 & \leavevmode8.0 & \leavevmode30.0 & \leavevmode26.7 & \leavevmode0.0 & \leavevmode6.0 & \leavevmode12.5 \\
GR00T N1.7 & \leavevmode4.0 & \leavevmode2.0 & \leavevmode42.0 & \leavevmode4.0 & \leavevmode42.0 & \leavevmode2.0 & \leavevmode23.3 & \leavevmode36.7 & \leavevmode4.0 & \leavevmode12.0 & \leavevmode17.2 \\
Spark-0 & \leavevmode2.0 & \leavevmode8.0 & \leavevmode16.0 & \leavevmode4.0 & \leavevmode68.0 & \leavevmode10.0 & \leavevmode30.0 & \leavevmode46.7 & \leavevmode4.0 & \leavevmode14.0 & \leavevmode20.3 \\
LT + LingBot-VLA & \leavevmode2.0 & \leavevmode14.0 & \leavevmode24.0 & \leavevmode10.0 & \leavevmode58.0 & \leavevmode18.0 & \leavevmode41.7 & \leavevmode36.7 & \leavevmode6.0 & \leavevmode18.0 & \leavevmode22.8 \\
OpenWAM & \leavevmode12.0 & \leavevmode18.0 & \leavevmode80.0 & \leavevmode22.0 & \leavevmode84.0 & \leavevmode76.0 & \leavevmode70.0 & \leavevmode60.0 & \leavevmode14.0 & \leavevmode22.0 & \leavevmode45.8 \\
\midrule
\rowcolor{oursblue} \ours & \leavevmode\best{32.0} & \leavevmode\best{28.0} & \leavevmode\best{94.0} & \leavevmode\best{34.0} & \leavevmode\best{92.0} & \leavevmode\best{82.0} & \leavevmode\best{91.7} & \leavevmode\best{81.7} & \leavevmode\best{24.0} & \leavevmode\best{42.0} & \leavevmode\best{60.1} \\
\bottomrule
\end{tabularx}

\end{table}

\begin{figure}[t]
\centering
\widefig[1.1 0 8.3 0]{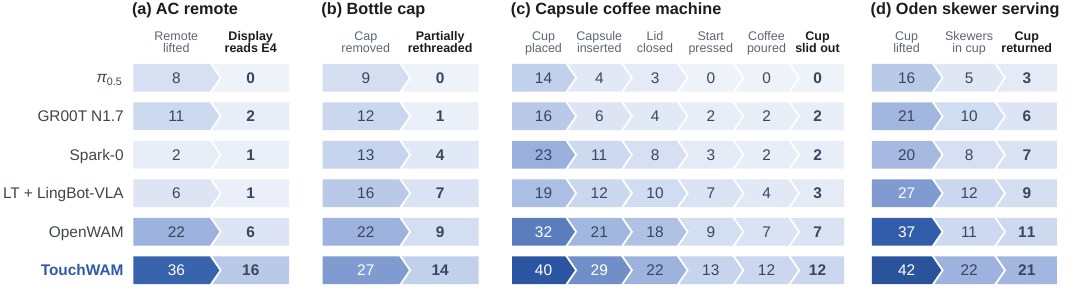}
\caption{\textbf{Stage completion on four real-robot tasks.} Each cell counts the trials, out of 50 per task and method, whose final attempt reached the indicated stage and all preceding stages in order. The rightmost cell counts complete successes. LT denotes LingBot-Touch. Stage counts for these tasks and cake transfer appear in \cref{tab:real-stages}.}
\label{fig:real-stages}
\end{figure}

\paragraph{Real-world performance.}
Across ten tasks, \ours reaches 60.1\% mean success, compared with 45.8\% for OpenWAM, the strongest baseline (\cref{tab:real}). On cup stacking and object sorting, \ours completes 55 and 49 of 60 trials, respectively, compared with 42 and 36 for OpenWAM.
\ours leads on all ten tasks. The margin is smallest on the goal-directed tasks (87.0\% against 80.0\%), where both models already succeed in most trials, and larger on the contact-sensitive (47.0\% against 33.0\%), language-conditioned (86.7\% against 65.0\%) and long-horizon tasks (33.0\% against 18.0\%).
The stage counts in \cref{fig:real-stages} locate failures within a task. For \ours, 36 of 50 trials reach the remote lift, but only 16 produce the required \texttt{E4} display. In coffee preparation, 40 of 50 trials position the cup, 29 insert the capsule, 22 close the lid and 13 press the dispensing button. Twelve finish dispensing, and all twelve also retrieve the cup. In oden serving, 42 trials lift the cup but only 22 place both skewers in it, and 21 of these return the cup, so most failures occur at the skewers rather than at the cup.

\subsection{Q4: What touch contributes}
\label{sec:exp-touch}

\begin{table}[!tbp]
\centering
\small
\caption{\textbf{Touch on Bench2Dex}, success rate (\%) per hand, with fingertip touch and with vision and proprioception only. The vision-only model is initialized from the same weights as the model with touch, with the tactile stream removed, and is fine-tuned and evaluated without the tactile modality. Hands are ordered by gain; the number of tasks of each hand is in parentheses. Best in bold; \ours with touch is shaded.}
\label{tab:touch-b2d}
\footnotesize\setlength{\tabcolsep}{2.7pt}\setlength{\aboverulesep}{0pt}\setlength{\belowrulesep}{0pt}\renewcommand{\arraystretch}{1.35}
\begin{tabular}{lcccccccccccc>{\hspace{6pt}}c}
\toprule
 & DexHand & Orca & Allegro & LEAP & Shadow & RH56DFX & Wuji & Ability & RH5DG2 & Sharpa & Revo2 & Schunk & Mean \\[-2pt]
{\scriptsize\color{black!50}(tasks)} & {\scriptsize\color{black!50}(1)} & {\scriptsize\color{black!50}(2)} & {\scriptsize\color{black!50}(1)} & {\scriptsize\color{black!50}(3)} & {\scriptsize\color{black!50}(2)} & {\scriptsize\color{black!50}(3)} & {\scriptsize\color{black!50}(2)} & {\scriptsize\color{black!50}(2)} & {\scriptsize\color{black!50}(3)} & {\scriptsize\color{black!50}(3)} & {\scriptsize\color{black!50}(2)} & {\scriptsize\color{black!50}(2)} & {\scriptsize\color{black!50}(26)} \\
\midrule
Vision only & 60.0 & 47.8 & 54.0 & 81.8 & 37.2 & 77.7 & 67.8 & 67.8 & 80.3 & 27.8 & 55.5 & \best{95.8} & 63.9 \\
\rowcolor{oursblue} With touch & \best{76.5} & \best{60.0} & \best{66.0} & \best{88.7} & \best{43.8} & \best{83.7} & \best{72.8} & \best{72.5} & \best{83.8} & \best{30.7} & \best{57.2} & 93.8 & \best{69.3} \\
\midrule
{\color{black!65}Gain} & {\color{black!65}+16.5} & {\color{black!65}+12.2} & {\color{black!65}+12.0} & {\color{black!65}+6.9} & {\color{black!65}+6.6} & {\color{black!65}+6.0} & {\color{black!65}+5.0} & {\color{black!65}+4.7} & {\color{black!65}+3.5} & {\color{black!65}+2.9} & {\color{black!65}+1.7} & {\color{black!65}$-$2.0} & +5.4 \\
\bottomrule
\end{tabular}

\end{table}

\paragraph{Vision-only fine-tuning in simulation.}
On Bench2Dex we compare \ours with a vision-only version of itself on every task.
The vision-only model is initialized from the same weights as the model with touch; its tactile stream is removed, and it is fine-tuned and evaluated without the tactile modality, on the same demonstrations and under the same evaluation.
With touch \ours reaches 69.3\% over the 26 tasks, against 63.9\% without it (\cref{tab:touch-b2d}).
It is ahead on 21 of the 26 tasks and on 11 of the 12 hands; the difference is largest on the DexHand021, Orca and Allegro hands, with 12 to 17 points.

\paragraph{Real-robot protocol.}
We train two models on the same data and demonstrations: one with the tactile stream and tactile data, and one without either.
The model trained with touch is evaluated twice, with live tactile input and with the tactile observation masked as unavailable throughout the rollout; the model trained without touch is evaluated without tactile input.
The evaluation uses the four contact-sensitive tasks of \cref{sec:exp-setup}, in which the outcome depends on what the hand does after contact.
We ran 20 matched trials per task and condition (240 trials in total). All three conditions, including live touch, use trials collected separately from the main comparison and follow the same scoring rules (\cref{app:real-scoring}).

\begin{table}[tbp]
\centering
\caption{\textbf{Real-robot touch ablation.} Complete-task success (\%) over 20 separately collected trials per task and condition. The mean weights all four tasks equally.}
\label{tab:real-touch}
\small
\begin{tabular}{@{}lrrrrr@{}}
\toprule
Condition & AC remote & Bottle cap & Page turn & Cake transfer & Mean \\
\midrule
Trained without touch & 15.0 & 20.0 & 80.0 & 25.0 & 35.0 \\
Trained with touch, masked input & 20.0 & 20.0 & 85.0 & 25.0 & 37.5 \\
Trained with touch, live input & \best{30.0} & \best{30.0} & \best{95.0} & \best{40.0} & \best{48.8} \\
\bottomrule
\end{tabular}
\end{table}

\paragraph{Real-robot results.}
With live fingertip input, \ours completed 39 of 80 trials, compared with 30 of 80 for the same model with touch masked and 28 of 80 for the model trained without touch (\cref{tab:real-touch}). Live input yielded two additional successes each on the remote, bottle cap and page turn, and three on cake transfer, relative to masking.

\subsection{Q5: Tactile reflex under external disturbances}
\label{sec:exp-reflex}

\begin{table}[!tbp]
\centering
\small
\setlength{\tabcolsep}{4pt}
\caption{\textbf{Tactile reflex under external disturbances}, in simulation: share of trials (\%) in which the object is still held, neither dropped nor squeezed beyond its force limit, 3\,s after the disturbance. Each cell covers 1{,}000 trials on 20 objects, 13 of which were not used to train the reflex; both controllers run the same trials. Best in bold; the tactile reflex is shaded.}
\label{tab:reflex}
\begin{tabularx}{\linewidth}{@{}l *{7}{C}@{}}
\toprule
 & No & \multicolumn{3}{c}{Push (peak force / object weight)} & \multicolumn{3}{c}{Wrist vibration (peak acceleration)} \\
\cmidrule(lr){3-5}\cmidrule(l){6-8}
Controller & disturbance & 1$\times$ & 2$\times$ & 4$\times$ & 0.5\,$g$ & 1\,$g$ & 2\,$g$ \\
\midrule
Plan only & 100.0 & 76.7 & 48.8 & 24.3 & 100.0 & 45.0 & 20.0 \\
\midrule
\rowcolor{oursblue} Tactile reflex & 100.0 & \best{90.6} & \best{64.8} & \best{38.3} & 100.0 & \best{100.0} & \best{79.9} \\
\bottomrule
\end{tabularx}

\end{table}

\paragraph{Protocol.}
A simulated Sharpa hand with fingertip tactile sensors holds an object in a steady grasp, as in the training of the reflex (\cref{sec:reflex}).
We use 20 objects, 13 of which the reflex has not been trained on.
The plan is to keep holding; the reference touch is therefore that of the undisturbed hold.
After 1\,s one disturbance is applied.
A \emph{push} is a force pulse of 0.2\,s on the object, in a direction drawn uniformly at random and at a random point of its surface, with a peak of one, two or four times the weight of the object (1.5, 2.9 and 5.9\,N on average).
A \emph{vibration} shakes the wrist vertically at 4\,Hz for 5\,s with a peak acceleration of 0.5, 1 or 2\,$g$, the same for every object.
Trials without a disturbance check that the reflex leaves a stable grasp alone.
We compare the plan alone with the plan corrected by the tactile reflex, on identical trials and with one gate threshold for all objects.
Nine of the objects are fragile and have a limit on the total grip force. A trial succeeds if, 3\,s after the disturbance, the object has neither been dropped nor been squeezed beyond its limit.

\paragraph{Results.}
Under a push, the share of trials in which the object is still held is about 15 points higher with the reflex at every strength: 90.6\% against 76.7\% at one times the weight, 64.8\% against 48.8\% at two times and 38.3\% against 24.3\% at four times (\cref{tab:reflex}).
The gain is larger under vibration, which lasts long enough for the correction to take effect: at 1\,$g$ the plan alone holds the object in only 45.0\% of the trials, whereas the reflex holds it in all of them, and at 2\,$g$ the reflex holds 79.9\% against 20.0\%.
At 0.5\,$g$ and without a disturbance both controllers hold the object in all trials.
The gate opens a median of 67\,ms (two control steps) after the onset of a push, and 33\,ms after the strongest pushes.

\begin{table}[!tbp]
\centering
\small
\setlength{\tabcolsep}{3pt}
\caption{\textbf{Tactile reflex in the closed loop of \ours} on DexJoCo: task success (\%) under a push with a peak of four times the weight of the carried object; both controllers meet the same pushes. Best in bold; the tactile reflex is shaded.}
\label{tab:reflex-dexjoco}
\begin{tabularx}{\linewidth}{@{}l *{10}{C}@{}}
\toprule
Controller & \makecell{Pick\\bucket} & \makecell{Hammer\\nail} & Hanoi & \makecell{Unlock\\iPad} & \makecell{Fold\\glasses} & \makecell{Micro-\\wave} & \makecell{Photo-\\graph} & \makecell{Water\\plant} & \makecell{Assem-\\bly} & Mean \\
\midrule
Plan only & 56.0 & 36.0 & 36.0 & 8.0 & 80.0 & 84.0 & 74.0 & \best{86.0} & 18.0 & 53.1 \\
\midrule
\rowcolor{oursblue} Tactile reflex & \best{68.0} & \best{66.0} & \best{54.0} & \best{14.0} & \best{84.0} & \best{88.0} & \best{78.0} & 84.0 & \best{22.0} & \best{62.0} \\
\bottomrule
\end{tabularx}

\end{table}

\paragraph{Closed loop with \ours.}
We also run the reflex inside the closed loop of \ours, with the touch predicted by the model as the reference (\cref{sec:reflex}).
We run it on the DexJoCo tasks in which the robot lifts an object and keeps it in a fixed grasp while carrying or using it, nine of the eleven; click mouse lifts nothing, and in pinch tongs the fingers open and close the tool they hold.
DexJoCo itself has no tactile sensing. For this experiment only, we add simulated pads as in ME-Dex~1.0~\cite{medex}: 16 pads on the palmar side of each hand that record three-axis contact forces computed from the simulated contacts.
\ours is fine-tuned on the DexJoCo demonstrations with these pads, so that it predicts their touch, and a reflex of the same architecture is trained for this hand and sensor as in \cref{sec:reflex}.
The results of \cref{tab:dexjoco} use no touch.
Once an object has been lifted, a force pulse of 0.12\,s with a peak of four times its weight pushes it in a random direction; both controllers meet the same pushes, and one gate threshold is used for all episodes.

With the reflex the mean success rate rises from 53.1\% to 62.0\%, and it is higher on eight of the nine tasks (\cref{tab:reflex-dexjoco}).
On pick bucket, in which the hand carries a food box into a bucket, the task succeeds in 68.0\% of the episodes against 56.0\% for the plan alone, and the box is still held 0.6\,s after the push in 72.0\% against 60.0\%.
Opening the gate and only replanning brings no gain, so the improvement comes from the correction of the reflex.

\subsection{Q6: The tactile encoder}
\label{sec:exp-encoder}

\begin{figure}[!tbp]
\centering
\includegraphics[width=\linewidth]{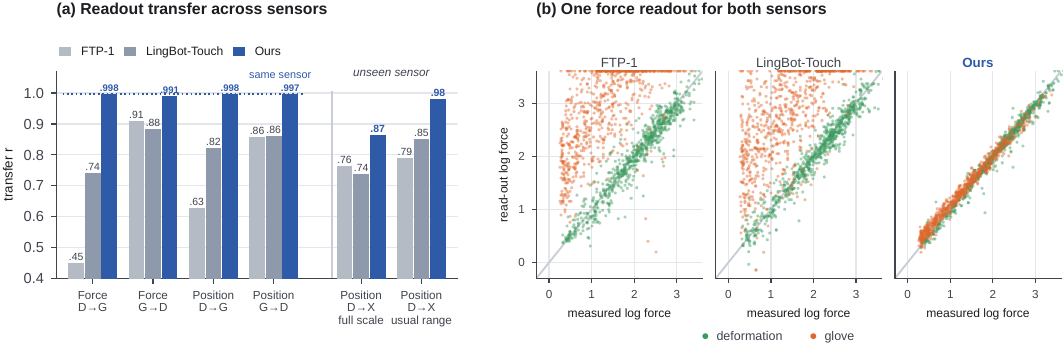}
\caption{\textbf{Alignment across sensors.} (a) Correlation of a linear readout of contact force or contact position fitted on one sensor and tested on the other (D: fingertip deformation, G: pressure glove, X: XHand1 taxels), for FTP-1, LingBot-Touch and our encoder, on fingertip frames in contact; the dotted line marks our readout fitted and tested on the same sensor. The two groups on the right apply the position readout fitted on fingertip deformation to the taxel array of the XHand1 hand, which is not in the pre-training data of our encoder, with its raw readings scaled by their full scale or by their usual range. (b) A readout of log contact force is fitted on fingertip-deformation tokens only and applied to held-out deformation tokens and to glove tokens of touched fingertips, shown for a sample of the frames in (a): with FTP-1 and LingBot-Touch the glove points scatter far from the diagonal, whereas with our encoder both sensors follow it.}
\label{fig:encoder-eval}
\end{figure}

\Cref{tab:encoder} compares our encoder with two cross-sensor tactile encoders: FTP-1~\cite{ftp1}, which keeps a separate front-end for each sensor, and LingBot-Touch~\cite{lingbottouch}, which is trained only with latent prediction on fingertip sensors.
On the same sensor it is slightly better than both: force direction is recovered to 12.6$^\circ$ against 16.0$^\circ$ for FTP-1 and 13.9$^\circ$ for LingBot-Touch, and torque with $R^2$ of 0.812 against 0.728 and 0.775.
The difference that matters for pooling is across sensors, where a readout fitted on one sensor is applied to the other without adaptation: contact force and contact position both transfer with a correlation above 0.99, against 0.68 and 0.74 for FTP-1 and 0.81 and 0.84 for LingBot-Touch (\cref{fig:encoder-eval}a). The correlations are taken over fingertip frames in contact, since untouched frames, about three quarters of the total, have zero force and would otherwise dominate. We report correlation across sensors because it does not count a constant offset or scale between the two sensors against an encoder, which is the lenient choice for the baselines: fitted on fingertip deformation and tested on the glove, the force readouts of FTP-1 and LingBot-Touch are shifted (\cref{fig:encoder-eval}b) and their $R^2$ falls below zero, whereas with our encoder $R^2$ stays above 0.98 in both directions. Neither baseline reads the layout of the glove directly, so the glove pad is stretched to an image before it is given to them.
In our encoder, both sensors pass through one contact stem and train the same force and position heads, which is why a single force readout serves both (\cref{fig:encoder-eval}b).

\begin{table}[!tbp]
\centering
\small
\caption{\textbf{Tactile encoder.} Frozen encoders with linear readouts on held-out clips. Same sensor: fingertip deformation of a 22-DoF hand, with $R^2$ of force magnitude, torque and rate of force change in contact, and the mean angular error of force direction. Across sensors: Pearson $r$ of a readout of log contact force or contact position fitted on fingertip deformation and tested on a pressure glove, and the reverse, averaged, on fingertip frames in contact.}
\label{tab:encoder}
\begin{tabular}{@{}l cccc cc@{}}
\toprule
 & \multicolumn{4}{c}{Same sensor (fingertip deformation)} & \multicolumn{2}{c}{Across sensors} \\
\cmidrule(lr){2-5}\cmidrule(l){6-7}
Encoder & Force $R^2\uparrow$ & Direction $^\circ\downarrow$ & Torque $R^2\uparrow$ & Force rate $R^2\uparrow$ & Force $r\uparrow$ & Position $r\uparrow$ \\
\midrule
FTP-1 & 0.868 & 16.0 & 0.728 & 0.68 & 0.68 & 0.74 \\
LingBot-Touch & 0.886 & 13.9 & 0.775 & 0.67 & 0.81 & 0.84 \\
\rowcolor{oursblue} Ours & \best{0.905} & \best{12.6} & \best{0.812} & \best{0.75} & \best{0.99} & \best{1.00} \\
\bottomrule
\end{tabular}

\end{table}

\paragraph{A sensor outside the pre-training data.}
The two sensors above both occur in the pre-training data of the encoder. We therefore repeat the test on one that does not: the fingertip taxel array of the XHand1 hand, on 30 recorded clips with 4{,}800 fingertip frames released with LingBot-Touch~\cite{lingbottouch}.
A readout of contact position is fitted on fingertip-deformation tokens only and applied to the XHand1 tokens without adaptation.
With our encoder its correlation with the measured contact position is 0.87 to 0.98, depending on the range used to scale the raw readings, against 0.76 to 0.79 for FTP-1 and 0.74 to 0.85 for LingBot-Touch (\cref{fig:encoder-eval}a).
The region address and the surface coordinates given to the encoder place the new sensor in a latent whose layout the readout already knows.

\section{Related Work}
\label{sec:related}

\paragraph{Scaling manipulation across embodiments.}
Large robot datasets~\cite{oxe,droid,agibotworld,robomind,robocoin,galaxea} and egocentric human video~\cite{egodex,egoverse,egoscale} have made cross-embodiment pre-training the default for generalist policies~\cite{rt1,rt2,octo,openvla,pi0,pi05,pi07,gr00tn1,rdt1b,conla}.
How heterogeneous actions are represented decides whether such data add up.
Padding into a fixed vector, embodiment-specific heads or tokenizers~\cite{octo,crossformer,hpt}, and physically meaningful shared action spaces~\cite{rdt1b,qwenvla} are the main options; Qwen-RobotManip~\cite{qwenrobotmanip} argues that alignment of representation, motion and behavior is the prerequisite for scale and shows that its fully aligned model scales most steadily with data.
We share that position and extend it to two parts that prior work treats coarsely or omits: dexterous hands, which enter existing shared action spaces as a fixed block of joint dimensions, and touch, which does not enter at all.

\paragraph{World action models.}
Predicting future observations together with actions lets a policy inherit the physical prior of video generators~\cite{wan} built on diffusion Transformers~\cite{dit}.
Unified World Models~\cite{uwm}, Video Prediction Policy~\cite{vpp}, Genie Envisioner~\cite{genieenvisioner}, Motus~\cite{motus} and Cosmos Policy~\cite{cosmospolicy} predict future video and actions jointly, either with one model or with a video model coupled to an action model.
OpenWAM~\cite{openwam} provides an open, modular framework for pre-training such models on human and robot data.
\ours starts from this design and adds touch as a third predicted modality.

\paragraph{Tactile representation learning.}
Self-supervised encoders for vision-based tactile sensors~\cite{t3,sparsh,anytouch,unitouch} learn across several gel sensors, all of which produce images.
FTP-1~\cite{ftp1} trains a tactile policy across 21 sensors, which it groups by the shape of their output into images, arrays and state vectors; it keeps sensor-specific front-ends and unifies their outputs as one token per functional area of the hand.
LingBot-Touch~\cite{lingbottouch} learns one representation for piezoresistive, magnetic and camera-based fingertip sensors by treating every signal as a set of taxels with positions in a canonical fingertip space.
A world action model needs more: one latent that also reads tactile images at their own resolution, covers palms, grippers and wrists besides fingertips, includes the single force of a region, and has a fixed number of tokens per region, so that touch is a modality of fixed shape that can be predicted.
Neither FTP-1 nor LingBot-Touch trains its tokens against physical quantities defined the same way on every sensor.
Our encoder is trained with masked prediction and shared physical heads so that a force or contact-position readout fitted on one sensor works on another (\cref{sec:touch}).

\paragraph{Touch from vision.}
Hand pressure can be estimated from images of the hand: PressureVision~\cite{pressurevision,pressurevisionpp} infers pressure on a surface from an RGB image, EgoPressure~\cite{egopressure} extends the setting to egocentric views, and OpenTouch~\cite{opentouch} and TouchAnything~\cite{touchanything} pair egocentric video with full-hand tactile gloves during everyday manipulation; HOPE~\cite{hope} predicts normal pressure and contact at every vertex of the hand mesh from monocular video, trained mainly on videos of gloved hands, with contact labels from bare-hand data where pressure is missing.
These works evaluate the estimate itself.
We instead use the estimate as supervision: TouchAnything-v2 predicts a contact probability and a relative intensity at every palmar vertex of the hand mesh (\cref{sec:data-touchanything}), it labels all egocentric human video in our corpus, and the labels train the touch stream of a world action model through the same latent as measured touch.

\paragraph{Tactile policies and tactile world action models.}
Policies that take touch as an extra observation~\cite{tactilevla,vtam} or as a fast reactive loop~\cite{trex,rdp,omnivta,touchworld,motus2} improve contact-rich skills on the platform they were built for.
Closest to our work are world action models that predict touch: $N_0$-TWAM~\cite{n0twam} predicts gel images as videos with the video autoencoder and reads them as estimated three-axis force maps, across six parallel-gripper embodiments; ME-Dex~1.0~\cite{medex} predicts latents of three-axis force fields on grippers and dexterous hands, mostly from simulation; VT-WAM~\cite{vtwam}, TacForeSight~\cite{tacforesight} and OmniVTA~\cite{omnivta} predict tactile latents for gripper sensors; TouchWorld~\cite{touchworld} predicts visuo-tactile subgoals for one hand model, a Wuji hand covered with a pressure glove.
$N_0$-TWAM and ME-Dex~1.0 unify touch only within one signal family, force maps or force fields, and the other models fix one sensor; none reads tactile images, deformation maps and force signals in one latent.
\ours is organized around removing that restriction, and it has no sensor-specific encoder path.

\section{Conclusion}
\label{sec:conclusion}

We presented \ours, a predictive-and-reactive tactile dexterous world action model that addresses the compounded bottleneck of data scarcity and cross-hardware fragmentation.
To unify heterogeneous sources, we standardized tactile signals, hand joints and arm motion into a unified tactile latent, unified hand slots and a unified arm frame.
In parallel, we developed TouchAnything-v2 to estimate hand touch from sensorless egocentric human video into the same latent, allowing tactile supervision to scale with human video volume.
Pre-trained on the resulting \hoursTotal{}-hour corpus, \ours augments a video-action diffusion backbone with a tactile flow stream to jointly predict future video, actions and tactile latents, paired with a tactile reflex that corrects the remaining actions and triggers early replanning when measured and predicted touch diverge.
Across four simulation benchmarks and ten real-robot tasks covering diverse hands with and without touch, \ours achieves state-of-the-art performance among VLA models and WAMs, and also surpasses robot-use agents based on frontier foundation models on HandsOn Core-50 and Bench2Dex.
Controlled analyses confirm each component: performance keeps scaling with unified data while leveling off in native formats, removing or masking touch consistently degrades contact-rich execution, the tactile reflex improves grasp retention under disturbances, and the unified formats transfer to unseen hands and sensors.

To facilitate future research, we release the training data, model checkpoints, infrastructure, and our unified format specifications and encoder. We hope these open resources will lower the barrier to data sharing across hands and sensors and accelerate the community's progress toward general-purpose tactile dexterous manipulation.

\bibliographystyle{unsrtnat}
\bibliography{references}

\clearpage
\beginappendix
\crefalias{section}{appendix}
\section{Implementation Details}
\label{app:impl}

\begin{table}[H]
\centering
\small
\caption{\textbf{Model and training configuration.}}
\label{tab:impl}
\begin{tabularx}{\linewidth}{@{}l >{\raggedright\arraybackslash}X@{}}
\toprule
\multicolumn{2}{@{}l}{\emph{Model}} \\
Video stream & Wan2.2 TI2V-5B, 30 layers, width 3072, 5.0\,B parameters \\
Action stream & 30 layers, width 1024, 1.0\,B parameters \\
Coupling & joint self-attention in every layer \\
Context & text tokens and one robot-state token (linear projection) \\
Tactile flow blocks & 6, after layers 5, 10, 15, 20, 25, 30; width 256 \\
Tactile encoder & 23.9\,M parameters, frozen; 4 tokens of width 256 per region and frame \\
Tactile history / future & 4 frames at 30\,Hz / 8 frames, one per predicted video frame \\
Action space & 80 dimensions; chunk of 32 steps \\
\midrule
\multicolumn{2}{@{}l}{\emph{Pre-training}} \\
Data & \hoursTotal{} hours, five modality tiers;\newline touch measured on \hoursTouch{} and estimated on \hoursTouchEst{} hours \\
Global batch & 6{,}144 \\
Training length & one epoch over the corpus \\
Optimizer & AdamW, learning rate $10^{-4}$, weight decay 0.01, gradient clipping 1.0 \\
Schedule & cosine, 5\% warm-up, final learning rate 1\% of the peak \\
Parallelism and precision & DeepSpeed ZeRO stage 2, BF16 \\
Activation recomputation & first 16 of 30 layers \\
Tactile history dropout & 0.1 \\
\midrule
\multicolumn{2}{@{}l}{\emph{Post-training and inference}} \\
Action prefix (optional) & delay uniform in $\{0,\dots,16\}$ actions \\
Denoising steps & 10, no classifier-free guidance \\
Executed actions per chunk & 16 of 32 \\
Real-robot evaluation & BF16 inference \\
Server-side precision benchmark & FP8 video feed-forward layers in the FP8 configurations (\cref{tab:infer-infra}) \\
\bottomrule
\end{tabularx}
\end{table}

\section{Datasets of the Pre-training Corpus}
\label{app:corpus}

\begin{table}[H]
\centering
\small
\caption{\textbf{Datasets of the pre-training corpus}, grouped as in \cref{fig:data}. Hours are physical hours of footage; bimanual or multi-camera streams are not counted twice, multi-embodiment datasets are split across tiers without double counting, and episodes of the egocentric video are not counted. Shares are rounded one by one and may not add up exactly to the subtotals.}
\label{tab:data}
\renewcommand{\arraystretch}{1.15}
\begin{tabularx}{\linewidth}{@{}l >{\raggedright\arraybackslash}X r r@{}}
\toprule
Part & Datasets & Hours & \% \\
\midrule
\rowcolor{humanpale} \multicolumn{2}{@{}l}{\textbf{Human}} & \textbf{4,623} & \textbf{57.4} \\
\quad Egocentric video & EgoDex, EgoVerse, Egocentric-10K & 4,500 & 55.9 \\
\quad Tactile gloves & TouchScale, Xspark & 123 & 1.5 \\
\rowcolor{robotpale} \multicolumn{2}{@{}l}{\textbf{Robot}} & \textbf{3,425} & \textbf{42.6} \\
\quad Grippers & AgiBot World, InternData-A1, ABC-130K, RealSource-World, RW-RL, DROID, HABIT, RoboCOIN, FTP-1 & 2,670 & 33.2 \\
\quad Dexterous hands & RoCo, FTP-1, RoboCOIN, Dexora, AgiBot World, Humanoid Everyday, DexWild, PHANES, HRDexDB, RealDex, Dex3, DexMulti, RB-Y1 & 349 & 4.3 \\
\quad Tactile robots & SharpaDex, WujiTacData, FTP-1, HATO, HRDexDB, T-Dex, TAVI & 406 & 5.0 \\
\midrule
Total & 29 datasets, 718,314 episodes & 8,048 & 100.0 \\
\bottomrule
\end{tabularx}

\end{table}

\section{Real-World Task Definitions and Scoring}
\label{app:real-scoring}
Each trial has a single 120\,s deadline and allows at most three attempts, including the first. A retry uses the remaining time. A trial ends successfully as soon as the robot reaches the specified final state. A third unsuccessful attempt, timeout or human intervention ends the trial in failure. For stage counts, only the final attempt contributes: each stage reached in sequence during that attempt is credited. Each trial contributes once to the denominator. Hand assignments and directions below are from the robot viewpoint.

\begin{table}[H]
\centering
\small
\footnotesize
\setlength{\tabcolsep}{2pt}
\caption{\textbf{Stage completion counts.} Each entry counts how many of the 50 trials for a task and method reached the indicated stage. A trial reaches a stage when its final attempt completes that stage and all preceding stages in order. The four tasks in \cref{fig:real-stages} are followed by cake transfer. LT denotes LingBot-Touch.}
\label{tab:real-stages}
\begin{tabularx}{\linewidth}{@{}l *{5}{C} O@{}}
\toprule
Stage & $\pi_{0.5}$ & \shortstack{GR00T\\N1.7} & Spark-0 & \shortstack{LT +\\LingBot-VLA} & OpenWAM & \ours \\
\midrule
\multicolumn{7}{@{}l}{\textit{AC remote}} \\
\quad Remote lifted & \leavevmode8 & \leavevmode11 & \leavevmode2 & \leavevmode6 & \leavevmode22 & \leavevmode\best{36} \\
\quad Display reads \texttt{E4} & \leavevmode0 & \leavevmode2 & \leavevmode1 & \leavevmode1 & \leavevmode6 & \leavevmode\best{16} \\
\addlinespace[2pt]
\multicolumn{7}{@{}l}{\textit{Medicine bottle}} \\
\quad Cap removed & \leavevmode9 & \leavevmode12 & \leavevmode13 & \leavevmode16 & \leavevmode22 & \leavevmode\best{27} \\
\quad Cap partially rethreaded & \leavevmode0 & \leavevmode1 & \leavevmode4 & \leavevmode7 & \leavevmode9 & \leavevmode\best{14} \\
\addlinespace[2pt]
\multicolumn{7}{@{}l}{\textit{Coffee machine}} \\
\quad Cup under outlet & \leavevmode14 & \leavevmode16 & \leavevmode23 & \leavevmode19 & \leavevmode32 & \leavevmode\best{40} \\
\quad Capsule inserted & \leavevmode4 & \leavevmode6 & \leavevmode11 & \leavevmode12 & \leavevmode21 & \leavevmode\best{29} \\
\quad Lid closed & \leavevmode3 & \leavevmode4 & \leavevmode8 & \leavevmode10 & \leavevmode18 & \leavevmode\best{22} \\
\quad Dispense pressed & \leavevmode0 & \leavevmode2 & \leavevmode3 & \leavevmode7 & \leavevmode9 & \leavevmode\best{13} \\
\quad Coffee dispensed & \leavevmode0 & \leavevmode2 & \leavevmode2 & \leavevmode4 & \leavevmode7 & \leavevmode\best{12} \\
\quad Cup pushed out & \leavevmode0 & \leavevmode2 & \leavevmode2 & \leavevmode3 & \leavevmode7 & \leavevmode\best{12} \\
\addlinespace[2pt]
\multicolumn{7}{@{}l}{\textit{Oden serving}} \\
\quad Cup lifted & \leavevmode16 & \leavevmode21 & \leavevmode20 & \leavevmode27 & \leavevmode37 & \leavevmode\best{42} \\
\quad Two skewers in cup & \leavevmode5 & \leavevmode10 & \leavevmode8 & \leavevmode12 & \leavevmode11 & \leavevmode\best{22} \\
\quad Cup returned & \leavevmode3 & \leavevmode6 & \leavevmode7 & \leavevmode9 & \leavevmode11 & \leavevmode\best{21} \\
\addlinespace[2pt]
\multicolumn{7}{@{}l}{\textit{Cake transfer}} \\
\quad Tongs picked up & \leavevmode18 & \leavevmode20 & \leavevmode25 & \leavevmode23 & \leavevmode\best{41} & \leavevmode32 \\
\quad Cake on top tier & \leavevmode1 & \leavevmode2 & \leavevmode2 & \leavevmode5 & \leavevmode11 & \leavevmode\best{17} \\
\bottomrule
\end{tabularx}

\end{table}

\paragraph{Contact-sensitive manipulation.}
\emph{Remote-control operation.} The air conditioner is initially off and its remote shows $25\,^{\circ}\mathrm{C}$. The right hand picks up the remote from the table. With the remote held, the robot presses the power button. The trial succeeds when the display on the remote changes to \texttt{E4}.

\emph{Bottle-cap removal and reattachment.} The medicine bottle starts with its cap at the prescribed position. The cap must clear the neck, then re-engage the thread and visibly advance as the robot turns it in the tightening direction. Partial rethreading completes the task. The prescribed angular position applies only at reset.

\emph{Page turning.} The robot must turn exactly one leaf in the instructed direction; the visible page numbers before the turn and after release are compared. The expected spread must remain open.

\emph{Cake handling with tongs.} The robot first picks up the tongs, uses them to grasp and lift a piece of cake, then places it on the top tier of a three-tier dessert stand. The transfer is complete when the tongs release the cake and the top tier supports it.

\paragraph{Goal-directed manipulation.}
\emph{Pick-and-place into a bin.} The starting set of items is marked on a photograph taken at reset. For \emph{put all the items into the bin}, each item must be lifted and released into the bin, and all must remain inside at the end.

\emph{Tabletop sweeping.} Two pieces of tissue are placed on the table. The right hand picks up the broom by its horizontal handle. The left hand grasps the broom near its head, reorients it, and presents the handle for the right hand to grasp again. The left hand then picks up the dustpan while the right hand sweeps. Both tissues must end up in the dustpan.

\paragraph{Language-conditioned manipulation.}
\emph{Cup stacking.} Three differently colored cups are presented. Each instruction names an inner and an outer cup, for example, \emph{put the blue cup inside the green cup}. After release, the named pair must stand upright in the specified order, with the third cup outside the stack. The six ordered pairs each receive ten trials per method.

\emph{Object sorting.} Red, blue and green blocks are presented. Each instruction names one color and one destination, for example, \emph{move the red blocks to the left}. All blocks of that color must reach the instructed side; the other colors stay in place. Each of the six color--side assignments receives ten trials per method.

\paragraph{Long-horizon manipulation.}
\emph{Coffee-machine operation.} The right hand pushes the cup under the outlet of a capsule coffee machine, then picks up a coffee capsule and inserts it into the capsule slot. The left hand closes the machine lid and presses the dispensing button. The cup stays under the outlet until dispensing finishes. The left hand then pushes the filled cup out from under the outlet. These six events, in order, define the stages in \cref{tab:real-stages}.

\emph{Oden skewer serving.} The left hand picks up the cup on the box to the left of the robot. While the left hand holds the cup, the right hand transfers the two oden skewers from the center compartment of a $3\times3$ pot into it. The left hand then returns the cup to the top of the same box and releases it with both skewers inside. The box surface defines the destination.

\paragraph{Matched trials.}
Across the six methods, a matched trial uses the same instruction and initial layout. Retries share the trial index, deadline and outcome.
\section{Tactile Region Registry}
\label{app:regions}

\Cref{tab:regions} lists the 67 tactile regions of \cref{sec:touch}.
Hand, wrist and forearm regions exist on the left and on the right side, 29 per side; each of the two grippers has three regions; three generic regions have no side.
A sensor that covers the whole palm uses the palm region, and a sensor that resolves parts of the palm uses the five palm areas; a sample never fills both for one hand.
Readings assigned to the region for unlocalized hand contact or to a generic region carry a note in the dataset specification that states why no finer region applies.
Single-arm grippers use the right gripper regions.

\begin{table}[H]
\centering
\small
\caption{\textbf{The 67 tactile regions.} Counts per side for the hand, wrist and forearm; per gripper for the grippers.}
\label{tab:regions}
\begin{tabular}{@{}l c >{\raggedright\arraybackslash}p{0.62\linewidth}@{}}
\toprule
Group & Count & Regions \\
\midrule
Fingertips & 5 & thumb, index, middle, ring and little fingertip \\
Finger segments & 14 & thumb: proximal segment and base; index, middle, ring and little finger: middle segment, proximal segment and base \\
Palm & 6 & whole palm; thenar, hypothenar, central, distal and proximal palm areas \\
Back and unlocalized & 2 & back of the hand; hand contact that cannot be localized further \\
Wrist and forearm & 2 & wrist; forearm \\
\midrule
Per side & 29 & left and right: 58 \\
\midrule
Gripper & 3 & two jaw surfaces and the base, for a left and a right gripper: 6 \\
Generic & 3 & a generic surface, a tool, and another part of the robot or person \\
\midrule
Total & & 67 \\
\bottomrule
\end{tabular}
\end{table}

\section{Tactile Encoder Configuration}
\label{app:encoder}

\Cref{tab:encoder-config} gives the configuration of the tactile encoder of \cref{sec:touch}.

\begin{table}[H]
\centering
\small
\caption{\textbf{Tactile encoder configuration} (\cref{sec:touch}).}
\label{tab:encoder-config}
\begin{tabular}{@{}l >{\raggedright\arraybackslash}p{0.62\linewidth}@{}}
\toprule
Parameters & 23.9\,M \\
Region registry & 67 tactile regions; address = side, member and segment embeddings \\
Stems & image stem (tactile images); contact stem (deformation maps, force signals): convolution for gridded maps with one normal and two tangential channels, per-element embedding for ungridded taxels and single forces \\
Element channels & normal force, two tangential forces, three torques, each with a measured flag \\
Local blocks & 4 Transformer blocks per region and frame, rotary encoding of the position on the surface \\
Pooling & attention pooling to 4 tokens per region and frame \\
Space-time Transformer & 8 Transformer blocks across the regions and frames of a clip, causal in time, bias by distance on the hand, rotary encoding of time in seconds; output tokens of width 256 \\
Clips & 8 frames, one or three frames apart \\
Masked prediction & masked latent prediction against an EMA target (momentum 0.996 to 0.9995, cosine), smooth-$\ell_1$ loss, targets centered per region and sensor \\
Masked cells & one of three ways per clip, with equal probability: whole regions (each with probability 0.3 to 0.6), the last 1 to 4 frames, or single cells (probability 0.5) \\
Physical heads & trained jointly with masked prediction: $4\times4$ contact map, log contact force (N), contact centroid, force change over 33, 100 and 300\,ms, contact onset and release, mean tangential response \\
Loss weights & masked prediction 1; contact map 50, force 1, centroid 10, force change 5, onset and release 0.1, tangential response 1 \\
Sparse views & virtual taxels read from a map, or the single mean response of the region \\
\bottomrule
\end{tabular}
\end{table}

\begin{table}[H]
\centering
\small
\caption{\textbf{Tactile sensors in the pre-training data of the tactile encoder}, by the signal type under which they enter the unified tactile latent (\cref{sec:touch}). The set is wider than the tactile tiers of the corpus (\cref{tab:data}): it adds tactile-only datasets and the fingertip maps of RoCo and the Sharpa part of FTP-1, which enter the corpus without touch.}
\label{tab:sensors}
\footnotesize\renewcommand{\arraystretch}{1.0}
\begin{tabularx}{\linewidth}{@{}l l >{\raggedright\arraybackslash}X@{}}
\toprule
Sensor & Mounted on & Datasets \\
\midrule
\rowcolor{black!5} \multicolumn{3}{@{}l}{\emph{Tactile images}} \\
GelSight Mini & gripper & RDP, Unit and VLA-Touch in FTP-1~\cite{ftp1} \\
MCTac & gripper & RDP in FTP-1 \\
ViTai GF & gripper & D-WHEEL and QINGLOONG in FTP-1 \\
FreeTacMan sensor & hand-held gripper & FreeTacMan in FTP-1 \\
ViTaMIn sensor & hand-held gripper & ViTaMIn in FTP-1 \\
exUMI sensor & hand-held gripper & exUMI in FTP-1 \\
\rowcolor{black!5} \multicolumn{3}{@{}l}{\emph{Deformation maps}} \\
Sharpa fingertip sensor & Sharpa Wave hand & SharpaDex~\cite{sharpadex}, RoCo, FTP-1, T-Rex~\cite{trex} \\
\rowcolor{black!5} \multicolumn{3}{@{}l}{\emph{Force signals}} \\
TouchScale glove & human hand & TouchScale~\cite{touchscale} \\
Xspark glove & human hand & Xspark \\
3D-ViTac pads & hand-held gripper & Touch in the Wild~\cite{Touchinthewild} \\
Wuji fingertip sensors & Wuji hand & WujiTacData \\
Inspire F1 fingertip sensors & Inspire F1 hand & HRDexDB \\
Allegro fingertip force sensors & Allegro hand & HRDexDB \\
DexH13 taxel arrays & DexH13 hand & VT-Hand~\cite{vthand} \\
XELA uSkin & Allegro hand & T-Dex~\cite{tdex}, TAVI~\cite{tavi} \\
LinkerHand L6 tactile arrays & LinkerHand L6 hand & LET-Dex~\cite{letdex} \\
Ability fingertip pressure sensors & Ability hand & HATO~\cite{hato} \\
\bottomrule
\end{tabularx}
\end{table}

\section{Arm Frame Verification per Embodiment}
\label{app:arm}

\Cref{tab:arm} lists the source of the flange pose for every robot embodiment in the corpus and the check it passed (\cref{sec:frame}).
\emph{A}: the motion of the stored pose from frame to frame agrees with forward kinematics of the recorded joints, directly or after the fixed change of frame noted in the table.
\emph{B}: forward kinematics only, with the workspace (left hand at positive Y, hands in front of the base) and the direction of motion in the video checked.
\emph{C}: stored pose only; the decoding of its rotation is fixed by a rigidity constraint inside the data: the offset between the wrist pose and the tool pose of the same arm, expressed in the wrist frame, must be constant.

\begin{table}[H]
\centering
\small
\caption{\textbf{Pose source and check per embodiment.} FK: forward kinematics of the recorded joints with the robot's kinematic model.}
\label{tab:arm}
\begin{tabular}{@{}>{\raggedright\arraybackslash}p{0.33\linewidth} >{\raggedright\arraybackslash}p{0.47\linewidth} c@{}}
\toprule
Dataset (robot) & Pose used & Check \\
\midrule
AgiBot World (AgiBot G1) & stored pose & A \\
SharpaDex, FTP-1 Sharpa (Sharpa North) & stored pose (rotation vector) & A \\
DROID (Franka) & stored pose (extrinsic Euler angles) & A \\
HABIT~\cite{habit} (two FR3) & stored pose, one base per arm & A \\
DexMulti~\cite{DexMulti} (xArm7) & stored pose & A \\
RoboCOIN (Agilex, MMK2, Unitree G1, Galbot, Leju, Realman, AlphaBot) & stored pose & A \\
RoboCOIN (AgiBot G1) & stored end pose, rotated by the ${\sim}25^\circ$ torso lean (the dataset computes it with an upright torso) & A \\
RW-RL~\cite{rw-rl} (R1 Lite) & FK; stored pose in a torso frame pitched by 26$^\circ$ & A \\
RW-RL (G2A) & FK; stored pose in the arm-base frame, Y down & A \\
RealSource-World (RS-02) & FK; stored poses in a separately tilted base per arm & A \\
ABC-130K (two YAM) & FK & A \\
WujiTacData (Marvin) & FK; stored pose in the head-camera frame & A \\
RoCo (Sharpa North) & FK; stored tool pose does not follow the joints & B \\
Dexora (MMK2) & FK & B \\
Dex3, Humanoid Everyday~\cite{humanoideveryday} (Unitree G1, H1) & FK & B \\
PHANES (Marvin) & FK & B \\
FTP-1 QINGLOONG (OpenLoong) & FK & B \\
RB-Y1~\cite{inha_rby1} (Rainbow RB-Y1) & FK & B \\
RW-RL (SO-101) & FK & B \\
InternData-A1 (four simulated robots) & stored pose (quaternion in $(w,x,y,z)$ order) & C \\
FTP-1 RH20T (Franka, UR5) & stored pose (rotation vector) & C \\
\midrule
\multicolumn{3}{@{}>{\raggedright\arraybackslash}p{0.95\linewidth}@{}}{\emph{Arm dimensions masked}: RoboCOIN R1 Lite and Tianqin A2 (torso not recorded or not modeled), RW-RL PiperX (yaw between the two arm bases unknown), and HRDexDB, DexWild, RealDex, T-Dex, HATO and TAVI (used for hand joints and, where recorded, touch).} \\
\bottomrule
\end{tabular}
\end{table}

\clearpage
\section{HandsOn Results per Task}
\label{app:handson}

\begin{table}[H]
\centering
\scriptsize
\setlength{\tabcolsep}{2pt}
\caption{\textbf{HandsOn} Core-50, success rate (\%) per task with 100 episodes each, grouped by the hand skill that decides success as defined in the benchmark paper~\cite{handson}; italic rows give the group mean. Baselines are quoted from that paper. OW: OpenWAM, FW: FastWAM, DM: DM0.5, LB: LingBot-VLA, HY: HY-Embodied, SF: Spatial Forcing, DP: single-task Diffusion Policy. Best in bold; \ours is shaded.}
\label{tab:handson-tasks}
\begin{tabularx}{\linewidth}{@{}l *{9}{C} O@{}}
\toprule
Task & OW & FW & $\pi_{0.5}$ & DM & LB & HY & Motus & SF & DP & \makecell{Touch\\WAM} \\
\midrule
\textit{Nonprehensile (2)} & 60.5 & 54.0 & 51.5 & 55.5 & 46.0 & 48.5 & 46.5 & 48.0 & 43.5 & \best{66.0} \\
Rotate Propeller & \best{95} & 91 & 82 & 81 & 75 & 76 & 78 & 75 & 79 & 91 \\
Roll Ball Through Gate & 26 & 17 & 21 & 30 & 17 & 21 & 15 & 21 & 8 & \best{41} \\
\midrule
\textit{Articulated part (6)} & 50.7 & 52.0 & 51.5 & 34.2 & 46.3 & 46.7 & 29.5 & 32.7 & 25.5 & \best{67.8} \\
Open Latched Door & 69 & 68 & 63 & 54 & \best{76} & 73 & 75 & 64 & 53 & 75 \\
Open Laptop & 63 & 61 & 42 & 64 & 54 & 54 & 49 & 20 & 23 & \best{67} \\
Open Micropipette Box & 36 & 53 & 60 & 43 & 46 & 51 & 8 & 37 & 46 & \best{63} \\
Open Drawers & 32 & 36 & 59 & 14 & \best{62} & 55 & 4 & 19 & 29 & 49 \\
Unfold Ruler & 57 & 48 & 49 & 26 & 17 & 25 & 33 & 33 & 2 & \best{65} \\
Load and Start Microwave & 47 & 46 & 36 & 4 & 23 & 22 & 8 & 23 & 0 & \best{88} \\
\midrule
\textit{Grasp--transport--release (13)} & 43.6 & 42.1 & 42.6 & 41.8 & 28.1 & 28.1 & 34.8 & 18.2 & 10.1 & \best{59.5} \\
Place Cup on Plate & 50 & 50 & 62 & 69 & 61 & 55 & 72 & 18 & 25 & \best{79} \\
Place Ball in Bowl & 68 & 76 & 75 & 72 & 22 & 20 & 76 & 16 & 6 & \best{93} \\
Place Fruit in Bucket & 49 & 38 & 57 & 65 & 13 & 13 & 60 & 10 & 6 & \best{91} \\
Place Largest Fitting Ball & 22 & 33 & 35 & 41 & 0 & 3 & 18 & 5 & 0 & \best{49} \\
Place Tableware & 18 & 20 & 19 & \best{25} & 1 & 10 & 13 & 4 & 0 & 17 \\
Place Wine Glass & 42 & 39 & 22 & 14 & 15 & 15 & 42 & 0 & 9 & \best{46} \\
Sort Objects & 70 & 56 & 43 & 21 & 11 & 9 & 33 & 10 & 0 & \best{88} \\
Load Cans & 23 & \best{43} & 17 & 19 & 14 & 13 & 10 & 17 & 0 & 36 \\
Pass Block & 33 & 23 & 14 & 13 & 9 & 13 & 10 & 19 & 2 & \best{54} \\
Pass Screwdriver & 51 & \best{79} & 58 & 59 & 52 & 58 & 31 & 64 & 23 & 70 \\
Store Charger & 66 & \best{74} & 63 & 58 & 45 & 45 & 47 & 36 & 9 & 61 \\
Cover Box & 61 & 0 & 34 & 34 & 57 & 38 & 32 & 0 & 0 & \best{83} \\
Lift Carton & 14 & 16 & 55 & 53 & 65 & \best{73} & 8 & 37 & 51 & 6 \\
\midrule
\textit{Finger actuation (9)} & 23.4 & 18.9 & 14.0 & 13.7 & 12.7 & 11.9 & 11.1 & 6.3 & 4.9 & \best{35.8} \\
Squeeze Scissors & 41 & 34 & 26 & 21 & 12 & 17 & 19 & 20 & 2 & \best{64} \\
Water Plant & 38 & 39 & 24 & 24 & 12 & 25 & 26 & 2 & 7 & \best{58} \\
Trigger Drill on Block & 14 & 6 & 18 & 10 & \best{28} & 19 & 4 & 5 & 2 & 27 \\
Move and Click Mouse & 44 & 23 & 16 & 38 & 33 & 28 & 13 & 1 & 29 & \best{66} \\
Press Soap Pump & 33 & 26 & 9 & 11 & 7 & 0 & 1 & 12 & 0 & \best{36} \\
Set Timer & 0 & 0 & 0 & 0 & 0 & 0 & 0 & 0 & 0 & 0 \\
Set Dual Knobs & 0 & \best{1} & \best{1} & 0 & \best{1} & \best{1} & 0 & \best{1} & 0 & 0 \\
Photograph Logo & 35 & 27 & 17 & 10 & 19 & 11 & 34 & 10 & 4 & \best{60} \\
Slide Knife Blade & 6 & 14 & \best{15} & 9 & 2 & 6 & 3 & 6 & 0 & 11 \\
\midrule
\textit{Pour or fill (3)} & 26.7 & 24.3 & 16.0 & 1.7 & 13.3 & 14.3 & 7.7 & 3.3 & 0.3 & \best{56.7} \\
Pour Seasonings & 60 & 34 & 34 & 3 & 37 & 34 & 12 & 5 & 1 & \best{78} \\
Fill Cup & 4 & 12 & 6 & 0 & 2 & 0 & 0 & 0 & 0 & \best{21} \\
Prepare Coffee & 16 & 27 & 8 & 2 & 1 & 9 & 11 & 5 & 0 & \best{71} \\
\midrule
\textit{In-hand reorientation (5)} & 16.4 & 13.0 & 17.8 & 12.8 & 12.4 & 8.8 & 7.2 & 2.8 & 8.6 & \best{18.8} \\
Orient Cup Upright & 35 & 26 & 38 & 34 & 36 & 26 & 21 & 8 & 38 & \best{50} \\
Reposition Marker Grasp & 21 & 22 & \best{32} & 17 & 15 & 10 & 9 & 3 & 5 & 2 \\
Pass and Orient Pen & 19 & 8 & 12 & 8 & 9 & 5 & 6 & 3 & 0 & \best{21} \\
Sort Nested Cups & 7 & 6 & 2 & 2 & 0 & 2 & 0 & 0 & 0 & \best{20} \\
Unfold Fan & 0 & 3 & \best{5} & 3 & 2 & 1 & 0 & 0 & 0 & 1 \\
\midrule
\textit{Tool on object (6)} & 7.5 & 5.0 & 1.0 & 2.0 & 3.8 & 1.3 & 0.7 & 1.5 & 3.7 & \best{21.3} \\
Hammer Nail & \best{5} & 0 & 0 & 0 & 1 & 0 & 0 & 1 & 0 & 2 \\
Scoop Marbles & 0 & 0 & 0 & 0 & 0 & 0 & 0 & 0 & 0 & \best{3} \\
Line Up Blocks & 0 & 0 & 0 & 0 & 0 & 0 & 0 & 0 & 0 & \best{1} \\
Flip Sponge & \best{1} & 0 & 0 & 0 & 0 & 0 & \best{1} & 0 & 0 & 0 \\
Scrub Bottle & 18 & 9 & 2 & 9 & 16 & 7 & 0 & 4 & 22 & \best{46} \\
Stir Pot & 21 & 21 & 4 & 3 & 6 & 1 & 3 & 4 & 0 & \best{76} \\
\midrule
\textit{Precision fit (6)} & 7.2 & 2.3 & 1.3 & 1.5 & 1.7 & 0.5 & 3.0 & 0.3 & 0.3 & \best{20.8} \\
Insert Peg & 14 & 3 & 2 & 4 & 2 & 1 & 4 & 0 & 0 & \best{28} \\
Fit Device Cover & 4 & 3 & 0 & 0 & 2 & 1 & 1 & 1 & 0 & \best{20} \\
Align Blocks in Midair & 2 & 3 & 0 & 0 & 1 & 0 & 0 & 1 & 0 & \best{6} \\
Connect Charger and Cable & 1 & 0 & 0 & 0 & 0 & 0 & 0 & 0 & 0 & \best{3} \\
Stack Blocks & 10 & 2 & 1 & 0 & 0 & 0 & 3 & 0 & 0 & \best{45} \\
Cover Pitcher & 12 & 3 & 5 & 5 & 5 & 1 & 10 & 0 & 2 & \best{23} \\
\midrule
Mean, 50 tasks & 29.1 & 26.4 & 24.9 & 21.4 & 19.7 & 18.9 & 18.1 & 12.4 & 9.7 & \best{43.0} \\
\bottomrule
\end{tabularx}

\end{table}

\clearpage
\section{Qualitative Temporal Tactile Visualizations}
\label{app:temporal-tactile}
\begin{figure}[!ht]
    \centering
    \includegraphics[trim=24bp 1976bp 24bp 60bp,clip,width=\linewidth,height=0.82\textheight,keepaspectratio]{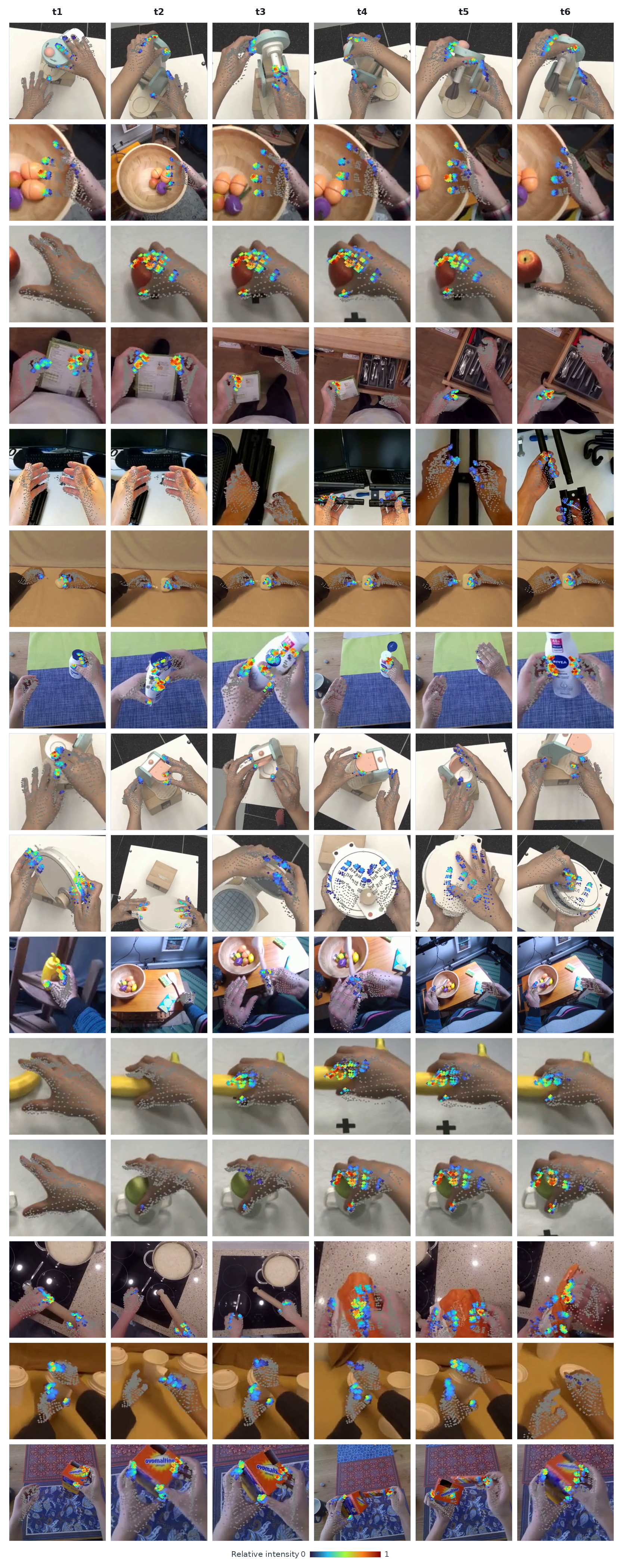}
    \caption{\textbf{Temporal tactile visualizations.} Each row shows six frames of one hand--object interaction in temporal order. Colored points mark the relative tactile intensity that TouchAnything-v2 estimates on the hand.}
    \label{fig:appendix-temporal-touch-1}
\end{figure}

Figure~\ref{fig:appendix-temporal-touch-1} shows eight hand--object interaction sequences, with six temporally ordered frames per sequence.

\end{document}